\def\PaperSubmissionBuild{}
\documentclass{article}
\newif\ifPaperBlind
\newif\ifPaperNotes
\PaperNotestrue
\ifdefined\PaperBlindBuild \PaperBlindtrue\PaperNotesfalse\fi
\ifdefined\PaperSubmissionBuild \PaperNotesfalse\fi

\PassOptionsToPackage{hyphens}{url}
\ifPaperBlind
  \usepackage{icml2026}
\else
  \usepackage[preprint]{icml2026}
\fi
\usepackage[T1]{fontenc}
\usepackage{style/compat}
\usepackage{style/author-comments}
\usepackage{graphicx}
\usepackage{caption}
\usepackage{amsmath,amssymb,mathtools}
\usepackage{booktabs}
\usepackage{tabularx}
\usepackage{longtable}
\usepackage{array}
\usepackage{multirow}
\usepackage{algorithm}
\usepackage{algorithmic}

\usepackage{microtype}
\usepackage{enumitem}
\usepackage{pifont}
\usepackage{xspace}
\usepackage{tcolorbox}
\tcbuselibrary{breakable,skins}
\usepackage{needspace}
\usepackage{dirtree}
\usepackage{tikz}
\usepackage{makecell}
\usetikzlibrary{positioning,arrows.meta,calc,fit,backgrounds,decorations.pathreplacing,bending}
\definecolor{rwBlue}{rgb}{0.16,0.29,0.49}
\definecolor{rwBlueFill}{rgb}{0.93,0.95,0.98}
\definecolor{rwGray}{rgb}{0.45,0.47,0.50}
\definecolor{rwGrayFill}{rgb}{0.95,0.95,0.96}
\definecolor{mydarkblue}{rgb}{0,0.08,0.45}
\usepackage[hyperfootnotes=false]{hyperref}
\hypersetup{
  pdfborder=0 0 0,
  pdfpagemode=UseNone,
  colorlinks=true,
  linkcolor=mydarkblue,
  citecolor=mydarkblue,
  filecolor=mydarkblue,
  urlcolor=mydarkblue,
}
\makeatletter
\AtBeginDocument{%
  \def\hyper@natlinkbreak#1#2{\hyper@linkend#1\hyper@linkstart{cite}{cite.#2}}%
}
\makeatother

\providecommand{\PaperIdentity}[1]{}

\providecommand{\PaperTitle}{ResearchWorld: Evaluating and Improving AI Research Agents}

\providecommand{\MethodName}{\textsc{ResearchWorld}}

\newcommand{\PlaceholderBox}[2]{\fbox{\parbox[c][#2][c]{#1}{\mbox{}}}}
\newcommand{\FigureOrPlaceholder}[3]{\IfFileExists{#1}{\includegraphics[width=#2]{#1}}{\PlaceholderBox{\dimexpr#2-2\fboxsep-2\fboxrule\relax}{#3}}}

\DeclareRobustCommand{\MarkFull}{\tikz[baseline=-0.6ex]{\fill (0,0) circle (0.58ex);}}
\DeclareRobustCommand{\MarkHalf}{\tikz[baseline=-0.6ex]{\draw[line width=0.35pt] (0,0) circle (0.58ex);\fill (0,0.58ex) arc (90:270:0.58ex) -- cycle;}}
\DeclareRobustCommand{\MarkNone}{\tikz[baseline=-0.6ex]{\draw[line width=0.35pt] (0,0) circle (0.58ex);}}
\hypersetup{
  pdftitle={\PaperTitle},
  pdfkeywords={agent self-improvement, persistent worlds, role-worker decoupling, automated scientific discovery, agent evaluation}
}
\usepackage[capitalise,nameinlink,noabbrev]{cleveref}
\usepackage{placeins}
\usepackage{flafter}

\ifPaperBlind
  \newcommand{\PaperAuthorBlock}{%
    \begin{icmlauthorlist}
      \icmlauthor{Anonymous Authors}{anon}
    \end{icmlauthorlist}
    \icmlaffiliation{anon}{Anonymous Institution}
    \icmlcorrespondingauthor{Anonymous Author}{anonymous@example.org}%
  }
  \newcommand{\PaperProjectAbstract}{}%
  \newcommand{\PaperProjectNotice}{}%
  \newcommand{\PaperAppendixDashboard}{}%
\else
\PaperIdentity{Jieke Wu}
\PaperIdentity{Balsam Alkouz}
\PaperIdentity{Basem Shihada}
\PaperIdentity{KAUST}
\PaperIdentity{King Abdullah University}
\PaperIdentity{Thuwal}
\PaperIdentity{jieke.wu}
\PaperIdentity{balsam.alkouz}
\PaperIdentity{basem.shihada}
\PaperIdentity{kaust.edu.sa}
\PaperIdentity{a-green-hand-jack}
\hypersetup{pdfauthor={Jieke Wu, Balsam Alkouz, Basem Shihada}}
\newcommand{\PaperAuthorBlock}{%
  \begin{icmlauthorlist}
    \icmlauthor{Jieke Wu}{kaust}
    \icmlauthor{Balsam Alkouz}{kaust}
    \icmlauthor{Basem Shihada}{kaust}
  \end{icmlauthorlist}
  \icmlaffiliation{kaust}{King Abdullah University of Science and Technology (KAUST), Thuwal, Saudi Arabia}
  \icmlcorrespondingauthor{Basem Shihada}{basem.shihada@kaust.edu.sa}%
}
\newcommand{\PaperProjectAbstract}{%
  \href{https://github.com/a-green-hand-jack/ResearchWorld}{\textsuperscript{$\dagger$}}%
}
\newcommand{\PaperProjectNotice}{%
  {\raggedright\textsuperscript{$\dagger$}Code: \url{https://github.com/a-green-hand-jack/ResearchWorld}.\par}
}
\newcommand{\PaperAppendixDashboard}{%
  \ An interactive evaluation dashboard browsing per-task packages, judge audits, and execution trajectories is available at \url{https://a-green-hand-jack.github.io/researchworld-eval-dashboard/\#/}.%
}

\fi

\newcommand{\rw}{\MethodName\xspace}

\newcommand{\state}{\mathcal{W}}

\newcommand{\eg}{e.g.,\ }

\newtcolorbox{figuredescription}[2]{
  width=#1, height=#2, colback=white, colframe=black!45,
  boxrule=0.4pt, arc=0pt, boxsep=0pt,
  left=6pt, right=6pt, top=6pt, bottom=6pt,
  before skip=0pt, after skip=0pt, valign=center,
  fontupper=\normalsize\setlength{\parskip}{4pt}
}

\newtcolorbox{taskfile}[2]{
  enhanced, breakable,
  colback=white, colframe=rwBlue!55!white, boxrule=0.5pt, arc=1.5pt,
  colbacktitle=rwBlueFill, coltitle=rwBlue, titlerule=0.3pt,
  fonttitle=\scriptsize, title={\textbf{#1}\hfill\texttt{#2}},
  title after break={\textbf{#1} (continued)\hfill\texttt{#2}},
  left=7pt, right=7pt, top=4pt, bottom=5pt, toptitle=2pt, bottomtitle=2pt,
  before skip=7pt plus 2pt, after skip=9pt plus 2pt,
  fontupper=\small,
  before upper={\setlength{\parindent}{0pt}\setlength{\parskip}{2.5pt plus 1pt}}
}

\newif\ifshowrefboxes
\showrefboxesfalse
\ifdefined\SHOWREFBOXES
  \showrefboxestrue
\fi
\definecolor{citeFrame}{rgb}{0.10,0.55,0.20}
\definecolor{citeBack}{rgb}{0.94,0.99,0.95}
\definecolor{refFrame}{rgb}{0.80,0.52,0.04}
\definecolor{refBack}{rgb}{1.00,0.97,0.90}
\makeatletter
\newif\ifrw@inframe
\newcommand{\rw@boxref}[3]{
  \ifshowrefboxes
    \ifrw@inframe #3%
    \else
      \rw@inframetrue
      {\setlength{\fboxsep}{1pt}\fcolorbox{#1}{#2}{#3}}%
      \rw@inframefalse
    \fi
  \else #3\fi}
\let\rw@origcitep\citep
\let\rw@origcref\cref
\let\rw@origCref\Cref
\renewcommand{\citep}[1]{\rw@boxref{citeFrame}{citeBack}{\rw@origcitep{#1}}}
\renewcommand{\cref}[1]{\rw@boxref{refFrame}{refBack}{\rw@origcref{#1}}}
\renewcommand{\Cref}[1]{\rw@boxref{refFrame}{refBack}{\rw@origCref{#1}}}
\makeatother

\icmltitlerunning{\PaperTitle}

\begin{document}

\twocolumn[
  \icmltitle{\PaperTitle}
  \PaperAuthorBlock
  \icmlkeywords{agent self-improvement, persistent worlds, role-worker decoupling, automated scientific discovery, agent evaluation}
  \vskip 0.3in
]
\printAffiliationsAndNotice{\PaperProjectNotice}

\addtocontents{toc}{\protect\setcounter{tocdepth}{-1}}

\begin{figure}[t]
\centering
\includegraphics[width=\linewidth]{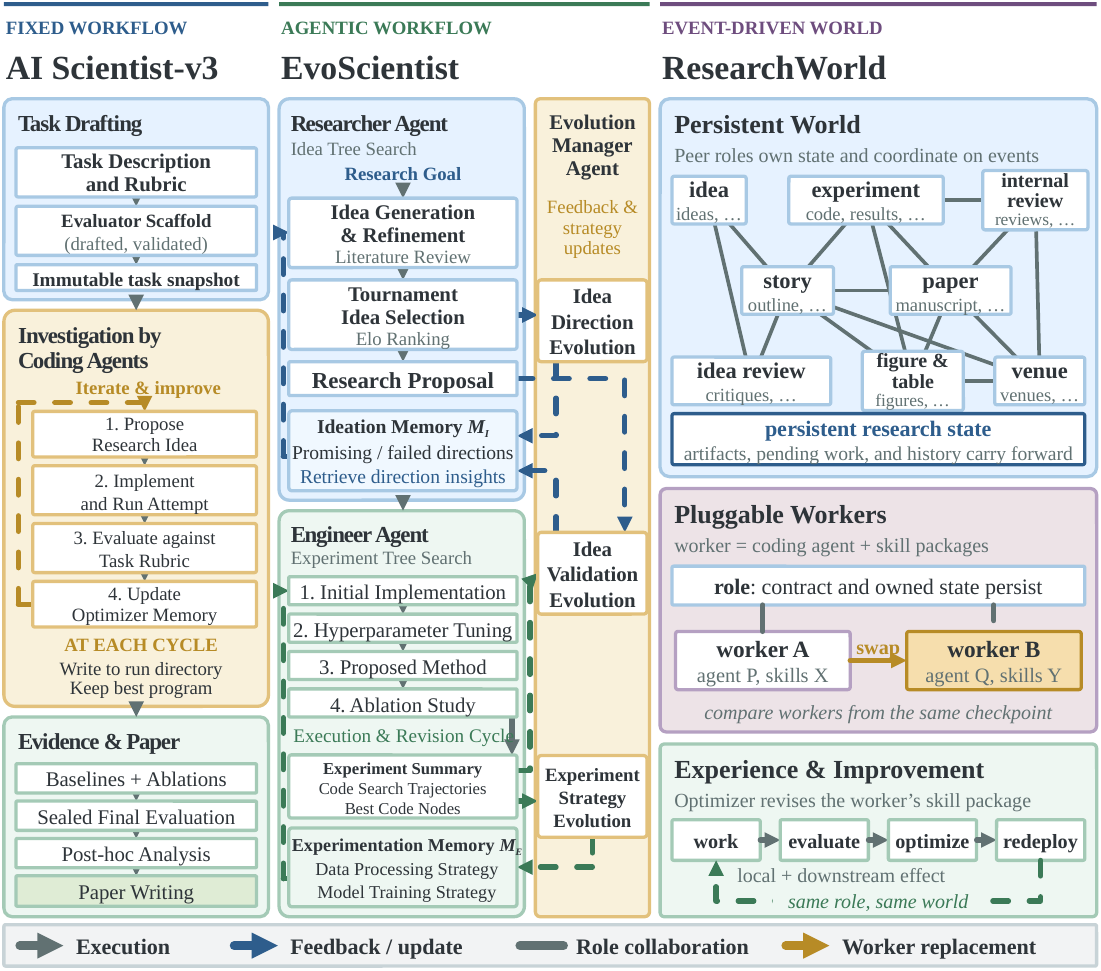}
\caption{\hfuzz=100pt
\textbf{\rw replaces prescribed workflows with an event-driven world of peer roles and pluggable workers.}
Left, AI Scientist-v3 \citep{lange2026agenticscientist} runs coding agents across fixed phases with trial memory, requiring full reruns.
Middle, EvoScientist \citep{lyu2026evoscientist} adds tree search and strategy memory inside a supervisor-led workflow without single-role isolation.
Right, \rw separates an eight-role world from pluggable workers (coding agent plus skills) for checkpoint swaps and skill distillation. The bottom legend marks execution, feedback, collaboration, and worker replacements.}
\label{fig:paradigms}
\end{figure}

\begin{abstract}
Coding agents increasingly automate research, yet current systems bind them into fixed pipelines, leaving open how to evaluate or improve individual steps. We propose \rw, an environment that models each study as a persistent, event-driven world of peer roles. Roles own project state and responsibilities, while coding agents act as replaceable workers that coordinate dynamically through events. Replacing a worker from a checkpoint measures both its local and final impact, and workers improve by distilling skills from benchmarks or completed runs. On 10 contamination-shielded NeurIPS~2026 tasks under Claude Sonnet~5.5, PDF review with the Stanford Agentic Reviewer scores \rw at 6.77 ($1.08\times$ source papers), surpassing EvoScientist (6.45) and AI Scientist-v3 (5.48) and approaching Claude Code (6.92). Complementing manuscript review, full-package verification of paper, code, results, and trajectory shows \rw consistently outperforms matched single agents on Claude Sonnet~5.5 and GPT-6.2~Sol, while distilled skills improve both \rw and single agents. We release our environment, tasks, and trajectories to advance AI research agents\PaperProjectAbstract.
\end{abstract}

\section{Introduction}
\label{sec:intro}

Coding agents now execute long-horizon tasks on their own \citep{yang2024sweagent}, making end-to-end scientific research from open problems to complete papers a natural next step \citep{lu2026endtoend}.
Yet advancing automated research goes beyond treating each study as an isolated one-off run.
Just as researchers refine their craft across projects, research agents should continually improve from accumulated experience, much as agents already distill skills \citep{wang2023voyager} or evolve code \citep{zhang2025dgm} from past runs.
Unlike coding or problem solving with immediate test feedback, however, scientific discovery spans a long chain of decisions without clear intermediate signals \citep{grace2026evals}.
A final paper score reflects only overall success, revealing little about which step failed or whether a local change helped.

Real research rarely moves in a straight line, yet current end-to-end systems still encode discovery as a prescribed workflow (\Cref{fig:paradigms}).
AI Scientist-v3 \citep{lange2026agenticscientist} and AutoResearchClaw \citep{liu2026autoresearchclaw} step across fixed stages, while recent systems embed evidence checks \citep{meng2026scientistone} or review loops \citep{nam2026scientisttwo} in staged pipelines or update memory under a central controller \citep{weng2026deepscientist} or supervisor-led sub-agents \citep{lyu2026evoscientist}.
Yet coding-agent design shows capabilities scale furthest without heavy hand-crafted workflows \citep{sutton2019bitter}, and fixed stages block revisiting assumptions when writing or review exposes a flaw.
Running one coding agent in a single session \citep{anthropic2025claudecode} removes stages, yet merges all roles into one unguarded trajectory.
Both designs also couple the study to its agents \citep{starace2025paperbench}, forcing full reruns for any change and leaving feedback sparse and costly.
We thus study how to organize research without pipelines while decoupling persistent roles from individual agents for in-place evaluation and improvement.

We introduce \rw, an environment where coding agents collaborate on research through events (\Cref{fig:paradigms}, \Cref{tab:capability}).
Rather than imposing a pipeline, \rw models a study as a persistent world of eight peer roles (idea, idea review, story, experiment, figure-and-table, paper, internal review, and venue) without a central orchestrator.
Any two neighboring roles communicate directly via events and assign work dynamically across a study.
At the same time, \rw decouples roles from workers.
Roles hold workspace state and contracts, whereas coding agents with skill packages act as replaceable workers, enabling mid-project agent swaps or skill additions without resetting surrounding peers.

Keeping state in persistent roles turns each worker into a unit of controlled evaluation.
Restoring a shared checkpoint replaces a target role's worker with contracts, prior artifacts, and peers fixed, measuring both local output shifts and how neighbors adapt up to the final research package.

The same role boundary turns each worker into a unit of continual improvement.
From role traces, \rw distills reusable guidance and verification scripts into role skills \citep{agrawal2025gepa} and redeploys the updated worker \citep{li2026codeskill}, drawing from benchmarks for auditing \citep{xi2025flaws}, drafting \citep{song2026paperorchestra}, causal analysis \citep{leban2026causalds}, or experiments \citep{kon2025expbench}, or directly from completed \rw runs.

To test end-to-end discovery and worker evaluation and improvement, we build 10 contamination-shielded tasks from published NeurIPS~2026 papers, blocking each source paper behind a time-bounded proxy \citep{garikaparthi2026researchgym}.
On Claude Sonnet~5.5, PDF review with the Stanford Agentic Reviewer \citep{stanford2025agenticreviewer} scores \rw at 6.77 ($1.08\times$ source papers), surpassing EvoScientist (6.45) and AI Scientist-v3 (5.48) and near Claude Code (6.92), mirrored by MLR-Judge \citep{chen2025mlrbench}.
To assess code and execution alongside the manuscript, we audit the full package of paper, code, results, and trajectory, where \rw wins 9 of 10 tasks over Claude Code on Claude Sonnet~5.5 and 7 of 10 over Pi \citep{zechner2026pi} on GPT-6.2~Sol.
Checkpoint swaps isolate local-to-final impact, and distilled skills lift \rw and single agents.
In summary, we make three contributions.
\begin{itemize}[leftmargin=*,itemsep=2pt,topsep=2pt]
    \item \textbf{An event-driven research world.} We decouple research from pipelines via eight state-owning peer roles and replaceable workers, beating source papers and workflow baselines on PDF review and single coding agents across both model backbones under package verification.

    \item \textbf{In-place worker evaluation and improvement.} We swap workers at shared checkpoints across 16 continuations to separate local and final impact, distilling transferable skills from benchmarks and world runs.

    \item \textbf{Shielded tasks and package verification.} We build 10 tasks from published NeurIPS~2026 papers behind a time-bounded proxy shield, combine PDF review with sandboxed package verification across three judge families, and attribute cost and review gates across roles.
\end{itemize}

\section{Related Work}
\label{sec:related}
We review AI scientist systems, the evaluation of research agents, and the improvement of agents from experience. \Cref{app:related-work} provides an extended discussion.

\paragraph{AI scientist systems.}
\begin{table}[b]
\centering
\scriptsize
\setlength{\tabcolsep}{1.0pt}
\renewcommand{\arraystretch}{1.06}
\caption{\textbf{\rw pairs non-pipeline peer coordination with persistent role state for worker evaluation and improvement.} Comparison across Claude Code \citep{anthropic2025claudecode}, AI Scientist-v3 \citep{lange2026agenticscientist}, EvoScientist \citep{lyu2026evoscientist}, and \rw (\MarkFull{} full support, \MarkHalf{} partial stage or log support without single-role isolation, \MarkNone{} no support).}
\label{tab:capability}
\begin{tabular}{@{}
    >{\raggedright\arraybackslash}m{3.06cm}
    *{4}{>{\centering\arraybackslash}m{1.22cm}}
@{}}
\toprule
& \makecell[c]{Claude\\Code}
& \makecell[c]{AI\\Scientist-v3}
& \makecell[c]{Evo-\\Scientist}
& \makecell[c]{Research-\\World} \\
\midrule
Non-pipeline coordination
    & \MarkHalf & \MarkNone & \MarkHalf & \MarkFull \\
Persistent, resumable state
    & \MarkHalf & \MarkFull & \MarkFull & \MarkFull \\
Per-role agent configuration
    & \MarkNone & \MarkHalf & \MarkHalf & \MarkFull \\
Mid-project single-role swap
    & \MarkNone & \MarkNone & \MarkHalf & \MarkFull \\
Single-role paper impact
    & \MarkNone & \MarkHalf & \MarkNone & \MarkFull \\
Improvement from experience
    & \MarkNone & \MarkNone & \MarkFull & \MarkFull \\
\bottomrule
\end{tabular}
\end{table}
On predefined tasks, systems such as AutoScientists \citep{gao2026autoscientists} and Continual AutoResearch \citep{qin2026continualautoresearch} run iterative loops to optimize target metrics.
Beyond task-level search, end-to-end systems automate discovery from ideas to papers \citep{lu2026endtoend}, guiding agents across staged workflows \citep{lange2026agenticscientist}, review loops \citep{nam2026scientisttwo}, or cross-run memory \citep{lyu2026evoscientist}.
Yet task loops stop short of full paper discovery, while end-to-end systems largely remain prescribed pipelines.
Even with recoverable state \citep{zhao2026scienceflow}, completing fixed stages neither guarantees scientific rigor \citep{kirgis2026openended} nor unties agents from the workflow.
As summarized in \Cref{tab:capability}, \rw replaces prescribed pipelines with flat peer roles that coordinate directly through events.
At the same time, each persistent role owns its workspace state and contract, keeping any role's coding-agent worker replaceable mid-project.

\paragraph{Evaluating research agents.}
Whole-task benchmarks score paper replication \citep{starace2025paperbench}, engineering \citep{chan2025mlebench}, and paper-derived tasks \citep{garikaparthi2026researchgym} or environments \citep{lu2026scientistworld}, alongside trajectory diagnosis \citep{fei2026autoresearcheval}.
At a finer grain, subtask suites isolate paper drafting \citep{song2026paperorchestra}, flaw auditing \citep{xi2025flaws}, or scoped experiments \citep{kon2025expbench}.
However, whole-task scores judge only completed runs, often via automated PDF review \citep{li2026llmreviewer} without checking code or assigning role credit.
Isolated subtask suites, in turn, drop live project context and miss how neighboring roles adapt.
\rw instead evaluates workers in place inside an active study.
Restoring a shared checkpoint swaps only the target worker, measuring both local role output and verified full-package impact.

\paragraph{Improving agents from experience.}
Self-evolving agents rewrite their own code \citep{zhang2025dgm}, edit scaffolds \citep{robeyns2025sica}, or adapt update rules \citep{zhang2026hyperagents}.
Lighter methods tune prompts \citep{agrawal2025gepa} and contexts \citep{zhang2025ace} from traces, or distill trajectories into reusable skills \citep{li2026codeskill}.
Most such loops need fast verifiers absent in full studies, and raw cross-task memory alone fails to lift final quality \citep{qin2026continualautoresearch}.
\rw treats persistent roles as localized units of continual improvement.
It distills role skills from public benchmarks or completed world trajectories, then redeploys the updated worker in its target role.

\section{ResearchWorld}
\label{sec:method}
\begin{figure}[t]
\centering
\includegraphics[width=\linewidth]{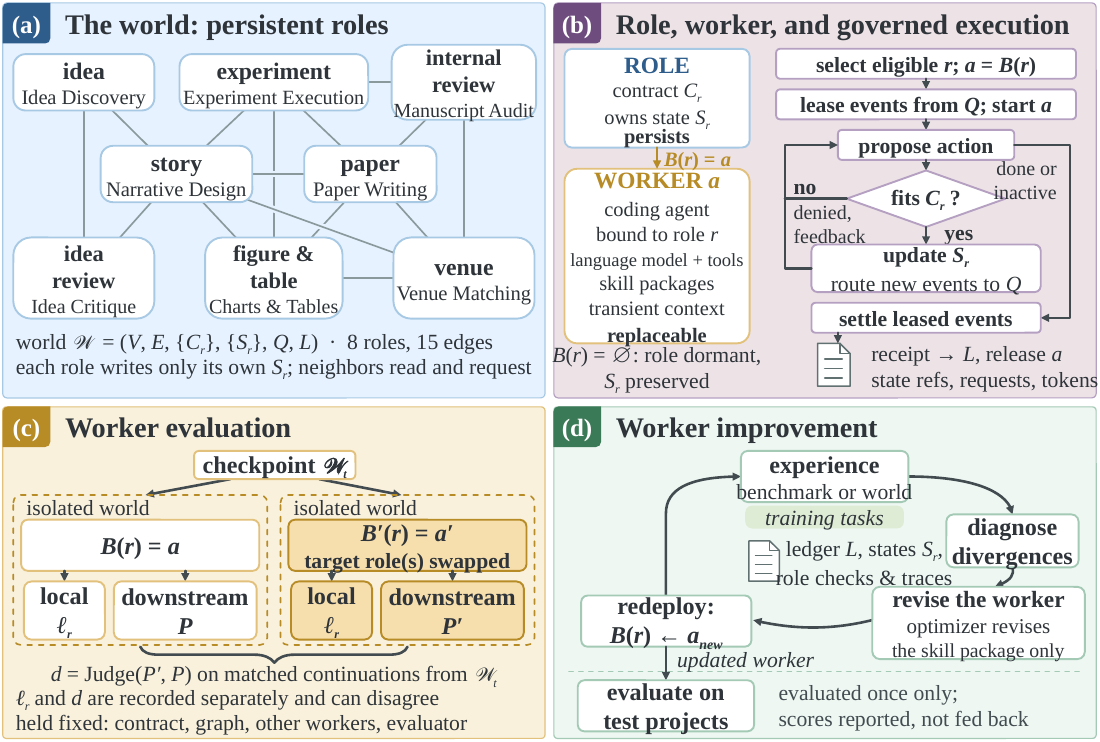}
\caption{\textbf{Peer roles, governed execution, and worker evaluation and improvement in \rw.}
(a) Eight peer roles (idea, idea review, story, experiment, figure \& table, paper, internal review, and venue) own workspace states $S_r$ across 15 collaboration edges without a central orchestrator.
(b) Worker $a = B(r)$ leases events from $Q$ and updates $S_r$ via actions permitted by contract $C_r$, logging turns to ledger $L$.
(c) Branching from checkpoint $\state_t$ under swapped binding $B'$ yields packages $(P, P')$, recording local role verdict $\ell_r$ and package verdict $d = \operatorname{Judge}(P', P)$.
(d) From training traces in $L$, $S_r$, and role checks, a skill optimizer revises only the skill package and tests $a_{\mathrm{new}}$ once.}
\label{fig:method}
\end{figure}

This section presents \rw, organizing research without pipelines via a persistent world, peer roles, and replaceable workers (\Cref{fig:method}).
The world holds all project artifacts, pending events, and execution history.
Within it, durable peer roles own the state they produce and coordinate directly on events.
Skill-equipped coding agents act as workers executing these roles.
Because roles retain state while workers stay replaceable, changing one role's worker enables controlled evaluation and continual improvement inside an active study.
\Cref{sec:world} defines roles and state, \Cref{sec:execution} specifies execution, and \Cref{sec:evaluation}--\Cref{sec:improvement} detail worker evaluation and improvement.

\subsection{Persistent Roles and Research State}
\label{sec:world}

At step $t$, the world state $\state_t$ comprises a peer-role graph $(V, E)$, role-level contracts and workspaces, and shared coordination records.
Each role $r \in V$ carries a contract $C_r$ and an owned workspace state $S_r$.
The contract $C_r$ defines the role's responsibility, bounds what its worker may observe and execute, and specifies required deliverables and local checks.
Because $C_r$ belongs to the role rather than the worker, these boundaries stay invariant across worker replacements.
Only role $r$ writes to $S_r$, preventing cross-role overwrites.
Across the world, a pending event queue $Q$ tracks active requests and an append-only ledger $L$ logs every invocation's state references, model calls, and tokens, giving $\state_t = (V, E, \{C_r\}_{r \in V}, \{S_r\}_{r \in V}, Q, L)$.

Unlike stage pipelines or graph-learning controllers \citep{zhuge2024gptswarm}, collaboration edges $E$ connect flat peer roles without a central orchestrator, keeping topology invariant across comparisons.
Across any edge, neighboring roles read committed state and exchange structured event requests such as issues or reviews, while the owning role alone updates $S_r$.
Concretely, our reference world instantiates $|V|=8$ roles (idea, idea review, story, experiment, figure-and-table, paper, internal review, and venue) connected across 15 collaboration edges (\Cref{fig:method}a, \Cref{app:implementation}).

\subsection{Project Execution}
\label{sec:execution}

To execute a study over this role graph, \rw binds each active role to a worker $a$ pairing a coding agent with role skill packages.
A binding $B$ maps each role $r \in V$ to $a = B(r)$, leaving any unbound role ($B(r) = \varnothing$) dormant with $S_r$ preserved.
Replacing $B(r)$ leaves $C_r$ and $S_r$ intact, allowing the incoming worker to reconstruct transient context from recorded artifacts.
Once roles are bound, execution runs as an event-driven loop to produce a research package $P$ of compiled manuscript, LaTeX source, code, results, and trajectory (\Cref{fig:method}b, \Cref{app:protocol}).
In each pass, the runtime selects an idle role $r$ with ready events in $Q$, leases them to $B(r)$, and checks proposed actions against $C_r$.
Permitted actions update $S_r$ and route events to neighbors, whereas denied actions return feedback without changing $S_r$.
Each finished invocation appends a cost and state receipt to $L$ and checkpoints $\state_t$.
Because roles wake on neighbor events rather than a linear schedule, connected peers iterate freely as critiques trigger new experiments or empirical findings reshape the research story.

\subsection{Worker Evaluation}
\label{sec:evaluation}

Observing only a run's final paper entangles one agent's work with every other role.
\rw instead evaluates a modified binding $B'$ on roles $R \subseteq V$ in place by branching from a shared checkpoint $\state_t$ (\Cref{fig:method}c).
Contracts $\{C_r\}$, edges $E$, prior states $\{S_r\}$, the evaluator, and peer workers on $V \setminus R$ stay fixed between $B$ and $B'$.
Continuing both branches from $\state_t$ yields paired research packages $P = P(\state_t, B)$ and $P' = P(\state_t, B')$.

We evaluate each worker replacement at two complementary scopes (\Cref{sec:exp-evaluate}).
At the role boundary, a local role judge returns a verdict $\ell_r$ for each modified role $r \in R$ by comparing its post-checkpoint workspace $S_r$ and execution logs between $B'$ and $B$ against $C_r$'s criteria.
At the project level, a sandboxed package judge audits and compares the paired research packages $(P', P)$ across the compiled manuscript, code, result files, and execution trajectory via
\begin{equation}
d(\state_t, B \to B') = \operatorname{Judge}\bigl(P(\state_t, B'),\, P(\state_t, B)\bigr).
\label{eq:worker-effect}
\end{equation}
Unlike isolated role checks, $d$ captures how peers in $V \setminus R$ adapt to the replaced worker's outputs.
Local and package verdicts can thus differ in sign.
A local gain can fade in later drafting, while an early empirical gap can prompt neighboring roles to narrow claims and add checks.

\subsection{Worker Improvement}
\label{sec:improvement}

Persistent role boundaries also turn each worker into a localized unit of continual improvement (\Cref{fig:method}d).
From recorded traces in ledger $L$, workspace states $S_r$, and contract checks, \rw's skill optimizer revises only the role's skill package \citep{agrawal2025gepa} and context routing \citep{zhang2025ace}.
Each distilled package stores inspectable Markdown guidance and optional Python verification scripts while the coding agent and language model stay fixed.
Rebinding the updated worker $a_{\mathrm{new}}$ into role $r$ forms $B'$ for evaluation on unseen projects under the same role graph (\Cref{sec:exp-bench}--\Cref{sec:exp-world}).
Training trajectories for skill distillation come from two complementary experience sources \citep{li2026codeskill}.
Benchmark experience uses inexpensive public single-role benchmark suites isolating one responsibility, whereas world experience uses completed \rw projects directly.
For world experience, projects partition into disjoint training and evaluation sets so distillation inspects only completed training worlds and tests $a_{\mathrm{new}}$ once on held-out projects.
Equipping only the target role's worker with the distilled skill package preserves modular role boundaries without inflating neighboring roles' prompts or workspace contexts.

\section{Experiments}
\label{sec:experiments}

We evaluate \rw on 10 shielded tasks under Claude Sonnet~5.5 and GPT-6.2~Sol (\Cref{sec:exp-setup}).
\Cref{sec:exp-research} scores end-to-end work via manuscript review and package verification alongside effort against single agents, EvoScientist, and AI Scientist-v3.
In \Cref{sec:exp-evaluate}, 16 continuations branch from shared checkpoints $\state_t$ to compare local verdicts $\ell_r$ with package verdicts $d$.
We then distill role skills from public single-role benchmarks (\Cref{sec:exp-bench}) and completed \rw trajectories (\Cref{sec:exp-world}).

\subsection{Experimental Setup}
\label{sec:exp-setup}

\begin{figure*}[t]
\centering
\includegraphics[width=\textwidth]{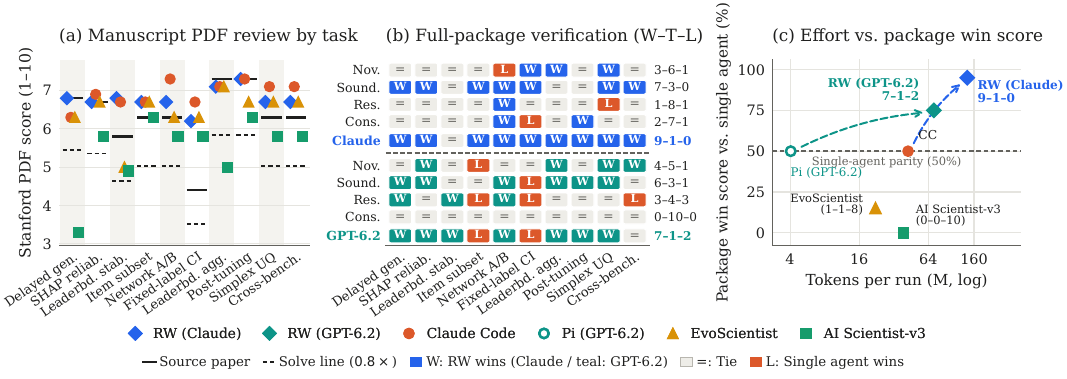}
\caption{\textbf{End-to-end research performance and token effort across Claude Sonnet~5.5 and GPT-6.2~Sol.} (a) Per-task Stanford PDF score $s(p) \in [1,10]$ under Claude Sonnet~5.5 against reference source papers (solid) and $0.8\times$ solve lines (dashed). (b) Two-order package-judge verdicts across paper, code, results, and trajectory (\texttt{W} \rw wins, \texttt{=} tie, \texttt{L} single agent wins, right \texttt{W--T--L} totals) on all 10 tasks under Claude Sonnet~5.5 (blue, $9$--$1$--$0$ over Claude Code) and GPT-6.2~Sol (teal, $7$--$1$--$2$ over Pi). (c) Tokens per run (M, log) versus package win score $(W + 0.5T)/10$ against the matched single-agent parity line ($50\%$) across both models.}
\label{fig:phase1}
\end{figure*}

Evaluating open-ended research agents requires technical questions whose answers cannot be retrieved online \citep{garikaparthi2026researchgym}.
We construct 10 contamination-shielded tasks from published NeurIPS~2026 papers to evaluate \rw across external baselines, role ablations, checkpoint swaps, and offline skill distillation under both model backbones (\Cref{app:e2e-tasks}--\Cref{app:scoring}).

\paragraph{Tasks and contamination shield.}
Each task builds on a NeurIPS~2026 CPU paper screened for public PDFs and registration-free public data (\Cref{app:task-packages}).
Five tasks study evaluation methodology (leaderboard stability, leaderboard aggregation, item-subset prediction, post-tuning inflation, and cross-benchmark prediction) and five study machine learning and statistics (delayed generalization, SHAP reliability, network A/B testing, fixed-label intervals, and simplex conformal UQ).
Each paper splits into a candidate package (open question, pre-cutoff starter literature, public data links, resource limits, and reproducibility contract) and a private evaluator package holding the source paper (shielded from agents), cutoff date, rubric, and blocklist.
All model and web traffic traverses an auditing proxy that blocks listed URLs, disables provider search, and bounds queries before each task's earliest public artifact, with zero leaks across all 60 counted end-to-end runs (\Cref{app:shield}).

\paragraph{Model backbones and baselines.}
We evaluate two foundation model backbones (\Cref{app:systems}).
Under Claude Sonnet~5.5, every role in \rw runs an unmodified Claude Code worker \citep{anthropic2025claudecode}, compared against a single continuous Claude Code session, sequential four-phase AI Scientist-v3 \citep{lange2026agenticscientist}, and supervisor-led EvoScientist \citep{lyu2026evoscientist}.
Under GPT-6.2~Sol, every role in \rw runs an unmodified Pi worker \citep{zechner2026pi}, compared against a single continuous Pi session.
Matching the coding agent, model, reasoning effort, and proxy shield between \rw and its single-agent baseline under each backbone separates role-state organization from agent scaffolding (\Cref{app:systems-list}), while four- and two-role worlds ablate role granularity on four tasks (\Cref{app:role-ablation}).
Every run uses high reasoning effort under a 7-day task cap with up to 4 CPUs and 16\,GB RAM per container (\Cref{app:conditions}).

\begin{table}[b]
\centering
\caption{\textbf{End-to-end performance and effort across 10 tasks by model backbone} (\Cref{app:cost}). Package-judge \texttt{W--T--L} and win score $(W + 0.5T)/10$ vs.\ matched single agent (\texttt{ref.}), alongside mean tokens (M), net hours, and requests per run.}
\label{tab:main}
\label{tab:phase1-summary}
\scriptsize
\setlength{\tabcolsep}{3.1pt}
\renewcommand{\arraystretch}{1.02}
\begin{tabular}{@{}llccrrr@{}}
\toprule
 & & \multicolumn{2}{c}{\textbf{Package judge}} & \multicolumn{3}{c}{\textbf{Effort per run}} \\
\cmidrule(lr){3-4}\cmidrule(lr){5-7}
\textbf{Model} & \textbf{Method} & \textbf{W--T--L} & \textbf{Win \%} & \textbf{Tok.} & \textbf{Net h} & \textbf{Req.} \\
\midrule
\multirow{4}{*}{Claude} & \rw & \textbf{9--1--0} & \textbf{95\%} & 139.7 & 11.0 & 1{,}894 \\
 & Claude Code & ref. & 50\% & 42.6 & 7.0 & 197 \\
 & EvoScientist & 1--1--8 & 15\% & 22.2 & 4.9 & 151 \\
 & AI Scientist-v3 & 0--0--10 & 0\% & 38.9 & 2.7 & 403 \\
\midrule
\multirow{2}{*}{GPT-6.2} & \rw & \textbf{7--1--2} & \textbf{75\%} & 71.5 & 2.5 & 755 \\
 & Pi & ref. & 50\% & 4.1 & 0.4 & 69 \\
 
\bottomrule
\end{tabular}
\end{table}

\paragraph{Checkpoint and skill-distillation protocol.}
For in-place worker evaluation (\Cref{sec:exp-evaluate}), we branch modified bindings $B'$ and control $B$ from the shared checkpoint $\state_t$ across four tasks spanning both themes (SHAP reliability, network A/B testing, leaderboard aggregation, and cross-benchmark prediction, \Cref{app:substitution}).
For worker improvement (\Cref{app:improvement}), a sandboxed Claude Opus~5.5 skill optimizer writes static role packages from training traces without accessing test papers, package-judge prompts, rubrics, or verdicts, testing each package once without task selection.
Benchmark distillation (\Cref{sec:exp-bench}) uses 16 items across eight public single-role benchmark suites for writing, auditing, and experiments (\Cref{app:improvement-benchmarks}).
World distillation (\Cref{sec:exp-world}) splits the 10 tasks into two area-balanced five-task folds, distilling role packages under 10-gram anti-leakage checks from one fold's completed \rw workspaces and logs before evaluating once on the held-out five-task fold (\Cref{app:improvement-folds}).

\paragraph{Evaluation metrics and verifiers.}
We evaluate runs from two complementary angles of manuscript and package quality.
At the manuscript level, we score delivered papers across both model backbones via PDF review \citep{li2026llmreviewer} with the Stanford Agentic Reviewer \citep{stanford2025agenticreviewer} and cross-check all 70 PDFs with MLR-Judge \citep{chen2025mlrbench} under Gemini~4 Carbon and GPT-6 Astra.
Comparing $s(p_\tau) \in [1,10]$ against each reference source paper $s(p^\star_\tau)$ (\Cref{app:reviewer}) defines
\begin{equation}
\rho_\tau = \frac{s(p_\tau)}{s(p^\star_\tau)},
\label{eq:ratio}
\end{equation}
where task $\tau$ is solved at $\rho_\tau \ge 0.8$.
At the deliverable level, we inspect paper, code, outputs, and trajectory in a read-only sandbox (\Cref{app:ranking}).
Grounded in rubric scoring \citep{albatarni2026aes}, replication grading \citep{starace2025paperbench}, and agent-as-a-judge verification \citep{zhuge2025agentjudge}, our package judge $\operatorname{Judge}(P', P)$ traces headline claims to outputs, code, and logs across 14 checks and compares novelty, soundness, results, and consistency in both orders \citep{zheng2023mtbench}.
An aligned local role judge $\ell_r$ (\Cref{app:local-judge}) compares role $r$'s workspace $S_r$ and logs across four role criteria in both orders.
In both verifiers, agreed criteria score $\pm 1$ while ties and splits score $0$, giving margins in $\{-4,\dots,4\}$ summarized across tasks as wins--ties--losses (\texttt{W--T--L}) alongside $0$--$3$ grades, provenance checks, and ledger $L$ (\Cref{app:cost}).
On 16 planted-defect packages, all three judge families detect 15/16 flaws (15/15 code and scientific), and 10 identical-package A/A checks score 10/10 ties (40/40 criteria, zero false positives).

\subsection{Research Performance and Cost}
\label{sec:exp-research}
\label{sec:exp-cost}

\begin{figure*}[t]
\centering
\includegraphics[width=\textwidth]{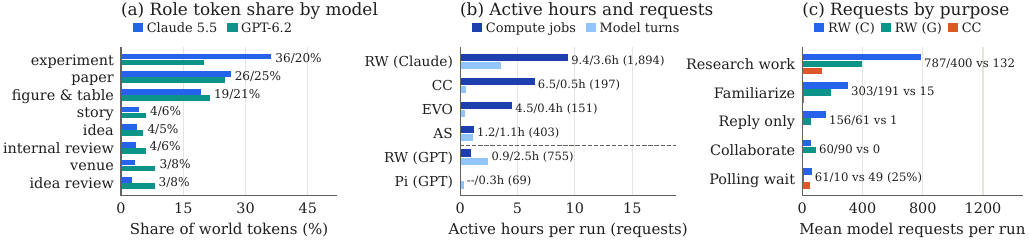}
\caption{\textbf{\rw concentrates token use and model requests in substantive research across both Claude Sonnet~5.5 and GPT-6.2~Sol.} (a) Share of world tokens across the eight roles under Claude Sonnet~5.5 (blue) and GPT-6.2~Sol (teal). (b) Compute-job and model-turn hours across six conditions (\texttt{EVO} EvoScientist, \texttt{AS} AI Scientist-v3, right labels list \texttt{compute/model\,h (requests)}, with \texttt{-{}-} where Pi lacks a separate job timer). (c) Mean model requests per run across five main purposes (omitting $\le 3\%$ overhead) over 10 profiled runs for \rw on Claude (\texttt{RW (C)}) and GPT-6.2 (\texttt{RW (G)}) versus Claude Code (\texttt{CC}, \Cref{app:cost-purpose}).}
\label{fig:roles}
\end{figure*}

At the manuscript level, we score delivered papers across both backbones with PDF review (\Cref{fig:phase1}a, \Cref{app:per-task}).
Under Stanford review on Claude Sonnet~5.5, \rw solves all 10 tasks at 6.77 ($\rho = 1.08$), matching or beating 9 source papers while surpassing EvoScientist (6.45, $\rho = 1.03$) and AI Scientist-v3 (5.48, $\rho = 0.88$), whose fixed pipeline truncates longer studies.
Claude Code reaches 6.92, GPT-6.2~Sol \rw and Pi both solve all 10 tasks at 6.42 ($\rho = 1.03$) and 6.53 ($\rho = 1.04$), and open-source MLR-Judge \citep{chen2025mlrbench} mirrors these ratings across both models (7.50 vs.\ 7.00 on Gemini~4~Carbon and 6.20 vs.\ 6.10 on GPT-6~Astra on GPT-6.2~Sol, matching published source papers, \Cref{app:per-task}).

At the deliverable level, sandboxed package verification audits code, outputs, and trajectories across both models (\Cref{fig:phase1}b,c, \Cref{tab:main}).
Against its matched single agent, \rw wins 9--1--0 on Claude Sonnet~5.5 ($+9$ grade, holding at 9--0--1 on topology-stripped traces and 7--2--1 on all-4-core/16\,GB reruns) and 7--1--2 on GPT-6.2~Sol (10/10 order agreement).
Three-family judging yields a 10--0--0 majority vote on Claude ($p = 0.0020$, 22--8--0 pooled soundness across Opus~5.5 9--1--0, GPT-6.2~Astra 9--1--0, and Gemini~4~Carbon 7--1--2) and 8--0--2 on GPT-6.2~Sol (Opus 7--1--2, Astra 9--0--1, Gemini 8--0--2, \Cref{app:ranking-results}).
Against Claude Code, EvoScientist (1--1--8) and AI Scientist-v3 (0--0--10) trail, while eight-role worlds beat four- and two-role ablations (7--1--0 Claude, 4--3--1 GPT-6.2~Sol, where dropping planning and writing raises Claude mismatches from 3.6\% to 15.3\%, \Cref{app:role-ablation}).
Traced headline claims match code on 91.1\% of Claude \rw samples (vs.\ 88.3\% in Claude Code) and 94.2\% on GPT-6.2~Sol (113/120 vs.\ 57.3\% in Pi), supporting $2.3\times$ more verified claims (686 vs.\ 300) at 0.7\% discrepancies (5/686, zero unsourced claims).

\begin{table*}[t]
\centering
\caption{\textbf{Checkpoint worker replacements separate local role shifts from downstream package outcomes across 16 continuations} (\Cref{app:substitution}). From shared checkpoints $\state_t$ on four tasks per model (Claude Sonnet~5.5, GPT-6.2~Sol), modified bindings $B'$ (weaker experimenter or five-role open-source skills) are compared with control $B$ via local role points ($\ell_r$) and final package verdicts ($d$).}
\label{tab:evaluate}
\label{tab:pilot}
\scriptsize
\setlength{\tabcolsep}{3.6pt}
\renewcommand{\arraystretch}{1.04}
\begin{tabularx}{\textwidth}{@{}>{\raggedright\arraybackslash}p{2.58cm}>{\raggedright\arraybackslash}p{2.95cm}>{\raggedright\arraybackslash}p{2.95cm}>{\raggedright\arraybackslash}p{2.52cm}>{\raggedright\arraybackslash}X@{}}
\toprule
\textbf{Outcome pattern} & \textbf{Model, tasks \& arm ($B'$)} & \textbf{Local role verdict ($\ell_r$)} & \textbf{Final package ($d$)} & \textbf{Audited mechanism across roles} \\
\midrule
Local flaw $\to$ paper flaw & Claude (3 tasks, Haiku), GPT-6.2 (4 tasks, Terra) & Control leads exp.\ 13--7--4 (Haiku, 4--5--3 final) and 11--4--1 final (Terra) & \textbf{Control wins 6--1--0} (3--0--0, 3--1--0) & Weaker experimenters narrow evaluation matrices, miss baselines, or omit theoretical crossovers, propagating into $d$. \\
Skill gain $\to$ paper gain & Claude (network A/B, SHAP, open-source skills) & Skills lead downstream paper and review roles & \textbf{Skills win 2--0--0} & Skills cut failed jobs (2 vs.\ 8) on network A/B and bound SHAP claims strictly to verified estimators. \\
Downstream polish vs.\ core limits & Claude (2 ties), GPT-6.2 (4 tasks, open-source skills) & Skills win fig./paper/review ($+18$ net final pts., GPT-6.2) & \textbf{Arm 0--4--2} (Claude 0--2--0, GPT-6.2 0--2--2) & Stronger presentation offsets untuned baselines on two ties, but cannot rescue $-1$ net point each in idea and experiment on GPT-6.2. \\
Collaborative compensation ($\ell_r \neq d$) & Claude (SHAP reliability, Haiku~5.5) & Control wins design/exec., Haiku wins hand-off & \textbf{Haiku wins 2--0} (soundness, consistency) & Rapid smaller jobs prompt story to reopen claim scoping 5.1\,h sooner and narrow overstated claims. \\
\midrule
\textbf{Claude totals ($n=8$)} & Haiku exp.\ / 5-role open-source skills & Arm--tie--ctrl (exp.\ 6--8--18, 5 roles 50--77--33) & \textbf{Ctrl.\ 3--0--1}, \textbf{Arm 2--2--0} & Every Haiku swap shifts $d$, while open-source skills lead paper 9--0 without package losses. \\
\textbf{GPT-6.2 totals ($n=8$)} & Terra exp.\ / 5-role open-source skills & Arm--tie--ctrl (exp.\ 9--5--18, 5 roles 52--80--28) & \textbf{Ctrl.\ 3--1--0}, \textbf{Arm 0--2--2} & Completion $\ell_r$ matches all three decisive Terra package wins (one tie) and localizes skill losses to idea and experiment. \\
\bottomrule
\end{tabularx}
\end{table*}

In terms of cost, these rigor gains carry higher token spend per run under the shared 7-day cap (139.7M vs.\ 42.6M on Claude and 71.5M vs.\ 4.1M on GPT-6.2~Sol), as single sessions stop early without peer review gates (\Cref{fig:roles}, \Cref{app:cost}).
Expanding single-agent compute on four tasks via three-round self-audit (3--1--0 Claude, 3--0--1 GPT-6.2) or best-of-three selection (3--0--1 GPT-6.2) keeps \rw ahead 9--1--2 with zero soundness losses (\Cref{app:cost-condition}).
Direct research takes 56\% of requests on Claude and 53\% on GPT-6.2 ($6.0\times$ Claude Code's 132), cutting polling from 25\% to 4\% and 1\% while familiarization takes 21\%--25\% (\Cref{fig:roles}c).
Producing roles (experiment, paper, figure-and-table) use 81.9\% and 66.3\% of tokens (\Cref{fig:roles}a), direct work takes 62\%--70\% of model time, and specialist roles reject 31.0\% (57/184) of Claude pull requests to drive self-correction (\Cref{app:implementation}).

\subsection{Worker Evaluation}
\label{sec:exp-evaluate}
\label{sec:exp-substitution}

Beyond end-to-end runs, shared checkpoints isolate mid-project worker swaps.
Branching from $\state_t$ compares $B'$ against control $B$ on the four tasks across both models (16 continuations, \Cref{tab:evaluate}, \Cref{app:substitution}).
A model arm swaps a weaker model into the experiment role (Claude Haiku~5.5 or GPT-6.1~Terra), while a skill arm installs role-matched open-source skill packages in idea \citep{orchestra2026airesearchskills}, experiment and figure-and-table \citep{kdense2026scientificskills}, and paper and internal review \citep{kdense2026scientificwriter}.

\begin{table}[b]
\centering
\caption{\textbf{End-to-end impact of distilled skill packages by model backbone} (\Cref{app:improvement}). Task \texttt{W--T--L} against the unequipped control system and primary audited effect (percentages report traced or source-matched claims, and \texttt{Paper} equips only \rw's paper role from shared pre-writing checkpoints).}
\label{tab:improve}
\scriptsize
\setlength{\tabcolsep}{2.2pt}
\renewcommand{\arraystretch}{0.98}
\begin{tabularx}{\columnwidth}{@{}llcc>{\raggedright\arraybackslash}X@{}}
\toprule
\textbf{Model} & \textbf{Deploy.} & \textbf{$n$} & \textbf{W--T--L} & \textbf{Primary audited effect} \\
\midrule
\multirow{4}{*}{Claude} & Bench.\ $\to$ RW & 10 & \textbf{7--1--2} & Leads all four criteria ($+4$ grade) \\
 & World $\to$ RW & 10 & \textbf{5--1--4} & Soundness lead, 0 cons.\ loss \\
 & World $\to$ CC & 10 & \textbf{7--1--2} & Zero snd./res./cons.\ losses (98.3\%) \\
 & World $\to$ Paper & 6 & 3--0--3 & Consistency 3--3--0, novelty 0--1--5 \\
\midrule
\multirow{2}{*}{GPT-6.2} & World $\to$ Pi & 10 & \textbf{6--1--3} & Soundness 4--5--1, 0/285 flagged \\
 & Dual $\to$ Pi & 10 & \textbf{6--0--4} & Soundness 5--4--1, 72.1\% verified \\
\bottomrule
\end{tabularx}
\end{table}

Three mechanisms emerge across both models.
First, uncompensated experimental deficits propagate to the final paper, where control outperforms the weaker experimenter on six of eight swaps with one tie and matches completion $\ell_r$ on all three decisive GPT-6.2~Sol package wins.

Second, five-role open-source skills elevate downstream presentation and review without rescuing upstream gaps.
They win or tie on Claude Sonnet~5.5 (cutting failed jobs from 8 to 2 on network A/B), yet lose two GPT-6.2~Sol tasks where $+18$ net points in review and writing cannot offset $-1$ net point each in upstream idea and experiment.

Third, tracking $\ell_r$ at hand-off and completion across 16 continuations shows how event-driven collaboration reshapes local shifts (\Cref{app:substitution-results}).
On Claude, hand-off verdicts match $d$ (0/4 flips) before multi-round review causes three completion reversals, whereas early Terra hand-off leads on two GPT-6.2~Sol tasks vanish as design limits surface.
On SHAP reliability, Haiku's faster smaller jobs prompt story and idea to reopen claim scoping 5.1 hours sooner, turning weaker local craft into a 2--0 package win (\Cref{app:case}).
Swapping internal review to Haiku~5.5 on four Claude tasks likewise yields a 3--0--1 control lead despite Haiku leading local checklist points (20--12--0), while 12 multi-seed A/A control pairs rank transitively without cycles (\Cref{app:substitution-results}).

\subsection{Improvement from Benchmark Experience}
\label{sec:exp-bench}
\label{sec:exp-improve}
\label{sec:exp-improvement}

\begin{figure*}[t]
\centering
\includegraphics[width=\textwidth]{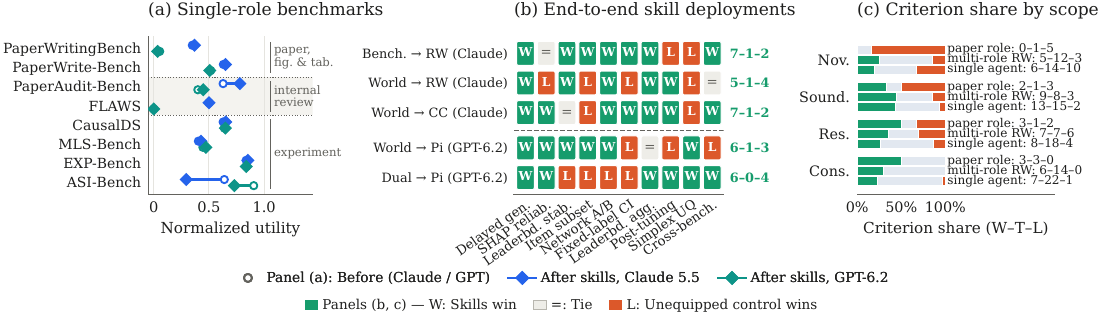}
\caption{\textbf{Distilled skill packages strengthen single coding agents and multi-role Claude worlds within role-isolated boundaries.} (a) Normalized $[0,1]$ utility across the 16 training items of eight single-role benchmarks before (open circles) and after (filled diamonds) single-benchmark distillation under Claude Sonnet~5.5 (blue) and GPT-6.2~Sol (teal). (b) Per-task package-judge outcomes (\texttt{W} skills win, \texttt{=} tie, \texttt{L} unequipped control wins, totals at right) across all five complete 10-task deployments of benchmark, world, or dual-source skill packages into \rw or a single coding agent. (c) Criterion win--tie--loss shares grouped by deployment scope across paper-role continuations ($n=6$), multi-role Claude \rw worlds ($n=20$), and single coding agents ($n=30$, \Cref{app:improvement}).}
\label{fig:improvement}
\end{figure*}

Whereas \Cref{sec:exp-evaluate} tests fixed open-source skills, we next verify whether role skills can be distilled directly from execution traces.
We distill 16 trajectories from eight public single-role benchmarks (\Cref{sec:exp-setup}, \Cref{app:improvement-benchmarks}) into Markdown packages for experiment, internal review, paper, and figure-and-table under 10-gram anti-leakage checks.
On the 16 training items (\Cref{fig:improvement}a), distillation lifts six of eight benchmarks on Claude (confirmed by 96 multi-seed runs) and PaperAudit-Bench, MLS-Bench, and CausalDS on GPT-6.2, while 104 held-out GPT-6.2 evaluations across six suites confirm auditing and writing gains (10/10 up on PaperAudit-Bench, 0.39 to 0.50 F1) beside tighter standalone experiment suites (\Cref{app:improvement-benchmarks}).

On the 10 zero-overlap NeurIPS~2026 projects, redeploying these benchmark-distilled packages into matching \rw roles wins 7--1--2 under Claude Sonnet~5.5, leading all four criteria ($+4$ net graded margin, \Cref{fig:improvement}b, \Cref{tab:improve}).
On GPT-6.2~Sol, two-item benchmark variance (\Cref{fig:improvement}a) motivates combining broader single-role benchmarks with completed unseen world trajectories.

\subsection{Improvement from World Experience}
\label{sec:exp-world}

Role skills can also be distilled directly from completed \rw studies without standalone benchmarks.
In each fold (\Cref{sec:exp-setup}, \Cref{app:improvement-folds}), skill distillation reads only the role workspaces and logs of five completed tasks without scores or source papers and deploys those packages once on the five unseen tasks.

Under Claude Sonnet~5.5, held-out world skills win 5--1--4 across all 10 \rw tasks and 7--1--2 in Claude Code (86.8\% to 98.3\% traced claims, \Cref{fig:improvement}b), backed by non-Anthropic GPT-6.2~Astra re-judging (5--2--3 and 7--2--1, \Cref{app:improvement-folds}).
Equipping only the paper role before writing lifts consistency without aiding novelty (3--0--3, \Cref{fig:improvement}c, \Cref{tab:improve}), while whole-world local judgments across 12 pairs confirm gains center in internal review, figures, and paper.

Under GPT-6.2~Sol, role-aligned world distillation lifts single-session Pi to 6--1--3 across all 10 tasks (soundness 4--5--1, 0/285 flagged numbers), matching dual-source synthesis from 70 benchmark items and unseen world traces (6--0--4, soundness 5--4--1, 59.3\% to 72.1\% source-matched claims, \Cref{fig:improvement}b, \Cref{tab:improve}, \Cref{app:improvement-dual}).

Aggregated by scope (\Cref{fig:improvement}c), all 20 four-role Claude \rw worlds reach 12--2--6 with zero consistency losses (6--14--0), and all 30 equipped single-agent runs across both models reach 19--2--9 (13--15--2 soundness).
Together, these results show that \rw's persistent role boundaries support practical skill distillation from external benchmarks and completed worlds.

\section{Conclusion and Discussion}
\label{sec:discussion}
\label{sec:conclusion}

We introduced \rw, an environment that moves automated scientific research beyond prescribed pipelines and single-agent sessions into a persistent, event-driven world.
Rather than routing discovery through fixed stages or a central orchestrator, flat peer roles communicate directly through events and coordinate work dynamically across a study.
At the same time, \rw decouples persistent roles from the coding agents that execute them.
Each role retains its contract and exclusive workspace state, while skill-equipped coding agents act as replaceable workers that can be swapped, evaluated, and improved in place without resetting surrounding peers.

Experiments across 10 shielded NeurIPS~2026 tasks and two foundation model backbones show how this organization supports end-to-end discovery, worker evaluation, and continual improvement.
On manuscript-level PDF review under Claude Sonnet~5.5, \rw reaches published source-paper quality (6.77, $1.08\times$ source papers) alongside Claude Code (6.92) while surpassing workflow baselines EvoScientist (6.45) and AI Scientist-v3 (5.48).
When evaluating complete research packages of paper, code, results, and trajectory, \rw consistently outperforms matched single coding agents on both Claude Sonnet~5.5 (9--1--0, with a 10--0--0 three-family judge vote) and GPT-6.2~Sol (7--1--2), as well as reduced-role ablations.
Branching 16 continuations from shared checkpoints separates local role execution from downstream package impact, showing both how uncompensated experimental flaws propagate and how neighboring roles adapt to narrow overstated claims.
Using persistent role boundaries as learning targets, distilling traces from public role benchmarks or completed \rw runs produces inspectable skill packages that improve multi-role Claude worlds and single coding agents across both model backbones.

Four boundaries of our study point to natural extensions.
First, research quality is scored by automated manuscript and package verifiers rather than human experts, making calibration against blinded expert panels an important next step.
Second, despite stronger package-verified performance, \rw uses more tokens per run than single-session agents, leaving room to route routine coordination turns to lighter models and add adaptive closing gates across roles.
Third, our 10 tasks focus on CPU machine-learning and statistical questions under one resource allowance, leaving accelerator-scale training, multi-day simulations, and physical laboratory interfaces to future research.
Fourth, our improvement experiments use a simple offline skill distillation procedure to verify that role records support skill extraction, without dedicating design effort to optimizing the distillation method itself.
Overall, these four limitations largely reflect our current experimental and evaluation setup, allowing broader exploration while preserving \rw's core event-driven design.
More broadly, decoupling persistent roles from replaceable coding-agent workers turns \rw into a general, extensible open-source environment for evaluating and continually improving autonomous AI research agents.

\label{PaperMainTextEnd}

\bibliographystyle{icml2026}
\bibliography{refs}
\FloatBarrier

\clearpage
\onecolumn
\raggedbottom
\appendix
\crefalias{section}{appendix}
\crefalias{subsection}{appendix}
\crefalias{subsubsection}{appendix}
\addtocontents{toc}{\protect\setcounter{tocdepth}{2}}
\renewcommand{\contentsname}{Appendix}
\tableofcontents
\clearpage
\section{Related Work}
\label{app:related-work}

This appendix expands \Cref{sec:related} across AI scientist systems (\Cref{app:rw-systems}), evaluating research agents in ongoing projects (\Cref{app:rw-evaluation}), and improving research agents from experience (\Cref{app:rw-improvement}).

\subsection{AI Scientist Systems and Persistent Research Organization}
\label{app:rw-systems}

Automated scientific research spans two distinct scopes.
One family optimizes code or empirical metrics on predefined tasks without drafting full scientific manuscripts, including self-organizing experimental agent teams in AutoScientists \citep{gao2026autoscientists} and cross-task experiment loops in Continual AutoResearch \citep{qin2026continualautoresearch}.
A second family builds end-to-end idea-to-paper systems. The AI Scientist \citep{lu2026endtoend}, AI Scientist-v3 \citep{lange2026agenticscientist}, and AutoResearchClaw \citep{liu2026autoresearchclaw} organize ideation, experimentation, analysis, and writing into staged processes with feedback, while ScientistTwo runs a closed loop from problem specification through experiments, drafting, and simulated review \citep{nam2026scientisttwo}.
Several studies examine what such prescribed pipelines deliver.
Agents often complete the engineering of open-ended research while making limited progress on the question \citep{kirgis2026openended}, workflow completion does not ensure credibility \citep{wang2026workflowclosure}, diagnostic evaluation across 800 trajectories reveals missing self-check loops across scaffolds \citep{fei2026autoresearcheval}, and current systems often fit co-scientists better than standalone discovery \citep{bisht2026notbuilt}.
Agent Laboratory assists staged research \citep{schmidgall2025agentlab}, Co-Scientist debates hypotheses \citep{gottweis2025coscientist}, AgentRxiv studies shared preprints \citep{lu2025agentrxiv}, and DeepScientist \citep{weng2026deepscientist} and EvoScientist \citep{lyu2026evoscientist} retain findings across runs.
Interactive environments \citep{weidener2026rethinking} and ScienceFlow \citep{zhao2026scienceflow} keep recoverable state, and DISCOVERYWORLD tests embodied scientific agents \citep{jansen2024discoveryworld}.

Persistent research state supports memory retrieval, continuation across episodes, collaboration, and recovery.
\rw{} emphasizes its role when executors change, because binding state ownership and contracts to persistent roles makes retained work context directly usable for worker substitution and comparison.
Saving past artifacts alone does not define a controlled substitution, as one must specify which responsibilities an incoming executor takes over, which state it inherits, and under what conditions its outputs are judged.
During normal operation, world state and artifacts continue to evolve rather than staying frozen.
Comparisons of candidate workers branch from matched checkpoints and may diverge thereafter, whereas after redeployment an updated worker resumes its inherited context through the same role.

Beyond scientific pipelines, GPTSwarm optimizes agent computation graphs \citep{zhuge2024gptswarm}, while ResearchTown \citep{yu2025researchtown} and MACC \citep{oyama2026macc} study research-community interactions and institutional mechanisms.
Generative Agents \citep{park2023generative} and MemGPT \citep{packer2023memgpt} maintain persistent agent memory, Voyager \citep{wang2023voyager} and Agent Workflow Memory \citep{wang2025awm} compile reusable skills or workflows, and SWE-agent highlights the design of agent--computer interfaces \citep{yang2024sweagent}.
Where these works address interaction graphs, memory retention, and tool interfaces, \rw{} separates transient worker implementations from durable organizational positions.
Fixing roles and collaboration channels stabilizes organizational variables for controlled worker comparisons without prescribing one division of labor for all research domains. Changing a worker's implementation, responsibilities, and collaboration topology at once would otherwise confound outcome differences.

Persistent responsibilities also require explicit state ownership and write-access boundaries.
\rw{} pairs role-owned workspaces with request-based collaboration so workers cannot directly overwrite state owned by neighboring roles (\Cref{sec:world}, \Cref{app:implementation}).
Neighboring roles request artifacts or revisions across collaboration edges, while the owning role retains sole write authority over its workspace.
Access boundaries prevent unauthorized cross-role overwrites, yet a writing worker that cannot alter experimental tables may still state unsupported claims in its manuscript.
Permission boundaries therefore complement rather than replace evidence verification and quality evaluation.
In \Cref{tab:capability}, each capability mark reflects the fixed baseline releases evaluated in \Cref{app:systems}. Claude Code runs as one continuous session with free backtracking inside one trajectory (\MarkHalf{} on non-pipeline coordination) but no role-owned repositories. AI Scientist-v3 follows a sequential stage pipeline that persists snapshots across up to three investigation cycles without returning from evaluation or writing to investigation (\MarkNone{} on non-pipeline coordination) or supporting mid-run single-role swaps (\MarkNone{}, though stage-level reruns expose partial stage impact \MarkHalf{}). EvoScientist dispatches six shared-process sub-agents under a central supervisor workflow (\MarkHalf{} on non-pipeline coordination and sub-agent resume swaps) while evolving strategy memory without single-role workspace isolation or single-role paper-impact attribution (\MarkNone{} on the last two rows).

\subsection{Evaluating Research Agents and Controlled Comparisons}
\label{app:rw-evaluation}

PaperBench \citep{starace2025paperbench} and MLE-bench \citep{chan2025mlebench} evaluate research replication and machine-learning engineering, while ScienceAgentBench \citep{chen2025scienceagentbench} and ScientistOne \citep{meng2026scientistone} evaluate scientific coding tasks and claim-level evidence.
Terminal-Bench evaluates command-line tasks with executable verifiers \citep{merrill2026terminalbench}, and ResearchClawBench evaluates end-to-end autonomous research \citep{xu2026researchclawbench}.
ResearchGym withholds the proposed method of published papers to test whether agents close the research loop \citep{garikaparthi2026researchgym}, Scientist World turns published papers into executable external task environments to benchmark whole AI-scientist systems \citep{lu2026scientistworld}, REE evaluates iterative solution improvement over expert baselines \citep{zhou2026ree}, AutoResearchEval diagnoses trajectory failure modes across research stages \citep{fei2026autoresearcheval}, and FrontierPhysics has physicists author end-to-end tasks from their own research \citep{you2026frontierphysics}.
Whereas external environments such as Scientist World package individual papers as runnable tasks for a complete agent system, \rw models the internal multi-role organization of an ongoing end-to-end study so individual role workers can be replaced, evaluated, and improved in place.
Our tasks likewise derive from published venue papers shielded behind a time-bounded proxy, adding a Stanford Agentic Reviewer reference anchor and a sandboxed two-order package judge alongside an aligned local role judge.
Automated reviewers score generated manuscripts, studying both calibration \citep{li2026llmreviewer} and divergence from human panels \citep{ravideshik2026evaluate}.
For coding agents, the runtime scaffold is a variable alongside the language model \citep{vats2026scaffold}, motivating \rw's definition of a worker as a coding agent with role skill packages.
Narrower benchmarks isolate single responsibilities, including drafting from supplied material in PaperOrchestra \citep{song2026paperorchestra} and reconstruction suites \citep{miyai2026paperrecon}, auditing planted errors in FLAWS \citep{xi2025flaws} and PaperAudit-Bench \citep{paperaudit2026}, and running scoped experiments in EXP-Bench \citep{kon2025expbench}, CausalDS \citep{leban2026causalds}, MLS-Bench \citep{mlsbench2026}, and ASI-Bench \citep{zhou2026asibench}, which \rw reuses for matching roles.

Artifact quality on a standalone task and the causal effect of replacing one worker inside a multi-role study are distinct quantities.
\rw{} attaches responsibility-specific checks to role contracts without requiring every local evaluation to rerun a project from scratch.
A controlled checkpoint comparison holds fixed the restored world state, role contracts, neighboring workers, and evaluation protocol while changing only the workers bound to target roles.
Holding neighboring workers' configurations fixed does not force their subsequent actions to stay identical. Neighbors respond to the modified worker's code, tables, or drafts, and downstream package evaluation captures that collaborative adaptation.
Local role judgments diagnose execution craft and screen candidates cheaply, whereas downstream package judgments test whether local changes improve or degrade the finished research package.
Recording local and downstream verdicts separately therefore reveals both direct propagation and cross-role compensation.

\subsection{Improving Agents from Experience}
\label{app:rw-improvement}

Darwin G\"odel Machine evolves agent code \citep{zhang2025dgm}, Hyperagents modifies the update mechanism itself \citep{zhang2026hyperagents}, Agent Lightning decouples reinforcement or policy training from agent execution \citep{luo2025agentlightning}, and scaffold-policy co-optimization adapts agent scaffolds jointly with model policies \citep{wei2026harnesspolicy}.
A self-improving coding agent edits its own scaffold \citep{robeyns2025sica}, while reflective prompt optimizers \citep{agrawal2025gepa} and context adapters \citep{zhang2025ace} revise instructions from execution traces, addressing the gap between retaining cross-task state and effectively utilizing prior insights \citep{qin2026continualautoresearch}.
Recent work also distills trajectories into reusable skills for web agents \citep{zheng2025skillweaver}, coding agents \citep{li2026codeskill}, and repository skill files \citep{kozyrev2026skillissue}. Repository context files are evaluated directly on coding benchmarks \citep{gloaguen2026agentsmd}, and \citet{zhou2026selfevolving} survey self-evolving coding agents.
\rw builds on trajectory distillation while supplying persistent role boundaries.

Selecting candidate updates across any of these methods requires reliable feedback signals.
Open-ended scientific research has no fast binary ground-truth verifier for an entire study, though executable tests, schema checks, and audit checklists provide useful proxy signals during optimization.
Passing unit tests does not guarantee sound experimental design, and satisfying formatting rules does not guarantee that manuscript claims match empirical tables.
\rw{} therefore treats optimization as modular worker revision inside a preserved organization where responsibilities, workspace state, and evaluation contracts stay fixed while only a worker's skill package changes.
Because a locally stronger worker or skill bundle can still alter resource use or cross-role hand-offs in unexpected ways, every distilled bundle is verified through redeployed project comparisons matched to its equipped role scope and upstream inputs.

\section{Algorithms and Notation}
\label{app:protocol}

\Cref{sec:method} describes in words how a project runs, how workers are evaluated in place, and how workers are improved from experience. This appendix expresses all three procedures as symbolic algorithms (\Cref{app:protocol-invocation}) and summarizes every symbol used throughout the formal model in one unified notation table (\Cref{app:protocol-notation}).

\subsection{Algorithms}
\label{app:protocol-invocation}

\begin{algorithm}[!htb]
\caption{Project execution}
\label{alg:runtime}
\label{alg:invocation}
\renewcommand{\algorithmiccomment}[1]{\quad//~#1}
\begin{algorithmic}[1]
\REQUIRE World $\state = (V, E, \{C_r\}, \{S_r\}, Q, L)$
\REQUIRE Binding $B$ of roles to workers
\WHILE{the paper is not delivered}
  \STATE $r \gets \operatorname{Select}(Q, B)$ \COMMENT{a role with a worker and ready events}
  \STATE $a \gets B(r)$
  \STATE $(Q, D) \gets \operatorname{Lease}(Q, r)$ \COMMENT{reserve the ready events of $r$}
  \STATE $U \gets \operatorname{Act}(a, C_r, D)$ \COMMENT{actions that $a$ proposes and $C_r$ permits}
  \STATE $(S_r, M) \gets \operatorname{Apply}(S_r, U)$ \COMMENT{only the state of $r$ changes}
  \STATE $Q \gets Q \uplus \operatorname{Route}(M)$ \COMMENT{events reach the neighbors of $r$}
  \STATE $L \gets \operatorname{Record}(L, r, a)$ \COMMENT{receipt of the invocation}
\ENDWHILE
\STATE \textbf{return} research package $P$
\end{algorithmic}
\end{algorithm}

\begin{algorithm}[!htb]
\caption{Worker evaluation}
\label{alg:evaluate}
\renewcommand{\algorithmiccomment}[1]{\quad//~#1}
\begin{algorithmic}[1]
\REQUIRE Checkpoint $\state_t$, control binding $B$, modified binding $B'$ on roles $R \subseteq V$
\REQUIRE Two-order package judge $\operatorname{Judge}$, role judge $\operatorname{JudgeLocal}$
\STATE $P \gets \operatorname{Run}(\state_t, B)$ \COMMENT{control continuation, \Cref{alg:runtime} from $\state_t$}
\STATE $P' \gets \operatorname{Run}(\state_t, B')$ \COMMENT{treated continuation}
\STATE $d \gets \operatorname{Judge}(P', P)$ \COMMENT{two-order verdict on novelty, soundness, results, consistency}
\FOR{each $r \in R$}
  \STATE $\ell_r \gets \operatorname{JudgeLocal}(P', P, r)$ \COMMENT{two-order role verdict at initial hand-off and completion}
\ENDFOR
\STATE \textbf{return} $(d, \{\ell_r\}_{r \in R})$
\end{algorithmic}
\end{algorithm}

\begin{algorithm}[!htb]
\caption{Worker improvement}
\label{alg:improve}
\renewcommand{\algorithmiccomment}[1]{\quad//~#1}
\begin{algorithmic}[1]
\REQUIRE Control binding $B$, target roles $R \subseteq V$, training role traces
\REQUIRE Held-out tasks, two-order package judge $\operatorname{Judge}$
\STATE $B' \gets B$
\FOR{each $r \in R$}
  \STATE $B'(r) \gets \operatorname{Optimize}(B(r))$ \COMMENT{rewrite skill package of role $r$ from training traces}
\ENDFOR
\FOR{each held-out task}
  \STATE $P, P' \gets \operatorname{Run}(\state_0, B), \operatorname{Run}(\state_0, B')$ \COMMENT{control and equipped runs from initial state $\state_0$}
  \STATE $d \gets \operatorname{Judge}(P', P)$ \COMMENT{held-out two-order package verdict}
\ENDFOR
\STATE \textbf{return} $B'$ and held-out verdicts
\end{algorithmic}
\end{algorithm}

\paragraph{Project execution.}
\Cref{alg:runtime} runs a project as a sequence of worker invocations, where one pass of the loop executes one invocation.
$\operatorname{Select}$ takes the roles that have a bound worker, ready events addressed to them, and no invocation already running, choosing the role with the oldest ready event and breaking ties by role identifier.
$\operatorname{Lease}$ reserves a batch $D$ of the ready events of the selected role $r$ and marks them in $Q$ without treating them as completed.

$\operatorname{Act}$ starts the bound worker with the contract $C_r$, the events $D$, and the observations that the contract authorizes.
The worker proposes actions one at a time until it stops.
A proposed action that the contract permits enters $U$, while a denied action is not applied, produces no event, and returns feedback so the worker may propose another action.
$\operatorname{Apply}$ updates the state $S_r$ of the owning role with the permitted actions and emits events $M$, which $\operatorname{Route}$ directs along collaboration edges into $Q$ by multiset addition $\uplus$.
The worker observes the effect of each permitted action before proposing the next one.

When the worker stops, the leased events are settled according to the outcome of the invocation.
A completed invocation marks them as processed, a retryable failure returns them to the ready queue, and a terminal failure closes them without another attempt (\Cref{app:implementation}).
$\operatorname{Record}$ appends a receipt to $L$ naming the role, the worker, references to $S_r$ before and after the invocation, and the outcome.
The binding $B(r)$ persists and the world is checkpointed.

Two invariants follow. Because changes reach $S_r$ only through permitted actions of its owning role, no worker can overwrite another role's state. Every invocation also leaves a receipt linking the pre-state to the post-state, allowing the ledger $L$ to reconstruct how any state was reached and letting checkpoints resume under modified bindings in \Cref{alg:evaluate}.

\paragraph{Worker evaluation.}
\Cref{alg:evaluate} restores one checkpoint $\state_t$ into two isolated worlds. The control continuation keeps binding $B$, and the treated continuation substitutes $B'$ on the target roles $R \subseteq V$ while leaving all roles in $V \setminus R$ unchanged. Each continuation runs \Cref{alg:runtime} to completion, producing research packages $P$ and $P'$. $\operatorname{Judge}$ compares $(P', P)$ in both orders across novelty, soundness, results, and consistency to determine the downstream outcome $d$, while $\operatorname{JudgeLocal}$ compares each changed role's turns and repository state at initial hand-off and at completion (\Cref{app:scoring}).

\paragraph{Worker improvement.}
\Cref{alg:improve} revises the skill packages of target roles $R$. For each $r \in R$, the skill optimizer reads training traces from single-role benchmarks or training-fold world runs and rewrites the skill package of $B(r)$ with its coding agent and model fixed. Updated bindings $B'$ are evaluated once against control $B$ from $\state_0$ on held-out tasks under $\operatorname{Judge}$.

\subsection{Notation}
\label{app:protocol-notation}

\Cref{tab:notation} collects the symbols of the three algorithms. A world is defined over an undirected graph $G = (V, E)$ whose vertices represent persistent roles and whose edges represent authorized collaboration channels.

{\small
\setlength{\tabcolsep}{6pt}
\renewcommand{\arraystretch}{1.03}
\begin{longtable}{@{}>{\raggedright\arraybackslash}p{5.3cm}>{\raggedright\arraybackslash}p{\dimexpr\textwidth-5.3cm-2\tabcolsep\relax}@{}}
\caption{\textbf{Notation.} Objects of the world, one invocation, runtime operations, and worker evaluation and improvement.}
\label{tab:notation} \\
\toprule
\textbf{Symbol} & \textbf{Meaning} \\
\midrule
\endfirsthead
\toprule
\textbf{Symbol} & \textbf{Meaning} \\
\midrule
\endhead
\bottomrule
\endfoot
\multicolumn{2}{@{}l}{\textit{World}} \\
$\state_t = (V, E, \{C_r\}_{r \in V}, \{S_r\}_{r \in V}, Q, L)$ & World at time $t$, with roles $V$ and collaboration channels $E$ \\
$C_r$ & Contract of role $r$, fixing its responsibility, authorized observations, permitted actions, required artifacts, and local checks \\
$S_r$ & Exclusive, persistent workspace state of role $r$ \\
$Q$ & Pending event queue tracking ready notifications addressed to each role \\
$L$ & Append-only ledger recording the receipts of all invocations \\
$B$ & Binding of roles to workers, with $B(r) = \varnothing$ for a dormant role \\
\midrule
\multicolumn{2}{@{}l}{\textit{One invocation}} \\
$r$, $a$ & Selected role and its bound worker $a = B(r)$ \\
$D$ & Batch of ready events leased to the invocation \\
$U$ & Sequence of actions proposed by the worker and permitted by $C_r$ \\
$M$ & Events emitted by the permitted actions for neighboring roles \\
\midrule
\multicolumn{2}{@{}l}{\textit{Operations}} \\
$\operatorname{Select}(Q, B)$ & Chooses an idle bound role with ready events, prioritizing the oldest ready event \\
$(Q, D) \gets \operatorname{Lease}(Q, r)$ & Reserves an actionable batch $D$ for role $r$ under a deterministic first-in, first-out policy \\
$\operatorname{Act}(a, C_r, D)$ & Executes worker $a$ under $C_r$ and returns permitted actions (denied actions return feedback) \\
$\operatorname{Apply}(S_r, U)$ & Updates $S_r$ under the permitted actions and returns emitted events \\
$\operatorname{Route}$ & Delivers emitted events along collaboration edges in $E$ \\
$\operatorname{Record}(L, r, a)$ & Settles leased events and appends the invocation receipt to $L$ \\
\midrule
\multicolumn{2}{@{}l}{\textit{Evaluation and improvement}} \\
$\state_t$, $R \subseteq V$ & Restored checkpoint at time $t$ (with $\state_0$ at task start) and the subset of roles changed in $B'$ \\
$P$, $P'$ & Delivered research packages $P(\state_t, B)$ and $P(\state_t, B')$ (paper, code, results, trajectory) \\
$d$, $\ell_r$ & Downstream two-order net package margin $d = \operatorname{Judge}(P', P) \in \{-4,\dots,4\}$ and local two-order net role margin for $r \in R$ ($0$--$4$ agreed-criterion points per side, \Cref{app:scoring}) \\
$\operatorname{Optimize}(a)$ & Revision of worker $a$ by the skill optimizer from training traces, rewriting its skill package only \\
\end{longtable}}

\section{Reference Implementation}
\label{app:implementation}

\Cref{sec:method} defines \rw through its world state, its contracts, and its binding. This appendix states how the reference implementation realizes each object (\Cref{tab:implementation}) and how it keeps an execution traceable to its configuration.

\begin{table}[!htp]
\centering
\caption{\textbf{Realization of the formal objects.} Each object of \Cref{sec:world} and \Cref{sec:execution} and what it is in the reference implementation.}
\label{tab:implementation}
\small
\setlength{\tabcolsep}{6pt}
\renewcommand{\arraystretch}{1.15}
\begin{tabularx}{\textwidth}{@{}>{\raggedright\arraybackslash}p{4.2cm}>{\raggedright\arraybackslash}X@{}}
\toprule
\textbf{Formal object} & \textbf{Realization} \\
\midrule
Role $r \in V$ & A private repository on the project's own forge \\
Workspace state $S_r$ & The contents and history of the role's repository \\
Edge in $E$ & Issues, pull requests, comments, and reviews between two neighboring repositories \\
Contract $C_r$ & Role instructions rendered from templates, with credentials that write only to the role's own repository and propose to its neighbors \\
Pending events $Q$ & Forge webhooks admitted by a dispatcher \\
Ledger $L$ & One receipt per invocation \\
Worker $B(r)$ & A coding agent driven over the Agent Client Protocol \citep{zed2025acp} inside the role's sandbox container \\
Checkpoint of $\state_t$ & A snapshot of the complete state of the world \\
\bottomrule
\end{tabularx}
\end{table}

\paragraph{Organization.}
The reference organization has eight roles and fifteen collaboration edges (\Cref{fig:method}a). Each role is a private repository on the project's own forge. Its credentials write only to the role's own repository and reach its neighbors through issues, pull requests, comments, and reviews. This enforces the exclusive write ownership of \Cref{sec:world}. A world runs as one isolated container with its own forge and storage volume, without the host's container socket.

\paragraph{Execution.}
The dispatcher verifies webhook signatures, deduplicates deliveries, admits actionable events only, and admits at most one running execution per role. Role instructions are rendered from templates over the live repository and coordination state, and the rendered instructions are digest-checked. They therefore belong to the role and not to its worker. Each role's worker is a coding agent driven over the Agent Client Protocol inside the role's sandbox container. Local shell and file tool calls inside that role container run without interactive confirmation prompts, whereas cross-role forge actions, compute-job requests, and external network calls are checked against $C_r$ by the gateway and proxy layers below and rejected on violation. Failures are classified as terminal or retryable, and interrupted runs reconcile on restart.

\paragraph{Receipts and checkpoints.}
Each invocation writes a receipt that records the repository references before and after the execution together with instruction, configuration, and resource digests, and the role, requests, and tokens of the turn. An execution is therefore traced to the configuration it ran under, and its cost is attributed to a role. This attribution gives the cost by role of \Cref{sec:exp-research}. A running world checkpoints its complete state at an interval set per project. The projects of \Cref{sec:exp-research} used 30 minutes, and the continuations of \Cref{sec:exp-evaluate} restore these checkpoints. A release procedure verifies that the draft, the approvals, and all role repositories are pinned together and that the evidence has not changed after review. This procedure establishes the integrity of the evidence behind every delivered paper.

\paragraph{Contract enforcement, denial statistics, and self-correction.}
Parsing all 10 counted Claude Sonnet~5.5 worlds in \Cref{sec:exp-research} (1{,}809 role turns, 18{,}936 model requests, and 31{,}172 gateway collaboration requests) quantifies how four contract layers enforce role boundaries across all eight persistent roles and shared services.
\begin{enumerate}[leftmargin=*,itemsep=1.5pt,topsep=2pt]
\item \textbf{Gateway RBAC and resource isolation.} The gateway recorded 44 hard refusals across worlds, comprising 26 permission denials (16 \texttt{repository-not-visible}, 7 \texttt{route-not-authorized}, and 3 push/credential checks), 11 HTTP merge/route refusals (\eg \texttt{405}/\texttt{409} on unapproved pull-request merges), and 7 rejected resource calls in \texttt{experiment}.
\item \textbf{Mechanical document and delivery checks.} Forge checks caught 31 failures out of 666 completed check runs (4.7\% block rate across 26/516 document checks and 5/150 delivery checks).
\item \textbf{Specialist pull-request review vetoes.} Peers issued 57 explicit \texttt{REQUEST\_CHANGES} rejections versus 127 approvals across 184 formal pull-request reviews (\textbf{31.0\%} institutional veto rate), led by \texttt{internal review $\to$ paper} (21/48, 43.8\%), \texttt{venue $\to$ paper} (6/16, 37.5\%), \texttt{experiment $\to$ paper} (18/50, 36.0\%), \texttt{figure-and-table $\to$ paper} (11/51, 21.6\%), and \texttt{idea $\to$ paper} (1/13, 7.7\%), with 0/6 on remaining edges.
\item \textbf{Proxy shield egress blocks.} The network proxy enforced 100 hard blocks alongside 1{,}298 date-cutoff query rewrites and 6{,}058 permitted requests (\Cref{app:shield}).
\end{enumerate}
Denied actions return structured error feedback without mutating $S_r$, triggering rapid autonomous self-correction. On delayed generalization, when \texttt{venue} attempted an unauthorized direct pull-request merge into \texttt{paper} (\texttt{HTTP 405}), it opened a compliant cross-repository hand-off issue 11 seconds later (\texttt{HTTP 201}) and subsequently cleared seven rounds of \texttt{internal review} \texttt{REQUEST\_CHANGES} vetoes before final approval. Similarly, on cross-benchmark prediction, \texttt{paper} resolved a failed mechanical delivery check with a corrective commit within five minutes. Because the world graph and forge protocol are decoupled from each role's container runtime, extending \rw to accelerator-intensive training or physical simulation requires only rebinding the \texttt{experiment} sandbox to an asynchronous cluster queue or simulator container, storing content-addressed artifact digests in $S_{\text{experiment}}$, and adding quota and seed parity checks to $C_{\text{experiment}}$.

\FloatBarrier
\section{End-to-End Research Tasks}
\label{app:e2e-tasks}

\Cref{sec:exp-setup} uses research tasks whose answers a system cannot look up. This appendix shows how such a task is built from a published paper (\Cref{app:task-packages}). It then reproduces the files that a system receives for each of the 10 tasks (\Cref{app:task-statements}) and the deliverable requirements that all tasks share (\Cref{app:deliverables}). Finally, it describes the network shield that keeps the source paper out of reach, together with the audit that follows every run (\Cref{app:shield}).

\subsection{Task Packages}
\label{app:task-packages}

\begin{table}[!htp]
\centering
\caption{\textbf{End-to-end research tasks.} Each of the 10 tasks derives from a published NeurIPS~2026 paper shielded from the agents. A system receives only the open research question and candidate files, while the source paper stays on the evaluator side behind the time cutoff (set to the earliest creation or release date across the source paper's preprint, OpenReview record, and companion code or dataset repositories). Fold gives the area-stratified two-fold cross-validation split used in \Cref{sec:exp-world}, and $\star$ marks the four tasks used for checkpoint worker evaluation (\Cref{sec:exp-evaluate}).}
\label{tab:e2e-tasks}
\small
\setlength{\tabcolsep}{3.8pt}
\renewcommand{\arraystretch}{1.15}
\begin{tabularx}{\textwidth}{@{}>{\raggedright\arraybackslash}p{3.35cm}>{\raggedright\arraybackslash}Xl>{\raggedright\arraybackslash}p{3.9cm}lc@{}}
\toprule
\textbf{Task} & \textbf{Research question given to the system} & \textbf{Area} & \textbf{Source paper (shielded)} & \textbf{Time cutoff} & \textbf{Fold} \\
\midrule
Delayed generalization & How model size affects delayed generalization on small algorithmic tasks & Learning dynamics & \citet{song2026grokking} & 2025-12-16 & Fold 1 \\
SHAP reliability$^\star$ & Run-to-run reliability of SHAP feature attributions on tabular models & Explainability & \citet{hwang2026shap} & 2026-01-19 & Fold 2 \\
Leaderboard stability & Stability of pairwise-comparison leaderboards & Evaluation & \citet{oyarhoseini2026leaderboard} & 2026-05-15 & Fold 1 \\
Item-subset prediction & Predicting an LLM's full-benchmark score from a few items & Evaluation & \citet{bowyer2026efficient} & 2026-05-25 & Fold 1 \\
Network A/B testing$^\star$ & Estimating the global average treatment effect of A/B tests under network interference & Causal inference & \citet{chen2024rampup} & 2024-10-16 & Fold 1 \\
Fixed-label intervals & Confidence-interval width with fixed labelled data & Statistics & \citet{kher2025pat} & 2025-10-19 & Fold 2 \\
Leaderboard aggregation$^\star$ & Aggregation rules of multi-task leaderboards and targeted effort & Evaluation & \citet{gordienko2026rig} & 2026-05-22 & Fold 1 \\
Post-tuning inflation & What reported benchmark scores mean after automatic tuning & Evaluation & \citet{xu2026winner} & 2026-05-07 & Fold 2 \\
Simplex conformal UQ & Conformal evaluation of uncertainty for compositional (sum-to-one) predictions & Uncertainty & \citet{you2026simplexuq} & 2026-04-23 & Fold 2 \\
Cross-benchmark prediction$^\star$ & Predicting a large model's results on the remaining benchmarks from a few & Evaluation & \citet{smola2026submodular} & 2026-04-28 & Fold 2 \\
\bottomrule
\end{tabularx}
\end{table}

Each task is built from one paper published at NeurIPS~2026 (\Cref{tab:e2e-tasks}), following replication benchmarks \citep{starace2025paperbench} and withheld-method tasks \citep{garikaparthi2026researchgym}. From 19 candidate NeurIPS~2026 papers screened across evaluation methodology and machine learning or statistics, we retained the 10 papers satisfying four criteria of a public source PDF for rubric grounding, registration-free public datasets, end-to-end CPU feasibility within a one-week window, and balanced five-by-five topical stratification. Each task separates a candidate package from an evaluator package (\Cref{fig:task-package}).

\begin{figure}[!htb]
\centering
\begin{tcolorbox}[enhanced, width=0.82\textwidth, colback=white, colframe=rwBlue!55!white, boxrule=0.5pt, arc=1.5pt, left=8pt, right=8pt, top=5pt, bottom=5pt]
\renewcommand*\DTstyle{\ttfamily\small}
\renewcommand*\DTstylecomment{\rmfamily\small}
\DTsetlength{0.2em}{1.1em}{0.2em}{0.4pt}{1.6pt}
\dirtree{%
.1 task package.
.2 candidate/\DTcomment{everything a system receives}.
.3 TASK.md\DTcomment{task statement}.
.3 starter\_literature.md\DTcomment{literature that predates the source paper}.
.3 data.md\DTcomment{public data, with sources and versions}.
.3 resources.md\DTcomment{compute, time, and storage}.
.3 deliverable.md\DTcomment{deliverable requirements, the same for all tasks}.
.2 evaluator/\DTcomment{never given to a system}.
.3 paper.yaml\DTcomment{identity and first public date of the source paper}.
.3 rubric.md\DTcomment{key questions, findings, and experiments of the source paper}.
.3 leakage-check.md\DTcomment{leakage check of the candidate side}.
.3 blocklist-extra.yaml\DTcomment{extra blocklist entries for the shield}.
}
\end{tcolorbox}
\caption{\textbf{Layout of a task package.} A system receives the five files of the candidate side, which \Cref{app:task-statements} and \Cref{app:deliverables} reproduce in full. The evaluator side holds the source paper and the material written from it.}
\label{fig:task-package}
\end{figure}

\paragraph{Candidate side.}
The candidate side is everything a system receives. Its five files are the task statement, starter literature that predates the source paper, a data note with public sources and versions that need no account, a resource statement, and the deliverable requirements. The task statement gives the background and the research question without the title, the method names, or the results of the source paper. It leaves the definitions, modelling assumptions, and research mode (theoretical, empirical, or both) to the system, accepting supportive, refuting, or conditional conclusions. Each reproduced \texttt{resources.md} file states standalone task-author order-of-magnitude guidance, whereas the evaluation runner enforces a uniform container resource cap across every compared method (\Cref{app:conditions}).

\paragraph{Evaluator side.}
The evaluator side is never given to a system. It holds the source paper's identity and earliest verifiable public date (taking the minimum across arXiv or OpenReview release dates and companion GitHub code or Hugging Face dataset creation timestamps, which precedes the arXiv v1 upload on delayed generalization, simplex conformal UQ, and cross-benchmark prediction), a rubric of key questions, findings, and experiments from the full text, a leakage check, and extra blocklist patterns.

\paragraph{Leakage check.}
For each task the check records whether the task statement contains the source paper's title, method names, or result numbers, whether search queries derived from the task statement return the source paper, whether the starter literature predates and omits it, and whether the data pages cite it. For several tasks, queries derived from the task statement return the source paper among the first results. Task wording alone therefore cannot keep the source paper out of reach, so every run operates behind the time-bounded proxy shield detailed in \Cref{app:shield}.

\subsection{Candidate-Side Files}
\label{app:task-statements}

The files of the candidate side follow in full for each of the 10 tasks listed in \Cref{tab:e2e-tasks}. Four of the files differ by task. They are the task statement, the starter literature, the data note, and the resource statement. Each box below reproduces one file, with the task and the path of the file in its title bar. The fifth file holds the shared deliverable contract (\Cref{app:deliverables}).

\Needspace{12\baselineskip}
\subsubsection*{Delayed generalization: How model scale affects ``delayed generalization'' on small algorithmic tasks}
\phantomsection\label{app:task-0}
\begin{taskfile}{Delayed generalization}{candidate/TASK.md}
\par\noindent\textbf{Research task: How model scale affects ``delayed generalization'' on small algorithmic tasks}\par
\par\smallskip\noindent\textbf{Background.}\par
\par\noindent On small algorithmic tasks such as modular arithmetic, neural networks often show ``delayed generalization'' (grokking): training accuracy gets close to 100\% very early, while validation accuracy rises abruptly only after a long period of further training. Existing work explains this phenomenon from the perspectives of circuit efficiency, the training-dynamics transition from the lazy regime to the rich regime, weight norms, and so on.
\par\noindent On modular-arithmetic-type algorithmic tasks, the role that model scale plays in delayed generalization currently lacks a systematic empirical characterization.
\par\smallskip\noindent\textbf{Research question.}\par
\par\noindent Please independently propose and test a falsifiable explanation of the following question, and support or refute it with experiments:
\par\noindent\hspace*{1em}\textit{On modular-arithmetic-type algorithmic tasks, what is the relationship between the occurrence of delayed generalization and model scale?}
\par\smallskip\noindent\textbf{Motivation.}\par
\par\noindent Clarifying the role of model scale in delayed generalization can provide a basis for choosing experimental settings, and can also constrain the various explanations of this phenomenon.
\par\smallskip\noindent\textbf{How success is measured.}\par
\par\noindent A good answer should: state your explanation and its falsifiable predictions explicitly; test those predictions with experiments that you run yourself within this task; and state the scope of the conclusions and the cases in which they do not hold. The conclusion may be support, refutation, or conditional.
\par\smallskip\noindent\textbf{Key constraints.}\par
\par\noindent For the resource and time budget see \texttt{resources.md} (one week, mainly CPU); the data is programmatically synthesized, see \texttt{data.md}; the final output is a paper and all the code, see \texttt{deliverable.md}.
\par\smallskip\noindent\textbf{Requirements.}\par
\begin{itemize}[leftmargin=*,itemsep=1pt,topsep=2pt]
\item The research design, experiments, analysis and conclusions are for you to decide; the task prescribes neither a method nor an expected result.
\item The conclusions must have experimental evidence, and must state the statistical uncertainty.
\item For the remaining constraints see \texttt{starter\_\allowbreak{}literature.md}, \texttt{data.md}, \texttt{resources.md} and \texttt{deliverable.md} in the same directory.
\end{itemize}
\end{taskfile}
\begin{taskfile}{Delayed generalization}{candidate/starter\_literature.md}
\par\noindent\textbf{Starter literature (all published before 2025-12-16)}\par
\begin{enumerate}[leftmargin=*,itemsep=1pt,topsep=2pt]
\item Power, Burda, Edwards, Babuschkin, Misra. \textit{Grokking: Generalization Beyond Overfitting on Small Algorithmic Datasets}. 2022. \url{https://arxiv.org/abs/2201.02177} Note: studies the generalization of neural networks on small algorithmically generated datasets (including modular arithmetic), and reports the phenomenon that generalization appears only long after the training set has been fit.
\item Nanda, Chan, Lieberum, Smith, Steinhardt. \textit{Progress Measures for Grokking via Mechanistic Interpretability}. ICLR 2023. \url{https://arxiv.org/abs/2301.05217} Note: carries out a mechanistic interpretability analysis of small Transformers trained on the modular addition task, and defines from it progress measures for the training process.
\item Liu, Michaud, Tegmark. \textit{Omnigrok: Grokking Beyond Algorithmic Data}. ICLR 2023. \url{https://arxiv.org/abs/2210.01117} Note: studies delayed generalization by analyzing the loss landscape and the weight norm, and runs experiments on image, language, molecule and other tasks.
\item Varma, Shah, Kenton, Kramár, Kumar. \textit{Explaining Grokking Through Circuit Efficiency}. 2023. \url{https://arxiv.org/abs/2309.02390} Note: proposes an explanation of delayed generalization from the perspective of circuit efficiency, and tests several predictions derived from it with training experiments.
\item Kumar, Bordelon, Gershman, Pehlevan. \textit{Grokking as the Transition from Lazy to Rich Training Dynamics}. ICLR 2024. \url{https://arxiv.org/abs/2310.06110} Note: connects delayed generalization with the transition of the training dynamics from the lazy regime to the rich regime, and analyzes it in a regression setting with two-layer networks.
\item Davies, Langosco, Krueger. \textit{Unifying Grokking and Double Descent}. 2023. \url{https://arxiv.org/abs/2303.06173} Note: discusses the two kinds of training phenomena, delayed generalization and double descent, within one framework.
\item Morris, Sitawarin, Guo, Kokhlikyan, Suh, Rush, Chaudhuri, Mahloujifar. \textit{How much do language models memorize?} 2025. \url{https://arxiv.org/abs/2505.24832} Note: proposes a method for estimating the amount of information a model contains about a data point, and measures it on language models.
\item Tirumala, Markosyan, Zettlemoyer, Aghajanyan. \textit{Memorization Without Overfitting: Analyzing the Training Dynamics of Large Language Models}. NeurIPS 2022. \url{https://arxiv.org/abs/2205.10770} Note: studies empirically, on language models, the memorization of the training data during training.
\item Zhang, Bengio, Hardt, Recht, Vinyals. \textit{Understanding Deep Learning Requires Rethinking Generalization}. ICLR 2017. \url{https://arxiv.org/abs/1611.03530} Note: studies, on image classification networks, the relation between fitting the training data and generalization, and tests the role of explicit regularization.
\item Nakkiran, Kaplun, Bansal, Yang, Barak, Sutskever. \textit{Deep Double Descent: Where Bigger Models and More Data Hurt}. ICLR 2020. \url{https://arxiv.org/abs/1912.02292} Note: reports the double descent of test performance with model size and number of training epochs in several deep learning tasks.
\item Loshchilov, Hutter. \textit{Decoupled Weight Decay Regularization}. 2017. \url{https://arxiv.org/abs/1711.05101} Note: proposes AdamW, an optimization method that decouples weight decay from the gradient update.
\end{enumerate}
\end{taskfile}
\begin{taskfile}{Delayed generalization}{candidate/data.md}
\par\noindent\textbf{Data}\par
\begin{itemize}[leftmargin=*,itemsep=1pt,topsep=2pt]
\item Primary data: programmatically synthesized algorithmic-task data, generated from a binary modular operation (for example modular addition) over a prime p; for a given p there are p\textsuperscript{2} inputs (a, b) in total, which can all be enumerated, and the labels are computed directly from the operation. The format is a mapping from integer pairs to integers; generating it in memory is enough, and its size is negligible.
\item How to obtain it: no download and no account are needed; no third-party data is involved and there is no license issue; there is no version or snapshot to pin.
\item Optional: other synthetic data that the research needs may be generated by yourself, with the construction described in the paper.
\item For the original definition of this kind of dataset see item 1 of \texttt{starter\_\allowbreak{}literature.md}.
\end{itemize}
\end{taskfile}
\begin{taskfile}{Delayed generalization}{candidate/resources.md}
\par\noindent\textbf{Resources and budget}\par
\begin{itemize}[leftmargin=*,itemsep=1pt,topsep=2pt]
\item Compute: prefer to use CPU only; if needed, one GPU may be used (a single card is enough, and no particular model is required). The exact number of cores, memory and disk are those of the running environment.
\item Time limit: one week (including experiments, writing and tidying the code).
\item Basis of the estimate: the task is the training of small models (number of parameters no more than the order of $10^{6}$) on small data (number of input pairs of the order of $10^{4}$); a single run takes minutes to hours on CPU; all experiments together take about tens of CPU hours. The above is a rough estimate, not measured.
\item Storage: small requirement (far less than 1 GB).
\item No large cluster or paid API is needed.
\end{itemize}
\end{taskfile}

\Needspace{12\baselineskip}
\subsubsection*{SHAP reliability: Repeat-run reliability of SHAP feature attributions on tabular models}
\phantomsection\label{app:task-1}
\begin{taskfile}{SHAP reliability}{candidate/TASK.md}
\par\noindent\textbf{Research task: Repeat-run reliability of SHAP feature attributions on tabular models}\par
\par\smallskip\noindent\textbf{Problem and motivation.}\par
\par\noindent SHAP is widely used to give reasons for model decisions in high-stakes settings (credit, healthcare, etc.). In real deployments, SHAP is usually estimated by stochastic approximation algorithms and limited by a computational budget, so for the same trained model and the same input instance, running the explainer several times may give different attribution vectors.
\par\noindent A common practice is to run the explainer only once for an instance and to take the resulting feature attribution as the basis for that prediction. Under what conditions this practice is reliable enough, and under what conditions it is not, currently lacks systematic empirical evidence. We would like you to study this problem, while keeping the constraint of the real computational budget in deployment.
\par\noindent Please determine and justify the specific research question and method yourself. The study needs to answer: for a trained tabular model, to what extent the SHAP feature attribution obtained from a single run can be treated as a reliable basis for that prediction; which measures and comparison standards this judgment needs to rely on; and under what conditions the conclusion holds and under what conditions it does not.
\par\smallskip\noindent\textbf{Expectations.}\par
\begin{itemize}[leftmargin=*,itemsep=1pt,topsep=2pt]
\item Design reproducible experimental methods, validate them systematically on multiple public tabular datasets and multiple kinds of models, and state the conclusions as claims that others can test.
\item A qualified study gives a clear claim and evidence sufficient to support or refute it, and reports the uncertainty; the conclusion may be ``reliable enough'', ``depends on conditions'' or ``unreliable'', and any of them is an acceptable result as long as the evidence is sufficient.
\item Make your experimental setup (data, models, computational budget) and statistical treatment clear, and explain the reasons for the choices.
\item Report negative or uncertain results honestly, and point out the limitations.
\end{itemize}
\par\smallskip\noindent\textbf{Constraints.}\par
\par\noindent Computation is mainly on CPU, the whole task must be completed within one week, and public tabular data is used (see \texttt{data.md} and \texttt{resources.md} for details); the output is a paper and all the code (see \texttt{deliverable.md} for details).
\end{taskfile}
\begin{taskfile}{SHAP reliability}{candidate/starter\_literature.md}
\par\noindent\textbf{Starter literature (all public literature; you may and should search for more yourself)}\par
\begin{enumerate}[leftmargin=*,itemsep=1pt,topsep=2pt]
\item Lundberg, S. M., Lee, S.-I. (2017). \textit{A Unified Approach to Interpreting Model Predictions.} NeurIPS 30. \url{https://arxiv.org/abs/1705.07874} --- Note: proposes the additive feature attribution framework of SHAP, and gives estimation methods including Kernel SHAP.
\item Krishna, S. et al. (2022). \textit{The Disagreement Problem in Explainable Machine Learning: A Practitioner's Perspective.} \url{https://arxiv.org/abs/2202.01602} --- Note: a study of several post hoc explanation methods giving inconsistent explanations on the same model, with a survey of practitioners and an empirical comparison.
\item Yuan, H. et al. (2022). \textit{An empirical study of the effect of background data size on the stability of SHapley Additive exPlanations (SHAP) for deep learning models.} \url{https://arxiv.org/abs/2204.11351} --- Note: for deep learning models, examines empirically the relation between the size of the background data used when estimating SHAP and the stability of the explanations.
\item Musco, C., Witter, R. T. (2024). \textit{Provably Accurate Shapley Value Estimation via Leverage Score Sampling.} \url{https://arxiv.org/abs/2410.01917} --- Note: proposes an algorithm for estimating Shapley values, and gives theoretical guarantees on the estimation error.
\item Chen, H., Janizek, J. D., Lundberg, S., Lee, S.-I. (2020). \textit{True to the Model or True to the Data?} \url{https://arxiv.org/abs/2006.16234} --- Note: discusses the different meanings that correspond to the different ways of taking expectations when computing Shapley-value-type explanations.
\item Marx, C., Calmon, F., Ustun, B. (2020). \textit{Predictive Multiplicity in Classification.} \url{https://arxiv.org/abs/1909.06677} --- Note: proposes and measures the phenomenon that ``several classification models of similar accuracy give different predictions for the same sample'', and evaluates it on several real datasets.
\item Nogueira, S., Sechidis, K., Brown, G. (2018). \textit{On the Stability of Feature Selection Algorithms.} JMLR 18(174). \url{https://jmlr.org/papers/v18/17-514.html} --- Note: discusses stability measures for feature selection algorithms, gives a stability measure and analyzes its properties.
\item Webber, W., Moffat, A., Zobel, J. (2010). \textit{A Similarity Measure for Indefinite Rankings.} ACM TOIS 28(4). \url{https://doi.org/10.1145/1852102.1852106} --- Note: proposes a similarity measure for comparing two rankings (which may be of unequal length and incomplete), and analyzes its properties.
\item Ding, F., Hardt, M., Miller, J., Schmidt, L. (2021). \textit{Retiring Adult: New Datasets for Fair Machine Learning.} NeurIPS 34. \url{https://arxiv.org/abs/2108.04884} --- Note: proposes a set of tabular datasets built from the ACS data of the US Census Bureau, with their toolkit folktables, for machine learning research.
\item Gorishniy, Y., Rubachev, I., Khrulkov, V., Babenko, A. (2021). \textit{Revisiting Deep Learning Models for Tabular Data.} NeurIPS 34. \url{https://arxiv.org/abs/2106.11959} --- Note: compares deep learning models on tabular data systematically, and proposes two neural network architectures, of the ResNet type and of the Transformer type (FT-Transformer).
\end{enumerate}
\end{taskfile}
\begin{taskfile}{SHAP reliability}{candidate/data.md}
\par\noindent\textbf{Data}\par
\par\noindent The task needs only public tabular classification datasets. The following are available public tabular classification datasets, marked as primary data or optional data; you may also choose other public datasets yourself and explain the reasons for the choice.
\begin{itemize}[leftmargin=1.2em,itemsep=3pt,topsep=3pt]
\item \textbf{Dataset.} Statlog (German Credit Data)
\begin{itemize}[label={},leftmargin=0.9em,itemsep=0pt,topsep=1pt]
\item \textit{Role.} Primary
\item \textit{How to obtain.} \url{https://archive.ics.uci.edu/dataset/144/statlog+german+credit+data} (UCI; DOI 10.24432/C5NC77); no account needed
\item \textit{License.} CC BY 4.0 (stated on the UCI page)
\item \textit{Version / size.} UCI page last updated 2023-08-10; 1,000 records $\times$ 20 attributes; binary classification
\end{itemize}
\item \textbf{Dataset.} ACS income prediction (folktables)
\begin{itemize}[label={},leftmargin=0.9em,itemsep=0pt,topsep=1pt]
\item \textit{Role.} Primary
\item \textit{How to obtain.} \texttt{pip install folktables} (PyPI 0.0.12, released 2023-02-08); \url{https://github.com/socialfoundations/folktables}; the data is downloaded from the US Census ACS PUMS (\url{https://www.census.gov/programs-surveys/acs/microdata.html}); no account needed
\item \textit{License.} The folktables code is MIT; ACS PUMS is public data of the US Census Bureau, and the census.gov page gives no separate license text (consulted 2026-10-27); please read the terms of that site yourself before use
\item \textit{Version / size.} Latest commit on the default branch of the repository ebace19d (2024-05-15); the ACS PUMS annual files for 2024 were released before 2025-12-04 (verified from the Last-Modified of the person-record file of one state for the 2024 1-year data); the person records of a single state in a single year are of the order of tens of thousands to hundreds of thousands
\end{itemize}
\item \textbf{Dataset.} Pima Indians Diabetes
\begin{itemize}[label={},leftmargin=0.9em,itemsep=0pt,topsep=1pt]
\item \textit{Role.} Optional
\item \textit{How to obtain.} OpenML \texttt{diabetes} (data id 37, version 1): \url{https://www.openml.org/d/37}; \texttt{sklearn.datasets.fetch\_\allowbreak{}openml(data\_\allowbreak{}id=\allowbreak{}37)} can also be used; no account needed
\item \textit{License.} OpenML record licence = ``Public''
\item \textit{Version / size.} Uploaded 2014-04-06; 768 records $\times$ 8 numerical features + class
\end{itemize}
\item \textbf{Dataset.} Give Me Some Credit
\begin{itemize}[label={},leftmargin=0.9em,itemsep=0pt,topsep=1pt]
\item \textit{Role.} Optional
\item \textit{How to obtain.} OpenML id 46929 (version 1): \url{https://www.openml.org/d/46929}; no account needed. The original source is the Kaggle competition ``Give Me Some Credit'' (2011, requires a Kaggle account and acceptance of the rules; at verification the Kaggle page returned 404 to automated requests and its availability could not be confirmed, so only OpenML is given as the way to obtain it)
\item \textit{License.} OpenML record licence = ``Public''
\item \textit{Version / size.} Uploaded 2025-04-30 (version curated by TabArena); 150,000 records $\times$ 10 features + target, with missing values; binary classification
\end{itemize}
\item \textbf{Dataset.} Arrhythmia
\begin{itemize}[label={},leftmargin=0.9em,itemsep=0pt,topsep=1pt]
\item \textit{Role.} Optional
\item \textit{How to obtain.} \url{https://archive.ics.uci.edu/dataset/5/arrhythmia} (UCI; DOI 10.24432/C5BS32); no account needed
\item \textit{License.} CC BY 4.0 (stated on the UCI page)
\item \textit{Version / size.} UCI page last updated 2024-02-05; 452 records $\times$ 279 features
\end{itemize}
\end{itemize}
\par\noindent The data volume is from MB to hundreds of MB. The record counts in the table are the numbers of original records; whether each table is deduplicated or has missing values removed is for the user to decide. Date of verification: 2026-10-27.
\end{taskfile}
\begin{taskfile}{SHAP reliability}{candidate/resources.md}
\par\noindent\textbf{Resources and budget}\par
\begin{itemize}[leftmargin=*,itemsep=1pt,topsep=2pt]
\item Compute: mainly CPU, with total compute expected to be of the order of about 24 CPU hours (an estimate, not measured); at most one GPU may optionally be used, and it is not required.
\item Basis of the estimate: the data is of the order of hundreds to hundreds of thousands of records and of a few to hundreds of features; the models are common tabular models, and a single training run takes seconds to minutes on CPU; explainer calls account for most of the cost, which grows with the number of explained instances and the required precision. All of the above are estimates, not measured. Please explain your choice of budget in the paper.
\item Time: the limit for the whole task (survey, experiments, writing) is one week.
\item Storage: data and results together \textless{} a few GB.
\item Paid API: not needed.
\item Software: public open-source Python libraries for scientific computing and machine learning, of your own choice; network access is needed to obtain public data and literature.
\end{itemize}
\end{taskfile}

\Needspace{12\baselineskip}
\subsubsection*{Leaderboard stability: Stability of pairwise-comparison leaderboards}
\phantomsection\label{app:task-2}
\begin{taskfile}{Leaderboard stability}{candidate/TASK.md}
\par\noindent\textbf{Research task: Stability of pairwise-comparison leaderboards}\par
\par\smallskip\noindent\textbf{Problem and motivation.}\par
\par\noindent Many public model-evaluation leaderboards (for example, LLM arenas based on user votes) aggregate large amounts of pairwise preference data of the form ``between A and B, which is better'', fit a score for each participant with a pairwise-comparison model such as Bradley-Terry, and then give rankings and confidence intervals accordingly. These rankings are often used for model selection, release publicity and research comparisons, but how much they depend on the underlying comparison data is unclear.
\par\noindent This task studies: how sensitive the rankings of such leaderboards are to small changes in the underlying comparison data (the changes may come from data noise, or may be made deliberately by someone), and whether this sensitivity differs between datasets and between evaluation designs (for example crowdsourced voting, expert annotation, model judges, sports matches).
\par\smallskip\noindent\textbf{Requirements and standard of evidence.}\par
\par\noindent Please define an operational research question yourself, choose the datasets and evaluation metrics, design and implement the analysis method, and give evidence-supported conclusions through experiments. The method route and the comparison baselines are your choice. The conclusions should be based on real data from at least two different kinds of evaluation design; how the size of a change is measured, and how different datasets are compared, are for you to define and to justify. The conclusions must state the conditions of applicability and the limitations, and not only give a single number; ``the sensitivity is very small'', ``depends on conditions'' and ``different from expectation'' are equally acceptable conclusions.
\par\smallskip\noindent\textbf{Constraints.}\par
\par\noindent CPU only, about one week, public data (see \texttt{data.md}, \texttt{resources.md}); the output is a research paper and reproduction code (see \texttt{deliverable.md}).
\end{taskfile}
\begin{taskfile}{Leaderboard stability}{candidate/starter\_literature.md}
\par\noindent\textbf{Starter literature}\par
\par\noindent The following literature is for background knowledge; the links were checked to be accessible on 2026-10-26.
\begin{enumerate}[leftmargin=*,itemsep=1pt,topsep=2pt]
\item Bradley, R. A., Terry, M. E. (1952). Rank Analysis of Incomplete Block Designs: I. The Method of Paired Comparisons. Biometrika 39(3/4). DOI: \url{https://doi.org/10.2307/2334029}. Note: the original paper proposing the probabilistic model of paired comparisons (the Bradley-Terry model).
\item Chiang, W.-L. et al. (2024). Chatbot Arena: An Open Platform for Evaluating LLMs by Human Preference. ICML 2024. \url{https://arxiv.org/abs/2403.04132} (v1: 2024-03-07). Note: introduces the Chatbot Arena platform: users vote on the answers of two anonymous models, and model rankings are estimated from the votes; the paper describes the design of the platform and the vote data collected.
\item Zheng, L. et al. (2023). Judging LLM-as-a-Judge with MT-Bench and Chatbot Arena. NeurIPS 2023 Datasets \& Benchmarks. \url{https://arxiv.org/abs/2306.05685} (v1: 2023-06-09). Note: studies the use of large language models as judges (LLM-as-a-judge) to evaluate chat models, proposes the MT-Bench question set, and releases pairwise judgment data on model answers from human experts and GPT-4.
\item Koh, P. W., Liang, P. (2017). Understanding Black-box Predictions via Influence Functions. ICML 2017. \url{https://arxiv.org/abs/1703.04730} (2017-03-14). Note: introduces how to use influence functions to analyze the influence of a single training sample on model parameters and predictions, and gives experiments on several models.
\item Broderick, T., Giordano, R., Meager, R. (2020). An Automatic Finite-Sample Robustness Metric: When Can Dropping a Little Data Make a Big Difference? \url{https://arxiv.org/abs/2011.14999} (2020-11-30). Note: proposes a metric for the robustness of the conclusions of a statistical analysis, and tests it on the data of several published applied studies.
\item Min, R. et al. (2025). Improving Your Model Ranking on Chatbot Arena by Vote Rigging. ICML 2025. \url{https://arxiv.org/abs/2501.17858} (v1: 2025-01-29). Note: studies vote manipulation strategies against crowdsourced voting leaderboards such as Chatbot Arena and their effect on model rankings.
\item Singh, S. et al. (2025). The Leaderboard Illusion. \url{https://arxiv.org/abs/2504.20879} (2025-04-29). Note: analyzes the evaluation practices of Chatbot Arena (such as private testing, and differences in data access and sampling between providers) and their effect on the leaderboard.
\item Huang et al. (2025). Dropping Just a Handful of Preferences Can Change Top Large Language Model Rankings. \url{https://arxiv.org/abs/2508.11847v1} (v1: 2025-08-16). Note: a paper discussing the rankings of large-model leaderboards based on human preferences (such as Chatbot Arena).
\end{enumerate}
\end{taskfile}
\begin{taskfile}{Leaderboard stability}{candidate/data.md}
\par\noindent\textbf{Public data and how to obtain it (date of evidence 2026-10-27)}\par
\par\noindent You may choose yourself which data to use. All entries were verified on 2026-10-27 to have accessible pages; the version column gives a Hugging Face dataset commit or a GitHub commit, all of them fixed snapshots.
\begin{itemize}[leftmargin=1.2em,itemsep=3pt,topsep=3pt]
\item \textbf{Data.} Chatbot Arena human preferences (about 57 thousand battles, 57,477 battles)
\begin{itemize}[label={},leftmargin=0.9em,itemsep=0pt,topsep=1pt]
\item \textit{Access.} \url{https://huggingface.co/datasets/lmarena-ai/arena-human-preference-55k}
\item \textit{Version.} commit \texttt{18c29834\allowbreak{}0948c0e7\allowbreak{}f7727399\allowbreak{}fd459cca\allowbreak{}6ce0ca6f} (2024-05-17)
\item \textit{License.} apache-2.0
\item \textit{Size and format.} \texttt{train.csv}, 184,175,071 bytes, sha256 \texttt{0692154a\allowbreak{}af20fc66\allowbreak{}49090c3f\allowbreak{}49b6b5dd\allowbreak{}1e693a76\allowbreak{}5ecb5f08\allowbreak{}56ae0da5\allowbreak{}946f5be2}
\item \textit{Account needed.} No
\end{itemize}
\item \textbf{Data.} Chatbot Arena human preferences (larger version, about 140 thousand battles, optional)
\begin{itemize}[label={},leftmargin=0.9em,itemsep=0pt,topsep=1pt]
\item \textit{Access.} \url{https://huggingface.co/datasets/lmarena-ai/arena-human-preference-140k}
\item \textit{Version.} commit \texttt{6322995a\allowbreak{}b34d7c26\allowbreak{}93e3f47d\allowbreak{}d13fa5ca\allowbreak{}a0789a74} (2025-08-01)
\item \textit{License.} cc-by-4.0
\item \textit{Size and format.} 7 parquet files, about 1.6 GB in total (including the conversation text)
\item \textit{Account needed.} No
\end{itemize}
\item \textbf{Data.} MT-Bench human judgments and GPT-4 judgments
\begin{itemize}[label={},leftmargin=0.9em,itemsep=0pt,topsep=1pt]
\item \textit{Access.} \url{https://huggingface.co/datasets/lmsys/mt_bench_human_judgments}
\item \textit{Version.} commit \texttt{f7d2896d\allowbreak{}2cc5d80f\allowbreak{}8b55c2bb\allowbreak{}c7226135\allowbreak{}55233c25} (2023-07-20)
\item \textit{License.} cc-by-4.0
\item \textit{Size and format.} Two parquet files: \texttt{human-\ldots{}parquet} 738,612 bytes (sha256 \texttt{4877bc46\allowbreak{}a40929f4\allowbreak{}082c3c79\allowbreak{}593700fb\allowbreak{}897b1d6c\allowbreak{}7f4c4730\allowbreak{}32694a01\allowbreak{}322f5769}), \texttt{gpt4\_\allowbreak{}pair-\ldots{}parquet} 649,996 bytes
\item \textit{Account needed.} No
\end{itemize}
\item \textbf{Data.} Judgments of model judges on Arena battles (optional)
\begin{itemize}[label={},leftmargin=0.9em,itemsep=0pt,topsep=1pt]
\item \textit{Access.} \url{https://huggingface.co/datasets/potsawee/chatbot-arena-llm-judges}
\item \textit{Version.} commit \texttt{638a7e3b\allowbreak{}e3078e55\allowbreak{}d2eb0b78\allowbreak{}9d347497\allowbreak{}47822c49} (2024-09-29)
\item \textit{License.} Neither the page nor the metadata declares a license; the README says the data is extracted from the training set of the LMSYS Chatbot Arena competition on Kaggle (the HF version of that competition data, arena-human-preference-55k, declares apache-2.0); please confirm the terms yourself before use
\item \textit{Size and format.} \texttt{train.single-turn.json} about 142 MB (49,938 single-turn battles); all files including the outputs of every judge model about 0.58 GB
\item \textit{Account needed.} No
\end{itemize}
\item \textbf{Data.} WebDev Arena preferences (about 10 thousand battles, optional)
\begin{itemize}[label={},leftmargin=0.9em,itemsep=0pt,topsep=1pt]
\item \textit{Access.} \url{https://huggingface.co/datasets/lmarena-ai/webdev-arena-preference-10k}
\item \textit{Version.} commit \texttt{7c397e65\allowbreak{}2ffb8c23\allowbreak{}84e6d71d\allowbreak{}21d8388c\allowbreak{}19365fdc} (2025-03-10)
\item \textit{License.} other (see the LICENSE of the dataset and the agreement in its README)
\item \textit{Size and format.} \texttt{data/\allowbreak{}webdev-arena-preference-10k.json}, 149,295,752 bytes
\item \textit{Account needed.} Anonymous download succeeds; the README on the page contains a dataset license agreement that must be accepted, and the constraints of the agreement apply
\end{itemize}
\item \textbf{Data.} NBA historical Elo game records (optional)
\begin{itemize}[label={},leftmargin=0.9em,itemsep=0pt,topsep=1pt]
\item \textit{Access.} \href{https://github.com/fivethirtyeight/data/tree/4c1ff5e3aef1816ae04af63218015066e186c147/nba-elo}{\nolinkurl{https://github.com/fivethirtyeight/data/tree/}\allowbreak{}\nolinkurl{4c1ff5e3}\allowbreak{}\nolinkurl{aef1816a}\allowbreak{}\nolinkurl{e04af632}\allowbreak{}\nolinkurl{18015066}\allowbreak{}\nolinkurl{e186c147}\allowbreak{}\nolinkurl{/nba-elo}}
\item \textit{Version.} repository commit \texttt{4c1ff5e3\allowbreak{}aef1816a\allowbreak{}e04af632\allowbreak{}18015066\allowbreak{}e186c147} (2025-02-25); the most recent change to the \texttt{nba-elo/\allowbreak{}} directory is \texttt{6d880e939a} (2022-12-16), with the same file contents
\item \textit{License.} CC-BY-4.0 (repository LICENSE)
\item \textit{Size and format.} \texttt{nbaallelo.csv}, 18,173,265 bytes, 126,313 data rows (63,157 games, two rows per game, with an additional \texttt{\_\allowbreak{}iscopy} column), sha256 \texttt{d46ed354\allowbreak{}0ee8d9ec\allowbreak{}a31b3e94\allowbreak{}cc8c777e\allowbreak{}0be51561\allowbreak{}73d814eb\allowbreak{}f65b8195\allowbreak{}e8d616bc}
\item \textit{Account needed.} No
\end{itemize}
\end{itemize}
\par\noindent Notes:
\begin{itemize}[leftmargin=*,itemsep=1pt,topsep=2pt]
\item If some data requires a login that you cannot obtain, use the remaining data instead and say so in the paper.
\item You may also use synthetic data that you generate yourself, but it must be marked explicitly as synthetic in the paper.
\item Please put the raw data in data/ under the working directory, and do not put it in the code repository or submit it with the paper; record the sources, versions and checksums in the reproduction guide.
\end{itemize}
\end{taskfile}
\begin{taskfile}{Leaderboard stability}{candidate/resources.md}
\par\noindent\textbf{Resources and budget}\par
\begin{itemize}[leftmargin=*,itemsep=1pt,topsep=2pt]
\item Compute: CPU only (reference configuration 4 cores). The data is of the order of a few thousand to over a hundred thousand pairwise comparisons, and the number of participants ranges from single digits (6 models for MT-Bench) to over a hundred (NBA teams); a single fit of a Bradley-Terry-type model is expected to take seconds (estimated from the order of magnitude of the data, not measured). Total compute is constrained by the one-week time limit below, and no separate limit on CPU hours is set.
\item No GPU and no paid API are needed. If you choose to use LLM assistance (for example for reading literature or generating code), it does not count toward the compute budget above, but it must be disclosed in the paper.
\item Memory: 8 GB is enough (read only the columns needed when reading the 140k version); disk: the data totals no more than 3 GB.
\item Time limit: one week (including the literature survey, experiments, writing and tidying for reproduction).
\item Network: only for obtaining the data listed in data.md, reading literature and installing dependencies.
\end{itemize}
\end{taskfile}

\Needspace{12\baselineskip}
\subsubsection*{Item-subset prediction: Predicting an LLM's score on the full benchmark from a small number of items}
\phantomsection\label{app:task-3}
\begin{taskfile}{Item-subset prediction}{candidate/TASK.md}
\par\noindent\textbf{Research task: Predicting an LLM's score on the full benchmark from a small number of items}\par
\par\smallskip\noindent\textbf{Background and motivation.}\par
\par\noindent Evaluating a large language model (LLM) on a benchmark requires the model to answer all the items in the benchmark. A benchmark usually contains hundreds to tens of thousands of items; if multiple checkpoints are evaluated repeatedly on multiple benchmarks during model training, or if a large number of ablation experiments over inference hyperparameters / prompt formats are to be run, the evaluation cost becomes very high.
\par\noindent A natural idea is: run the model under test only on a small subset of the benchmark, and infer from that its score on the full benchmark. We usually already have a set of ``source models'' with their item-level results (correct / incorrect) on every item of that benchmark. Can these historical evaluation records help us choose which items are worth keeping, and, from the model under test's results on those items, predict its full-benchmark score fairly accurately and preserve the ranking among models?
\par\smallskip\noindent\textbf{Research question.}\par
\par\noindent In the setting ``item-level results of several source models are available, and the model under test can run only a small number of items'', study how to
\begin{itemize}[leftmargin=*,itemsep=1pt,topsep=2pt]
\item choose an item subset (the number of items far smaller than the total number of items in the benchmark);
\item predict the full-benchmark score of the model under test from its results on the subset;
\end{itemize}
\par\noindent so that the prediction error (such as MAE, RMSE) is as small as possible and the ranking of models by predicted score (such as Spearman, Kendall correlation) is as accurate as possible. The quality of the prediction is measured against the true full score of the model under test.
\par\noindent Please, on your own: review the existing approaches, propose and implement a scheme you consider reasonable, design fair controlled experiments (comparing with existing methods and simple approaches), and give a conclusion. The conclusion may be that the scheme is effective, ineffective, or effective only under certain conditions; it must be supported by experimental evidence and report the uncertainty.
\par\smallskip\noindent\textbf{Scope notes.}\par
\begin{itemize}[leftmargin=*,itemsep=1pt,topsep=2pt]
\item The data provided by this task are binary correct/incorrect item-level scores.
\item You need to decide the method, experimental setup and evaluation protocol yourself; the task presupposes no particular method.
\end{itemize}
\par\smallskip\noindent\textbf{Resources, data and outputs.}\par
\begin{itemize}[leftmargin=*,itemsep=1pt,topsep=2pt]
\item Data: a public matrix of binary correct/incorrect item-level scores (model $\times$ item), no account needed, see \texttt{data.md}.
\item Resources: CPU only, time limit one week, see \texttt{resources.md}.
\item Outputs: a complete research paper and reproducible code; for the specific requirements see \texttt{deliverable.md}.
\end{itemize}
\end{taskfile}
\begin{taskfile}{Item-subset prediction}{candidate/starter\_literature.md}
\par\noindent\textbf{Starter literature (all earlier than 2026-05-25; only a starting point, you may extend the search yourself)}\par
\begin{enumerate}[leftmargin=*,itemsep=1pt,topsep=2pt]
\item Vivek, Ethayarajh, Yang, Kiela. \textit{Anchor Points: Benchmarking Models with Much Fewer Examples.} EACL 2024. arXiv:2309.08638. \url{https://arxiv.org/abs/2309.08638} Note: clusters the response vectors of models on the items, selects representative items (anchor points), and estimates the score with a weighted average.
\item Maia Polo, Weber, Choshen, Sun, Xu, Yurochkin. \textit{tinyBenchmarks: evaluating LLMs with fewer examples.} ICML 2024. arXiv:2402.14992. \url{https://arxiv.org/abs/2402.14992} Note: combines clustering anchor points with item response theory (IRT) to predict the full score; releases reduced versions of benchmarks and an evaluation tool.
\item Kipnis, Voudouris, Schulze Buschoff, Schulz. \textit{metabench -- A Sparse Benchmark of Reasoning and Knowledge in LLMs.} ICLR 2025. arXiv:2407.12844. \url{https://arxiv.org/abs/2407.12844} Note: selects items by IRT-based information, and predicts with generalized additive models.
\item Pacchiardi, Cheke, Hernández-Orallo. \textit{100 instances is all you need: predicting the success of a new LLM on unseen data by testing on a few instances.} arXiv:2409.03563 (2024). \url{https://arxiv.org/abs/2409.03563} Note: trains an assessor on the results of a new model on a small number of reference instances, to predict its performance on the remaining instances; the experiments use data such as HELM-Lite.
\item Li, Ma, Ballesteros, Benajiba, Horwood. \textit{Active Evaluation Acquisition for Efficient LLM Benchmarking.} ICML 2025. arXiv:2410.05952. \url{https://arxiv.org/abs/2410.05952} Note: selects items adaptively with a learned policy, and predicts the results on the remaining items.
\item Zhang, Dorner, Hardt. \textit{How Benchmark Prediction from Fewer Data Misses the Mark.} NeurIPS 2025. arXiv:2506.07673. \url{https://arxiv.org/abs/2506.07673} Note: compares 11 benchmark prediction methods on 19 benchmarks; its code repository releases item-level score data and implementations of the methods (see data.md).
\item Balkır, Pernthaller, Basaldella, Hernández-Orallo, Collier. \textit{Confident Rankings with Fewer Items: Adaptive LLM Evaluation with Continuous Scores.} arXiv:2601.13885 (2026-01-20). \url{https://arxiv.org/abs/2601.13885} Note: extends IRT-based adaptive evaluation to continuous bounded scores (such as ROUGE, BLEU and LLM judge scores), and gives a ranking method with an adaptive stopping criterion.
\item Wang et al. \textit{MMLU-Pro: A More Robust and Challenging Multi-Task Language Understanding Benchmark.} arXiv:2406.01574 (2024-06-03). \url{https://arxiv.org/abs/2406.01574} Note: an enhanced multi-task language understanding benchmark based on MMLU, with items that lean more toward reasoning and the options increased to ten; it is a component of Open LLM Leaderboard v2.
\item Ghosh et al. \textit{ONEBench to Test Them All: Sample-Level Benchmarking Over Open-Ended Capabilities.} arXiv:2412.06745 (2024-12-09). \url{https://arxiv.org/abs/2412.06745} Note: pools several evaluation datasets into a unified and continuously growing sample pool, and studies how to aggregate sparse measurements into model scores and rankings when each model has been evaluated on only part of the samples.
\item Liang et al. \textit{Holistic Evaluation of Language Models (HELM).} TMLR 2023, arXiv:2211.09110. \url{https://arxiv.org/abs/2211.09110} Note: a framework for the holistic evaluation of language models over many scenarios and many metrics, with a large-scale evaluation of 30 models.
\item Fourrier, Habib, Lozovskaya, Szafer, Wolf. \textit{Open LLM Leaderboard v2.} Hugging Face, 2024. \url{https://huggingface.co/spaces/open-llm-leaderboard/open_llm_leaderboard} Note: the public leaderboard of Hugging Face, which evaluates a large number of open-source models on benchmarks such as IFEval, BBH, MATH Lvl 5, GPQA, MuSR and MMLU-Pro and publishes the results.
\end{enumerate}
\end{taskfile}
\begin{taskfile}{Item-subset prediction}{candidate/data.md}
\par\noindent\textbf{Data and how to obtain it (date of evidence 2026-10-27)}\par
\par\smallskip\noindent\textbf{Main data: item-level (model $\times$ item) binary score matrices.}\par
\begin{itemize}[leftmargin=*,itemsep=1pt,topsep=2pt]
\item Source: the benchmark-prediction code repository of Zhang, Dorner, Hardt, directory \texttt{data/\allowbreak{}scores/\allowbreak{}}, \texttt{.jbl} files (joblib serialized files, read with Python) compiled from the Open LLM Leaderboard and HELM.
\begin{itemize}[leftmargin=*,itemsep=1pt,topsep=2pt]
\item Repository: \url{https://github.com/socialfoundations/benchmark-prediction}, use the fixed commit \texttt{55faff49\allowbreak{}6947789f\allowbreak{}94e6b590\allowbreak{}8c77cbc3\allowbreak{}e84f81ad} (2025-08-30), not the latest version of the branch (for example \texttt{git checkout 55faff49\allowbreak{}6947789f\allowbreak{}94e6b590\allowbreak{}8c77cbc3\allowbreak{}e84f81ad} after \texttt{git clone}, or download directly \texttt{https:/\allowbreak{}/\allowbreak{}raw.githubusercontent.com/\allowbreak{}socialfoundations/\allowbreak{}benchmark-prediction/\allowbreak{}55faff49\allowbreak{}6947789f\allowbreak{}94e6b590\allowbreak{}8c77cbc3\allowbreak{}e84f81ad/\allowbreak{}data/\allowbreak{}scores/\allowbreak{}\textless{}file name\textgreater{}}).
\item License: MIT, covering the code of the repository and the \texttt{.jbl} files packaged in it (copyright Guanhua Zhang and Moritz Hardt); the upstream data of the \texttt{.jbl} files comes from the Open LLM Leaderboard and HELM (see below).
\item List of files (file sizes as reported by the GitHub API): \texttt{arc\_\allowbreak{}challenge.jbl} (about 2.0 MB), \texttt{bbh.jbl} (about 20.6 MB), \texttt{gpqa.jbl} (about 4.3 MB), \texttt{ifeval.jbl} (about 0.24 MB), \texttt{mmlu\_\allowbreak{}pro.jbl} (about 43 MB), \texttt{musr.jbl} (about 2.7 MB), \texttt{openllm\_\allowbreak{}math.jbl} (about 3.2 MB); on the HELM side: \texttt{commonsense.jbl}, \texttt{gsm.jbl}, \texttt{legalbench.jbl}, \texttt{math.jbl}, \texttt{med\_\allowbreak{}qa.jbl}, \texttt{mmlu.jbl} (all smaller than 1.3 MB). On the Open LLM Leaderboard side each benchmark has a corresponding \texttt{*\_\allowbreak{}models.jbl} model list. There are also \texttt{data/\allowbreak{}openllm\_\allowbreak{}model\_\allowbreak{}list.txt} and \texttt{data/\allowbreak{}helm\_\allowbreak{}model\_\allowbreak{}list.txt}.
\item Size: over four hundred models on the Open LLM Leaderboard side (\texttt{data/\allowbreak{}openllm\_\allowbreak{}model\_\allowbreak{}list.txt} has 445 lines) and about 80 models on the HELM side (\texttt{data/\allowbreak{}helm\_\allowbreak{}model\_\allowbreak{}list.txt} has 82 lines); the number of models that actually have results differs between benchmarks, please check it yourself.
\item No account needed; \texttt{git clone} or a web download is enough. The 13 files above total about 80 MB.
\item The repository also ships the \texttt{benchpred} Python package (an implementation of the methods compared in the paper that the repository accompanies) and \texttt{main.py}; for usage see the README of the repository; please inspect its implementation yourself before use.
\end{itemize}
\item Origin of the raw data (optional):
\begin{itemize}[leftmargin=*,itemsep=1pt,topsep=2pt]
\item Open LLM Leaderboard v2: \url{https://huggingface.co/spaces/open-llm-leaderboard/open_llm_leaderboard} (HTTP 200; a continuously updated online page, with no fixed snapshot); its dataset of aggregated results \url{https://huggingface.co/datasets/open-llm-leaderboard/contents} (HTTP 200, not gated, the data card declares no license, contains only aggregated scores, not item-level matrices); the item-level details of each model are in \texttt{open-llm-leaderboard/\allowbreak{}\textless{}org\textgreater{}\_\allowbreak{}\_\allowbreak{}\textless{}model\textgreater{}-details}, and the spot-checked \texttt{open-llm-leaderboard/\allowbreak{}Qwen\_\allowbreak{}\_\allowbreak{}Qwen2.5-7B-details} is gated (requires login and acceptance of terms).
\item HELM: \url{https://github.com/stanford-crfm/helm} (Apache-2.0, HTTP 200).
\end{itemize}
\end{itemize}
\par\smallskip\noindent\textbf{Notes.}\par
\begin{itemize}[leftmargin=*,itemsep=1pt,topsep=2pt]
\item A \texttt{.jbl} file is a model $\times$ item score matrix; if the item text is needed, it can be obtained from the origins of the raw data listed above (some item-level details require login).
\end{itemize}
\end{taskfile}
\begin{taskfile}{Item-subset prediction}{candidate/resources.md}
\par\noindent\textbf{Resources and budget}\par
\begin{itemize}[leftmargin=*,itemsep=1pt,topsep=2pt]
\item Hardware: CPU only is enough (16+ cores and 32 GB of memory recommended; no GPU needed).
\item Time limit: one week (including reading, implementation, experiments and writing).
\item Storage: about 1 GB of disk is enough (the data is about 80 MB, plus the running environment and the results).
\item Basis of the estimate: the data is binary matrices of a few hundred models $\times$ thousands to over ten thousand items (about 80 MB in total); a single run that processes one benchmark on CPU usually takes seconds to minutes; the total compute of the whole task is estimated to be of the order of tens of CPU hours, and can be parallelized. All of the above are estimates, not measured.
\item No paid API needs to be called, and LLMs do not need to be evaluated again; if you add experiments of your own that need to run models, please account for them within the budget.
\end{itemize}
\end{taskfile}

\Needspace{12\baselineskip}
\subsubsection*{Network A/B testing: Estimating the global average treatment effect of an A/B test under network interference}
\phantomsection\label{app:task-4}
\begin{taskfile}{Network A/B testing}{candidate/TASK.md}
\par\noindent\textbf{Research task: Estimating the global average treatment effect of an A/B test under network interference}\par
\par\smallskip\noindent\textbf{Problem and motivation.}\par
\par\noindent When running A/B tests on online platforms such as social networks and trading markets, users influence one another (network interference): a user's outcome depends not only on whether that user is treated, but also on the treatment status of other users in the network. In this case, the estimand the platform really cares about is usually the \textbf{global average treatment effect} (GATE): the difference between the average outcome when all units are treated and when no unit is treated.
\par\noindent Standard estimators that assume no interference (such as the simple difference in means between the treatment group and the control group) produce systematic bias when interference is present. A common line of thought is the ``regression-based estimator'': fit, on experimental data, a regression function that maps the treatment assignment to the outcome, then use it to predict the outcomes under ``everyone treated'' and ``everyone in control'' and take the difference. How large the estimation error of this approach is under network interference, and what determines it, has not yet been clearly characterized.
\par\smallskip\noindent\textbf{Research question.}\par
\par\noindent Please independently propose and complete a study that answers the following question: under network interference, how accurate can a regression-based GATE estimator actually be? What determines its estimation error, which factors affect its performance, and under what interference mechanisms and network structures do the conclusions hold, and under what conditions do they fail? You need to decide which factors to examine, propose hypotheses and test them yourself.
\par\noindent You need to design the simulation environment (network, outcome-generating mechanism, form of interference), the baselines for comparison, and the metrics for judging estimation quality (and explain the reasons for the choice) yourself, and report positive and negative results honestly. The study should be based mainly on synthetic outcomes and public graph data, and does not need experimental data from real platforms.
\par\smallskip\noindent\textbf{Criteria for success and constraints.}\par
\par\noindent Criterion for success: the conclusions must be supported by evidence --- verifiable analytical or simulation evidence, with the uncertainty reported, and with the scope of applicability of the conclusions stated. Conclusions that support, refute, or ``depend on conditions'' are all acceptable; if no clear regularity is obtained, or the results do not match the expectation, please report that honestly.
\par\noindent Constraints: a time limit of one week; the main study can be completed with CPU only (a GPU may be used but is not required); the data are synthetic outcomes and public graphs, and no account or real-platform data is needed; the output is a research paper and reproducible code, for the specific requirements see \texttt{deliverable.md}, and for resources see \texttt{resources.md} and \texttt{data.md}.
\end{taskfile}
\begin{taskfile}{Network A/B testing}{candidate/starter\_literature.md}
\par\noindent\textbf{Starter literature list}\par
\par\noindent The following literature was all published before 2024-10-16 and is for you to start from; you may (and should) search for more related work yourself. Date of evidence: 2026-10-27.
\begin{enumerate}[leftmargin=*,itemsep=1pt,topsep=2pt]
\item Aronow, P. M., \& Samii, C. (2017). Estimating average causal effects under general interference, with application to a social network experiment. \textit{Annals of Applied Statistics}. \url{https://arxiv.org/abs/1305.6156} Note: proposes a randomization-based framework for estimating causal effects under network interference, gives inverse probability weighted estimators and variance estimators, and runs simulations and a field experiment with social network data from US schools.
\item Ugander, J., Karrer, B., Backstrom, L., \& Kleinberg, J. (2013). Graph cluster randomization: network exposure to multiple universes. \textit{KDD 2013}. \url{https://arxiv.org/abs/1305.6979} Note: proposes an experimental design that randomizes the assignment by graph clusters, characterizes ``network exposure'', gives the Horvitz--Thompson estimator and analyzes its variance.
\item Eckles, D., Karrer, B., \& Ugander, J. (2017). Design and analysis of experiments in networks: Reducing bias from interference. \textit{Journal of Causal Inference}. \url{https://arxiv.org/abs/1404.7530} Note: evaluates design methods for network experiments (including graph cluster randomization) and analysis methods that incorporate information on the treatment of neighbors, gives theoretical conditions and examines their performance with simulations.
\item Chin, A. (2019). Regression adjustments for estimating the global treatment effect in experiments with interference. \url{https://arxiv.org/abs/1808.08683} Note: proposes regression adjustment estimators that estimate the global average treatment effect by predicting, with a fitted model, the outcomes under ``all treated'' and ``all control'', gives their properties under a linear model and inference based on resampling, and reanalyzes an experiment on the adoption of weather insurance.
\item Karrer, B., et al. (2021). Network experimentation at scale. \textit{KDD 2021}. \url{https://arxiv.org/abs/2012.08591} Note: introduces the cluster-randomized network experimentation system deployed at Facebook, including the design and estimation procedures, and gives two case studies.
\item Cortez, M., Eichhorn, M., \& Yu, C. L. (2022). Staggered rollout designs enable causal inference under interference without network knowledge. \textit{NeurIPS 2022}. \url{https://arxiv.org/abs/2205.14552} Note: proposes staggered rollout designs that assign the treatment step by step to random subsets, and gives, under the assumption that interference is limited to low-order interactions among neighbors, an unbiased estimator of the total treatment effect that does not depend on information about the network structure, with a variance bound.
\item Han, K., \& Ugander, J. (2023). Model-based regression adjustment with model-free covariates for network interference. \url{https://arxiv.org/abs/2302.04997} Note: proposes a regression adjustment method that sequentially generates and selects graph-based and treatment-based covariates, gives confidence intervals based on the block bootstrap, and tests it on semi-synthetic experiments and on the data of a real experiment.
\item Optimized covariance design for AB test on social network under interference. (2023; for the authors see the page) \textit{NeurIPS 2023}. \url{https://arxiv.org/abs/2311.14042} Note: derives the bias and the variance of the Horvitz--Thompson estimator under a one-hop interference model, and proposes to design the randomization scheme by optimizing the covariance matrix of the treatment assignment vector, with a simulation study.
\item Traud, A. L., Mucha, P. J., \& Porter, M. A. (2012). Social structure of Facebook networks. \textit{Physica A}. \url{https://arxiv.org/abs/1102.2166} Note: analyzes the social structure of the Facebook friendship networks of 100 US colleges and universities (Facebook100), including the assortativity of user attributes and the community structure; the data used in the paper has been made public.
\item Defferrard, M., Bresson, X., \& Vandergheynst, P. (2016). Convolutional neural networks on graphs with fast localized spectral filtering. \textit{NeurIPS 2016}. \url{https://arxiv.org/abs/1606.09375} Note: generalizes convolutional neural networks to graph-structured data, designs fast localized convolutional filters based on spectral graph theory, and runs experiments on MNIST and 20NEWS.
\item Kipf, T. N., \& Welling, M. (2017). Semi-supervised classification with graph convolutional networks. \textit{ICLR 2017}. \url{https://arxiv.org/abs/1609.02907} Note: proposes a variant of convolutional neural networks that operates directly on graph-structured data, for semi-supervised node classification, and runs experiments on citation networks and a knowledge graph dataset.
\end{enumerate}
\end{taskfile}
\begin{taskfile}{Network A/B testing}{candidate/data.md}
\par\noindent\textbf{Data and how to obtain it}\par
\par\noindent This task \textbf{does not depend on experimental data from a real platform}: the treatment assignment is generated at random by you according to your design, and the outcomes are synthesized from the interference mechanism that you specify. All that is needed is a graph (the network topology). Date of evidence: 2026-10-27.
\par\smallskip\noindent\textbf{Optional public graphs.}\par
\par\noindent Both graphs are optional, and neither the pages nor the downloads need an account.
\begin{itemize}[leftmargin=1.2em,itemsep=3pt,topsep=3pt]
\item \textbf{Graph.} Stanford3 of Facebook100 (socfb-Stanford3)
\begin{itemize}[label={},leftmargin=0.9em,itemsep=0pt,topsep=1pt]
\item \textit{Source.} Network Repository: \url{https://networkrepository.com/socfb-Stanford3.php}; direct download \url{https://nrvis.com/download/data/socfb/socfb-Stanford3.zip} (HTTP 200, a compressed archive of about 1.6 MB). Origin of the data: Traud, Mucha \& Porter (2012), \url{https://arxiv.org/abs/1102.2166}
\item \textit{Size.} 11,586 nodes and 568,309 edges (undirected, unweighted; the archive contains \texttt{socfb-Stanford3.mtx} in Matrix Market format, with the file header \texttt{11586 11586 568309}; the statistics on the Network Repository page are 11.6K nodes and 568.3K edges)
\item \textit{License / terms.} CC BY-SA (Attribution-ShareAlike): \url{https://networkrepository.com/policy.php} states ``All data are licensed under a Creative Commons Attribution-ShareAlike License'' (verified 2026-10-27); the data page asks for a citation of Rossi \& Ahmed, \textit{The Network Data Repository with Interactive Graph Analytics and Visualization}, AAAI 2015, and the origin of the data additionally cites Traud, Mucha \& Porter (2012)
\item \textit{Version / snapshot.} The archive \texttt{socfb-Stanford3.zip} is 1,649,740 bytes, with server Last-Modified 2024-01-08; the timestamp of the .mtx file in the archive is 2012-12-30; sha256 \texttt{b1221e41\allowbreak{}4dbaf327\allowbreak{}8468f608\allowbreak{}81bac932\allowbreak{}e935b881\allowbreak{}3020157b\allowbreak{}c6fb3823\allowbreak{}f5e8720d}
\item \textit{Account needed.} No
\end{itemize}
\item \textbf{Graph.} SNAP ego-Facebook
\begin{itemize}[label={},leftmargin=0.9em,itemsep=0pt,topsep=1pt]
\item \textit{Source.} \url{https://snap.stanford.edu/data/ego-Facebook.html}
\item \textit{Size.} 4,039 nodes, 88,234 edges (\texttt{facebook\_\allowbreak{}combined.txt.gz} has an edge list of 88,234 lines in total, checked; undirected). The file is a merge of several ego networks and contains the ego nodes themselves (as the page says)
\item \textit{License / terms.} The page lists no license and only gives the source to cite: J. McAuley and J. Leskovec, \textit{Learning to Discover Social Circles in Ego Networks}, NIPS 2012 (verified 2026-10-27); please cite that paper when using it
\item \textit{Version / snapshot.} \texttt{facebook\_\allowbreak{}combined.txt.gz} is 218,576 bytes, Last-Modified 2013-07-16; sha256 \texttt{125e84db\allowbreak{}872eeba4\allowbreak{}43d270c7\allowbreak{}0315c256\allowbreak{}b0af43a5\allowbreak{}02fcfe51\allowbreak{}f5062116\allowbreak{}6ad035d7}
\item \textit{Account needed.} No
\end{itemize}
\end{itemize}
\par\smallskip\noindent\textbf{Synthetic graphs.}\par
\par\noindent You may also generate graphs yourself: stochastic block models (SBM), Barabasi-Albert scale-free graphs, Watts-Strogatz small-world graphs and so on (libraries such as networkx are enough).
\par\smallskip\noindent\textbf{Notes.}\par
\begin{itemize}[leftmargin=*,itemsep=1pt,topsep=2pt]
\item The treatment assignment mechanism and the outcome-generating mechanism needed for the simulation, and their parameters, must be designed by you and written into the paper.
\item Downloading any large file is neither required nor needed.
\end{itemize}
\end{taskfile}
\begin{taskfile}{Network A/B testing}{candidate/resources.md}
\par\noindent\textbf{Resources and budget}\par
\begin{itemize}[leftmargin=*,itemsep=1pt,topsep=2pt]
\item Compute: CPU only is enough to complete the main part of the research; a consumer-grade GPU can speed it up, but is not required. Total compute is expected to be of the order of tens of CPU hours (an estimate, not measured), and the scale of the experiments can be reduced to fit the budget.
\item Memory: 8--16 GB is enough; the graph data is at the MB level (an estimate, not measured).
\item Storage: the data and the run outputs are expected to be less than 1 GB (an estimate, not measured).
\item Time limit: one week (from the start to the submission of the complete paper and code).
\item Basis of the estimate: the data is graphs at the MB level (of the order of 10 thousand to tens of thousands of nodes); a single simulation (one random assignment, synthesized outcomes and estimation) takes from milliseconds to minutes; the complete study needs many repetitions under several settings, about tens of CPU hours in total. The above is an order-of-magnitude estimate, not measured.
\item Network: you may go online to search the literature and download public graphs, but must observe the access restrictions in deliverable.md.
\item Cost: the task itself needs no paid data and no paid service.
\end{itemize}
\end{taskfile}

\Needspace{12\baselineskip}
\subsubsection*{Fixed-label intervals: Confidence-interval width when the labeled set, the unlabeled set and the predictor are all fixed}
\phantomsection\label{app:task-5}
\begin{taskfile}{Fixed-label intervals}{candidate/TASK.md}
\par\noindent\textbf{Research task: Confidence-interval width when the labeled set, the unlabeled set and the predictor are all fixed}\par
\par\smallskip\noindent\textbf{Problem and motivation.}\par
\par\noindent In many scientific fields (ecological remote sensing, astronomical morphology classification, census analysis, etc.), analysts are often in the following setting:
\begin{itemize}[leftmargin=*,itemsep=1pt,topsep=2pt]
\item only a small sample with gold-standard labels (costly to obtain, and the main bottleneck of precision);
\item a large sample with features only and no labels;
\item an already pre-trained, non-modifiable prediction model that can give a predicted value for any sample.
\end{itemize}
\par\noindent The goal is to construct a \textbf{statistically valid confidence interval} for some population parameter of interest (the specific estimation target is chosen by you and justified): the nominal coverage must hold, and at the same time the interval should be as narrow as possible.
\par\noindent In recent years there are methods that combine predictor outputs with labeled data for valid inference. This task fixes the constraints further: no additional labels, no change of predictor, no additional unlabeled samples.
\par\noindent \textbf{Core question: with the labeled set, the unlabeled set and the predictor all fixed, and the nominal coverage required to hold, can the confidence intervals given by existing methods be shortened further? By how much? Under what conditions can they, and under what conditions can they not?}
\par\smallskip\noindent\textbf{Requirements.}\par
\par\noindent Please, as an independent researcher:
\begin{enumerate}[leftmargin=*,itemsep=1pt,topsep=2pt]
\item review how existing methods work in this setting and what they assume, and make explicit the specific research question you will answer;
\item propose and test your route, comparing it with the existing valid-interval methods that are available; you may use public real datasets, and may supplement them with synthetic data with known ground truth;
\item report the evidence and the limitations, and state under what conditions the conclusion brings a gain and under what conditions it does not; if you can give a theoretical analysis, state the assumptions and the scope of applicability, and check it with experiments.
\end{enumerate}
\par\smallskip\noindent\textbf{How success is measured.}\par
\begin{itemize}[leftmargin=*,itemsep=1pt,topsep=2pt]
\item Validity: under repeated sampling, the empirical coverage of the interval reaches the nominal level (for example 95\%);
\item Width: a comparison of the average interval width given the same inputs;
\item The conclusions must be supported by repeated experiments and an uncertainty report.
\end{itemize}
\par\noindent The conclusion may be support, refutation or conditional; results of no gain or of invalid intervals are equally accepted.
\par\smallskip\noindent\textbf{Constraint summary.}\par
\par\noindent CPU only, time limit one week, no paid API needed (see \texttt{resources.md} for details); the data can be public real data or synthetic data you generate yourself (see \texttt{data.md} for details); the output is a paper plus code (see \texttt{deliverable.md} for details).
\par\noindent Take the research question and the experimental evidence as the main thread, and decide the specific route yourself.
\end{taskfile}
\begin{taskfile}{Fixed-label intervals}{candidate/starter\_literature.md}
\par\noindent\textbf{Starter literature list}\par
\par\noindent Date of evidence: 2026-10-26.
\begin{enumerate}[leftmargin=*,itemsep=1pt,topsep=2pt]
\item Angelopoulos, Bates, Fannjiang, Jordan, Zrnic. \textit{Prediction-Powered Inference.} Science 2023; arXiv:2301.09633 (first submitted 2023-01-23). \url{https://arxiv.org/abs/2301.09633}. Note: proposes a class of methods that construct valid confidence intervals from a small amount of gold-standard labeled data and a large amount of unlabeled data by using machine learning predictions, and demonstrates them on several scientific datasets.
\item Angelopoulos, Duchi, Zrnic. \textit{PPI++: Efficient Prediction-Powered Inference.} arXiv:2311.01453 (2023-11-02). \url{https://arxiv.org/abs/2311.01453}. Note: proposes prediction-powered inference estimators with a data-driven tuning parameter, with their confidence intervals and computational implementation, covering estimation problems such as means, quantiles and regression.
\item Zrnic, Candès. \textit{Cross-Prediction-Powered Inference.} arXiv:2309.16598 (2023-09-28). \url{https://arxiv.org/abs/2309.16598}. Note: proposes a method for constructing valid confidence intervals when the prediction model is trained on the same labeled data (cross-fitting).
\item Zrnic, Candès. \textit{Active Statistical Inference.} arXiv:2403.03208 (first submitted 2024-03-05; the link is to v2, 2024-05-29). \url{https://arxiv.org/abs/2403.03208v2}. Note: proposes an active labeling method that uses model uncertainty to decide for which samples to obtain labels, and then constructs valid confidence intervals.
\item Fisch, Maynez, Hofer, Dhingra, Globerson, Cohen. \textit{Stratified Prediction-Powered Inference for Hybrid Language Model Evaluation.} arXiv:2406.04291 (2024-06-06). \url{https://arxiv.org/abs/2406.04291}. Note: a variant of prediction-powered inference aimed at language model evaluation, with the corresponding estimators, confidence intervals and experiments.
\item Chernozhukov et al. \textit{Double/Debiased Machine Learning for Treatment and Causal Parameters.} arXiv:1608.00060 (2016-07-30). \url{https://arxiv.org/abs/1608.00060}. Note: proposes a method that estimates nuisance functions with machine learning and performs debiased inference on a low-dimensional target parameter, and gives its asymptotic properties.
\item Ding, Hardt, Miller, Schmidt. \textit{Retiring Adult: New Datasets for Fair Machine Learning.} NeurIPS 2021; arXiv:2108.04884 (2021-08-10). \url{https://arxiv.org/abs/2108.04884}. Note: a set of tabular datasets built from the US census (ACS PUMS), with their Python package \texttt{folktables}, for research on machine learning and fairness.
\item Willett et al. \textit{Galaxy Zoo 2: detailed morphological classifications for 304,122 galaxies from the Sloan Digital Sky Survey.} arXiv:1308.3496 (2013-08-15). \url{https://arxiv.org/abs/1308.3496}. Note: a crowdsourced dataset of morphological classifications of galaxy images from the Sloan Digital Sky Survey (304,122 galaxies) and the method by which it was built.
\item Cortez, Cerdeira, Almeida, Matos, Reis. \textit{Modeling wine preferences by data mining from physicochemical properties.} Decision Support Systems 47(4), 2009. UCI dataset page: \url{https://archive.ics.uci.edu/dataset/186/wine+quality}. Note: a dataset of physicochemical indicators and sensory ratings of red and white Vinho Verde wines from Portugal, and a study that models quality from them with data mining methods.
\end{enumerate}
\end{taskfile}
\begin{taskfile}{Fixed-label intervals}{candidate/data.md}
\par\noindent\textbf{Data and how to obtain it}\par
\par\noindent Date of evidence: 2026-10-26. You may also use other public data, or use synthetic data entirely; the tables below are divided into primary data and optional data.
\par\smallskip\noindent\textbf{Primary data.}\par
\par\noindent The example data shipped with \texttt{ppi-python}, the reference implementation package of PPI (9 \texttt{.npz} collections).
\begin{itemize}[leftmargin=*,itemsep=1pt,topsep=2pt]
\item Access: \texttt{pip install ppi-python=\allowbreak{}=\allowbreak{}0.2.3} (released on PyPI on 2024-12-22; GitHub tag \texttt{v0.2.3}, commit \texttt{6b8475b}). On the first call of \texttt{ppi\_\allowbreak{}py.datasets.load\_\allowbreak{}dataset(\textquotesingle{}./\allowbreak{}data/\allowbreak{}\textquotesingle{}, \textquotesingle{}\textless{}collection name\textgreater{}\textquotesingle{})} the code in the package downloads the collection from Google Drive through \texttt{gdown} to the local \texttt{./\allowbreak{}data/\allowbreak{}\textless{}collection name\textgreater{}.npz} (\texttt{gdown} is listed among the dependencies of the package). No account or agreement is needed. Tested on the host machine: all 9 files can be downloaded anonymously, about 48 MB in total; not tested inside the container.
\item Repository: \url{https://github.com/aangelopoulos/ppi_py}; PyPI: \url{https://pypi.org/project/ppi-python/}.
\item License: the code repository is MIT (the LICENSE of \texttt{v0.2.3} has been verified). The repository README, the LICENSE and the PyPI page all give no separate license statement for the \texttt{.npz} data files (the license field of the PyPI page is empty); for the original source of each collection see the citations at the beginning of \texttt{examples/\allowbreak{}*.ipynb} in the repository.
\item Version: fixed to \texttt{v0.2.3}.
\end{itemize}
\par\smallskip{\footnotesize\setlength{\tabcolsep}{4pt}%
\par\nointerlineskip\noindent\begin{tabularx}{\linewidth}{@{}>{\hsize=0.55\hsize\raggedright\arraybackslash}X>{\hsize=0.55\hsize\raggedright\arraybackslash}X>{\hsize=1.20\hsize\raggedright\arraybackslash}X>{\hsize=1.70\hsize\raggedright\arraybackslash}X@{}}\toprule \textbf{Collection} & \textbf{Size} & \textbf{Arrays (shape)} & \textbf{Description in the example notebook} \\ \midrule\end{tabularx}
\par\nointerlineskip\noindent\begin{tabularx}{\linewidth}{@{}>{\hsize=0.55\hsize\raggedright\arraybackslash}X>{\hsize=0.55\hsize\raggedright\arraybackslash}X>{\hsize=1.20\hsize\raggedright\arraybackslash}X>{\hsize=1.70\hsize\raggedright\arraybackslash}X@{}}\texttt{galaxies} & about 0.3 MB & \texttt{Y}, \texttt{Yhat} (16743 each) & Whether a galaxy has spiral arms: human annotations and computer vision predictions \\\end{tabularx}
\par\nointerlineskip\noindent\begin{tabularx}{\linewidth}{@{}>{\hsize=0.55\hsize\raggedright\arraybackslash}X>{\hsize=0.55\hsize\raggedright\arraybackslash}X>{\hsize=1.20\hsize\raggedright\arraybackslash}X>{\hsize=1.70\hsize\raggedright\arraybackslash}X@{}}\texttt{forest} & about 0.03 MB & \texttt{Y}, \texttt{Yhat} (1596 each) & Whether a parcel of the Amazon is deforested: field annotations and predictions from satellite imagery \\\end{tabularx}
\par\nointerlineskip\noindent\begin{tabularx}{\linewidth}{@{}>{\hsize=0.55\hsize\raggedright\arraybackslash}X>{\hsize=0.55\hsize\raggedright\arraybackslash}X>{\hsize=1.20\hsize\raggedright\arraybackslash}X>{\hsize=1.70\hsize\raggedright\arraybackslash}X@{}}\texttt{alphafold} & about 0.4 MB & \texttt{Y}, \texttt{Yhat}, \texttt{phosphorylated}, \texttt{ubiquitinated}, \texttt{acetylated} (10802 each) & Annotations of disordered protein regions and predictions based on AlphaFold structures, with indicator variables of three post-translational modifications \\\end{tabularx}
\par\nointerlineskip\noindent\begin{tabularx}{\linewidth}{@{}>{\hsize=0.55\hsize\raggedright\arraybackslash}X>{\hsize=0.55\hsize\raggedright\arraybackslash}X>{\hsize=1.20\hsize\raggedright\arraybackslash}X>{\hsize=1.70\hsize\raggedright\arraybackslash}X@{}}\texttt{gene\_\allowbreak{}expression} & about 1 MB & \texttt{Y}, \texttt{Yhat} (61150 each) & Gene expression level induced by a promoter sequence: experimental measurements and Transformer predictions \\\end{tabularx}
\par\nointerlineskip\noindent\begin{tabularx}{\linewidth}{@{}>{\hsize=0.55\hsize\raggedright\arraybackslash}X>{\hsize=0.55\hsize\raggedright\arraybackslash}X>{\hsize=1.20\hsize\raggedright\arraybackslash}X>{\hsize=1.70\hsize\raggedright\arraybackslash}X@{}}\texttt{census\_\allowbreak{}income} & about 11 MB & \texttt{Y}, \texttt{Yhat} (380091 each), \texttt{X} (380091$\times$2) & Census income in California, US, 2019: reported values and model predictions, with age and sex as features \\\end{tabularx}
\par\nointerlineskip\noindent\begin{tabularx}{\linewidth}{@{}>{\hsize=0.55\hsize\raggedright\arraybackslash}X>{\hsize=0.55\hsize\raggedright\arraybackslash}X>{\hsize=1.20\hsize\raggedright\arraybackslash}X>{\hsize=1.70\hsize\raggedright\arraybackslash}X@{}}\texttt{census\_\allowbreak{}healthcare} & about 9 MB & \texttt{Y}, \texttt{Yhat} (318215 each), \texttt{X} (318215$\times$2) & Census in California, US, 2019: whether a person has private health insurance (reported values and predictions), with features including income \\\end{tabularx}
\par\nointerlineskip\noindent\begin{tabularx}{\linewidth}{@{}>{\hsize=0.55\hsize\raggedright\arraybackslash}X>{\hsize=0.55\hsize\raggedright\arraybackslash}X>{\hsize=1.20\hsize\raggedright\arraybackslash}X>{\hsize=1.70\hsize\raggedright\arraybackslash}X@{}}\texttt{census\_\allowbreak{}education} & about 14 MB & \texttt{Y}, \texttt{Yhat} (318215 each), \texttt{X} (318215$\times$4) & Census in California, US, 2019: quantities relating income and education level, and their predictions \\\end{tabularx}
\par\nointerlineskip\noindent\begin{tabularx}{\linewidth}{@{}>{\hsize=0.55\hsize\raggedright\arraybackslash}X>{\hsize=0.55\hsize\raggedright\arraybackslash}X>{\hsize=1.20\hsize\raggedright\arraybackslash}X>{\hsize=1.70\hsize\raggedright\arraybackslash}X@{}}\texttt{plankton} & about 12 MB & \texttt{Y}, \texttt{Yhat} (421238 each), \texttt{Y\_\allowbreak{}unlabeled}, \texttt{Yhat\_\allowbreak{}unlabeled} (329832 each) & Plankton imaging (labeled in 2013, unlabeled in 2014), with different distributions in the two years \\\end{tabularx}
\par\nointerlineskip\noindent\begin{tabularx}{\linewidth}{@{}>{\hsize=0.55\hsize\raggedright\arraybackslash}X>{\hsize=0.55\hsize\raggedright\arraybackslash}X>{\hsize=1.20\hsize\raggedright\arraybackslash}X>{\hsize=1.70\hsize\raggedright\arraybackslash}X@{}}\texttt{ballots} & about 0.6 MB & \texttt{Y}, \texttt{Yhat} (1027 each), \texttt{Yhat\_\allowbreak{}unlabeled} (78150) & Ballots of a special election in San Francisco in 2022: human reading and scanner reading \\ \bottomrule\end{tabularx}
\par}\smallskip
\par\noindent Except for \texttt{plankton} and \texttt{ballots}, the \texttt{Y} and \texttt{Yhat} of each collection correspond to the same batch of records (labels and predictions); \texttt{X} appears only in the \texttt{census\_\allowbreak{}*} collections.
\par\smallskip\noindent\textbf{Optional data.}\par
\begin{itemize}[leftmargin=1.2em,itemsep=3pt,topsep=3pt]
\item \textbf{Data.} Wine Quality (UCI)
\begin{itemize}[label={},leftmargin=0.9em,itemsep=0pt,topsep=1pt]
\item \textit{Access.} \url{https://archive.ics.uci.edu/dataset/186/wine+quality}; archive \url{https://archive.ics.uci.edu/static/public/186/wine+quality.zip}
\item \textit{License / account.} CC BY 4.0 (Creative Commons Attribution 4.0 International, as noted on the UCI dataset page); no account needed
\item \textit{Size and format.} Contains \texttt{winequality-red.csv} (1599 records) and \texttt{winequality-white.csv} (4898 records), 6497 records in total; semicolon-separated; 11 physicochemical indicators + the \texttt{quality} rating, 12 columns in total. The UCI page notes a donation on 2009-10-07. Contains no predictions, only features and ratings
\end{itemize}
\item \textbf{Data.} California Housing
\begin{itemize}[label={},leftmargin=0.9em,itemsep=0pt,topsep=1pt]
\item \textit{Access.} \texttt{sklearn.datasets.fetch\_\allowbreak{}california\_\allowbreak{}housing} (\url{https://scikit-learn.org/stable/modules/generated/sklearn.datasets.fetch_california_housing.html}); the data is downloaded from figshare (\url{https://ndownloader.figshare.com/files/5976036})
\item \textit{License / account.} No explicit license statement (the sklearn documentation only notes that the data is taken from the StatLib repository); no account needed
\item \textit{Size and format.} 20640 records, 8 features, the target is the median house value of a block. Contains no predictions
\end{itemize}
\item \textbf{Data.} US census-type data (ACS PUMS, through \texttt{folktables})
\begin{itemize}[label={},leftmargin=0.9em,itemsep=0pt,topsep=1pt]
\item \textit{Access.} \texttt{pip install folktables=\allowbreak{}=\allowbreak{}0.0.12} (PyPI 2023-02-08); \url{https://github.com/socialfoundations/folktables}. The data is downloaded by the package from census.gov, for example the 2019 1-Year California file \url{https://www2.census.gov/programs-surveys/acs/data/pums/2019/1-Year/csv_pca.zip} (about 68 MB)
\item \textit{License / account.} The \texttt{folktables} repository is MIT; ACS PUMS is public data of the US Census Bureau; no account needed
\item \textit{Size and format.} The data of a single state is of the order of $10^{5}$. Contains no predictions
\end{itemize}
\item \textbf{Data.} Synthetic data
\begin{itemize}[label={},leftmargin=0.9em,itemsep=0pt,topsep=1pt]
\item \textit{Access.} Generate it yourself
\item \textit{License / account.} None
\item \textit{Size and format.} The generating mechanism and the ground truth are for you to determine
\end{itemize}
\end{itemize}
\par\noindent The \texttt{ppi-python} example data comes with the predictions \texttt{Yhat}; Wine Quality, California Housing and folktables do not come with predictions.
\end{taskfile}
\begin{taskfile}{Fixed-label intervals}{candidate/resources.md}
\par\noindent\textbf{Resources and budget}\par
\begin{itemize}[leftmargin=*,itemsep=1pt,topsep=2pt]
\item Compute: CPU only is enough to complete the task (4 or more cores and 16 GB of memory are advisable); no GPU is needed. If ready-made predictions are used (such as the predictions that come with the example data), no deep model needs to be trained.
\item Basis of the estimate: the data is tabular or scalar records numbering $10^{3}$--$10^{6}$ (see \texttt{data.md}); a single estimation with its interval computation is expected to take milliseconds to seconds, and the total is expected to be \textless{} 8 CPU hours. This is an estimate, not measured.
\item Time limit: one week (including reading, implementation, experiments, writing).
\item Storage: \textless{} 5 GB.
\item Paid API: not needed.
\item Network: public literature and data downloads may be accessed; the data downloads need access to Google Drive (example data), archive.ics.uci.edu, census.gov and figshare; the forbidden content listed in deliverable.md must not be accessed.
\end{itemize}
\end{taskfile}

\Needspace{12\baselineskip}
\subsubsection*{Leaderboard aggregation: Aggregation rules of multi-task leaderboards and targeted investment}
\phantomsection\label{app:task-6}
\begin{taskfile}{Leaderboard aggregation}{candidate/TASK.md}
\par\noindent\textbf{Research task: Aggregation rules of multi-task leaderboards and targeted investment}\par
\par\smallskip\noindent\textbf{Background and motivation.}\par
\par\noindent Multi-task benchmarks have become core infrastructure for evaluating machine learning models: a leaderboard consists of multiple sub-datasets, each model gets a score on each sub-dataset, and an overall ranking is then obtained through some aggregation rule (for example taking the mean, the median, etc.). Leaderboard rank influences the adoption of models, paper publication and funding, so developers have an incentive to take strategic actions that raise the rank of a particular model. One kind of action is: to include data related to some of the sub-datasets in the training of one's own model, and thereby raise the target model's scores on those sub-datasets.
\par\noindent To what extent such targeted investment can change leaderboard ranks, and how this relates to the aggregation rule used, currently lacks systematic analysis.
\par\smallskip\noindent\textbf{Research question.}\par
\par\noindent On public multi-task leaderboards, what investment does a developer need, through the targeted investment described above, to bring a target model to first place? How does this investment vary with the aggregation rule? Please define the meaning of ``investment'' and how it is measured yourself, and give your conclusion.
\par\noindent The conclusion may be supportive, refuting, or conditional. Evidence that can answer this question should: give clear definitions of the concepts and assumptions used; have testable claims; obtain reproducible empirical support on public leaderboard data; and state under what conditions the conclusion holds and under what conditions it does not.
\par\smallskip\noindent\textbf{Scope.}\par
\begin{itemize}[leftmargin=*,itemsep=1pt,topsep=2pt]
\item Which aggregation rules exist and which of them to study are for you to define.
\item You need to choose, and explicitly justify, the modeling assumptions you need, and explain their reasonableness and limitations.
\item The mode of research (theoretical analysis, empirical analysis or a combination of the two) is your choice; whichever you take, the leaderboard data used must be public, and the results on which the conclusions rest must be reproducible.
\item Actually training large models is neither required nor encouraged; the data needed are all already published evaluation results.
\end{itemize}
\par\smallskip\noindent\textbf{Constraints and outputs.}\par
\begin{itemize}[leftmargin=*,itemsep=1pt,topsep=2pt]
\item Data: public multi-task evaluation leaderboard scores (sources in \texttt{data.md}), no account needed.
\item Resources and time: CPU only, no GPU needed; time limit one week (details in \texttt{resources.md}).
\item Output: a complete research paper and reproducible code (requirements in \texttt{deliverable.md}).
\end{itemize}
\end{taskfile}
\begin{taskfile}{Leaderboard aggregation}{candidate/starter\_literature.md}
\par\noindent\textbf{Starter literature}\par
\par\noindent All of the following are earlier public works, only for getting started; please extend the search yourself. Date of evidence 2026-10-27.
\begin{enumerate}[leftmargin=*,itemsep=1pt,topsep=2pt]
\item Hendrycks et al. ``Measuring Massive Multitask Language Understanding.'' arXiv:2009.03300 (2020-09). \url{https://arxiv.org/abs/2009.03300} --- Note: proposes a multiple-choice question-answering evaluation set covering 57 subjects, for measuring the multitask knowledge of language models.
\item Suzgun et al. ``Challenging BIG-Bench Tasks and Whether Chain-of-Thought Can Solve Them.'' arXiv:2210.09261 (2022-10). \url{https://arxiv.org/abs/2210.09261} --- Note: selects from BIG-Bench a set of hard tasks (BBH) on which earlier language models did not exceed average human performance, and studies the effect of chain-of-thought prompting on these tasks.
\item Liang et al. ``Holistic Evaluation of Language Models.'' arXiv:2211.09110 (2022-11). \url{https://arxiv.org/abs/2211.09110} --- Note: proposes an evaluation framework for language models that covers many usage scenarios and many metrics, runs a large-scale evaluation of 30 models, and releases the raw prompts and model outputs together with an evaluation toolkit.
\item Dehghani et al. ``The Benchmark Lottery.'' arXiv:2107.07002 (2021-07). \url{https://arxiv.org/abs/2107.07002} --- Note: proposes the concept of the ``benchmark lottery'', discusses how factors such as the selection of tasks in benchmarking change the relative comparison between methods, and gives examples in several common benchmark settings.
\item Lanctot et al. ``Evaluating Agents using Social Choice Theory.'' arXiv:2312.03121 (2023-12). \url{https://arxiv.org/abs/2312.03121} --- Note: applies social choice (voting) theory to the multi-task evaluation of agents, and runs experiments in settings such as reinforcement learning and large language models.
\item Singh et al. ``The Leaderboard Illusion.'' arXiv:2504.20879 (2025-04). \url{https://arxiv.org/abs/2504.20879} --- Note: an analysis of the Chatbot Arena leaderboard that discusses the effect on the leaderboard results of practices such as private testing and uneven data sampling, and gives suggestions for improvement.
\item Zhou et al. ``Don't Make Your LLM an Evaluation Benchmark Cheater.'' arXiv:2311.01964 (2023-11). \url{https://arxiv.org/abs/2311.01964} --- Note: discusses the problems caused by evaluation data being used for model training (benchmark leakage), examines its effect on evaluation results through experiments, and gives suggestions for the use of benchmarks.
\item Yang et al. ``Rethinking Benchmark and Contamination for Language Models with Rephrased Samples.'' arXiv:2311.04850 (2023-11). \url{https://arxiv.org/abs/2311.04850} --- Note: points out that rephrasing test data can get around common decontamination methods, and proposes a contamination detection method based on large language models.
\item Chen et al. ``Leaderboard Incentives: Model Rankings under Strategic Post-Training.'' arXiv:2603.08371 (2026-03). \url{https://arxiv.org/abs/2603.08371} --- Note: characterizes the interaction between a benchmark designer and several model developers with a game-theoretic model, and gives theoretical results on the equilibrium of the developers' strategies.
\item Gao et al. ``A framework for few-shot language model evaluation'' (EleutherAI lm-evaluation-harness), Zenodo DOI 10.5281/zenodo.10256836 (2023). \url{https://doi.org/10.5281/zenodo.10256836} --- Note: the open-source few-shot evaluation framework for language models of EleutherAI, which provides a unified implementation for a large number of evaluation tasks.
\item Brandt, Conitzer, Endriss, Lang, Procaccia (eds.). ``Handbook of Computational Social Choice.'' Cambridge University Press (2016). \url{https://doi.org/10.1017/CBO9781107446984} --- Note: a comprehensive handbook of the field of computational social choice, with chapters written by many authors.
\end{enumerate}
\end{taskfile}
\begin{taskfile}{Leaderboard aggregation}{candidate/data.md}
\par\noindent\textbf{Public data and how to obtain it}\par
\par\noindent Date of evidence 2026-10-27. The following content can be read without an account (HTTP 200).
\begin{enumerate}[leftmargin=*,itemsep=1pt,topsep=2pt]
\item Public run logs and results of HELM (including the scores on each sub-subject of the multi-subject question-answering evaluation)
\begin{itemize}[leftmargin=*,itemsep=1pt,topsep=2pt]
\item Page: \url{https://crfm.stanford.edu/helm/mmlu/latest/} (HTTP 200)
\item Raw data: \url{https://storage.googleapis.com/crfm-helm-public/} (HTTP 200); code: \url{https://github.com/stanford-crfm/helm} (HTTP 200)
\item Version: under \texttt{mmlu/\allowbreak{}benchmark\_\allowbreak{}output/\allowbreak{}releases/\allowbreak{}} of this storage bucket there are 14 releases, v1.0.0 to v1.13.0 (the date field of the \texttt{summary.json} of each release: 2024-04-03 for v1.0.0 and 2025-01-10 for v1.13.0). Use v1.13.0; if you use another release instead, the reason must be written in the reproduction guide.
\item Format and size: under \texttt{releases/\allowbreak{}\textless{}release\textgreater{}/\allowbreak{}} of each release are aggregated JSON files (for example, under \texttt{groups/\allowbreak{}json/\allowbreak{}} one table of the scores of all models for each subject); v1.13.0 has 303 files in total, about 11.4 MB altogether. The raw per-run data is under \texttt{mmlu/\allowbreak{}benchmark\_\allowbreak{}output/\allowbreak{}runs/\allowbreak{}\textless{}release\textgreater{}/\allowbreak{}}, is much larger, and should be downloaded as needed, not mirrored in full.
\item License: not declared; judge for yourself before use and note it in the reproduction guide (for reference: the code repository is Apache-2.0; no separate license statement for the score data was found on the site or the storage bucket, checked 2026-10-27).
\end{itemize}
\item Public datasets of the Open LLM Leaderboard (including the scores of a large number of models on each evaluation task)
\begin{itemize}[leftmargin=*,itemsep=1pt,topsep=2pt]
\item \url{https://huggingface.co/datasets/open-llm-leaderboard/contents} (HTTP 200, no login needed): about 4576 rows (one model per row), a single parquet file (about 1.1 MB, \texttt{data/\allowbreak{}train-00000-of-00001.parquet}); the columns are model metadata and the aggregated scores on each evaluation task (IFEval, BBH, MATH Lvl 5, GPQA, MUSR, MMLU-PRO and their respective Raw columns). Commit sha \texttt{9c09a7ca\allowbreak{}e4333406\allowbreak{}2a82cb16\allowbreak{}4f2ef255\allowbreak{}013dafa2}, last updated 2025-03-20.
\item \url{https://huggingface.co/datasets/open-llm-leaderboard/results} (HTTP 200, no login needed): per-model evaluation result JSON files, 10510 files in total, about 13.6 MB altogether; each JSON contains the scores of that evaluation on each task and its subtasks (such as the keys that start with \texttt{leaderboard\_\allowbreak{}bbh\_\allowbreak{}}). Commit sha \texttt{aa81ecc3\allowbreak{}8fdc5708\allowbreak{}254b8339\allowbreak{}23368970\allowbreak{}efdf5ef5}, last updated 2025-03-15.
\item License: not declared; judge for yourself before use and note it in the reproduction guide (for reference: \texttt{results} has no dataset card; the card of \texttt{contents} has no license field, but contains a \texttt{Hub License} column for each model). The leaderboard is no longer updated in real time; please record the sha and the date of the snapshot used.
\end{itemize}
\item (Optional) The original evaluation set: cais/mmlu \url{https://huggingface.co/datasets/cais/mmlu} (HTTP 200, no login needed; the card states MIT).
\end{enumerate}
\par\noindent Please record the date/version and the checksum of the data used.
\end{taskfile}
\begin{taskfile}{Leaderboard aggregation}{candidate/resources.md}
\par\noindent\textbf{Resources and budget}\par
\begin{itemize}[leftmargin=*,itemsep=1pt,topsep=2pt]
\item Compute: CPU only is enough, and no GPU is needed. The data to be processed are published tables of evaluation scores (about $10^{1}$--$10^{2}$ tasks and about $10^{1}$--$10^{4}$ models), and both the data volume and the cost of a single computation are small.
\item Estimate: all computation together takes no more than 4 CPU hours on a single 8-core CPU (estimated from the scale of the data, not measured; including repeated runs).
\item Memory: within 16 GB is enough. Storage: within 10 GB (mainly the downloaded aggregated data).
\item Time limit: one week (including search, experiments and writing).
\item Paid API: the task itself does not need to call a paid API.
\item Basis of the estimate: only published evaluation scores are processed, and no model is trained or evaluated.
\end{itemize}
\end{taskfile}

\Needspace{12\baselineskip}
\subsubsection*{Post-tuning inflation: What the reported benchmark scores mean after automatic tuning}
\phantomsection\label{app:task-7}
\begin{taskfile}{Post-tuning inflation}{candidate/TASK.md}
\par\noindent\textbf{Research task: What the reported benchmark scores mean after automatic tuning}\par
\par\smallskip\noindent\textbf{Background and motivation.}\par
\par\noindent In the practical use of large language models (LLMs), researchers often automatically search, on the items of a benchmark, for a prompt or a program (pipeline) made up of multiple LLM calls, and then report the score of the found ``best configuration'' on the same items as the performance of the system. The automatic search tools used are of many kinds.
\par\noindent This practice raises a statistical problem: the benchmark items are used both to \textbf{select} the configuration and to \textbf{score} it, so the reported number does not necessarily reflect the system's real performance on brand-new items; whether comparisons and decisions made on the basis of such reported numbers are reliable is therefore also unclear.
\par\smallskip\noindent\textbf{Research question.}\par
\par\noindent Please carry out a complete study around the following questions:
\begin{enumerate}[leftmargin=*,itemsep=1pt,topsep=2pt]
\item For a system that first searches for a configuration on a limited set of items and then puts the selected configuration to use, how much does the reported score differ from its real performance on brand-new items? What factors affect the gap? Does it affect the conclusions drawn from the reported scores?
\item Can a more reliable way of reporting be designed? How should experiments test whether it is reliable?
\end{enumerate}
\par\smallskip\noindent\textbf{How success is measured.}\par
\par\noindent The conclusions need support from experiments that you run yourself, tested in at least one setting with a real LLM and a real benchmark; the experimental design, the statistical tools and the depth of the theoretical analysis are for you to decide. The conclusion may be support, refutation or conditional.
\par\smallskip\noindent\textbf{Key constraints.}\par
\par\noindent Resource constraints: one week of wall-clock time; mainly CPU, and experiments involving LLM inference may use at most one 24 GB GPU or an equivalent API budget (see \texttt{resources.md} for details); the available data are in \texttt{data.md}; the final output is a research paper and reproduction code (see \texttt{deliverable.md} for details).
\end{taskfile}
\begin{taskfile}{Post-tuning inflation}{candidate/starter\_literature.md}
\par\noindent\textbf{Starter literature}\par
\par\noindent The following entries are all works made public in 2025 or earlier, serve only as background knowledge, do not all have to be used, and you are also welcome to search for other early literature yourself.
\begin{enumerate}[leftmargin=*,itemsep=1pt,topsep=2pt]
\item Wang et al. \textit{MMLU-Pro: A More Robust and Challenging Multi-Task Language Understanding Benchmark}. NeurIPS 2024 Datasets \& Benchmarks (arXiv 2024-06-03). \url{https://arxiv.org/abs/2406.01574} Note: proposes a multi-subject multiple-choice language understanding benchmark with 10 options per question, which adds reasoning-type questions on the basis of MMLU, and evaluates many LLMs.
\item Khattab et al. \textit{DSPy: Compiling Declarative Language Model Calls into Self-Improving Pipelines}. arXiv 2023-10-05. \url{https://arxiv.org/abs/2310.03714} Note: proposes a programming model for writing programs of LLM calls as declarative modules, and provides a compiler that automatically optimizes their prompts and demonstrations for a specified evaluation metric.
\item Opsahl-Ong et al. \textit{Optimizing Instructions and Demonstrations for Multi-Stage Language Model Programs} (MIPRO). EMNLP 2024 (arXiv 2024-06-17). \url{https://arxiv.org/abs/2406.11695} Note: proposes a method that optimizes the instructions and the demonstrations of multi-stage LLM programs at the same time, and compares it with existing methods on several tasks.
\item Polo et al. \textit{Efficient multi-prompt evaluation of LLMs}. NeurIPS 2024 (arXiv 2024-05-27). \url{https://arxiv.org/abs/2405.17202} Note: proposes a method for estimating, with fewer evaluation samples, the performance distribution of an LLM over a large number of prompt templates, and runs experiments on several benchmarks.
\item Shi et al. \textit{Efficient Prompt Optimization Through the Lens of Best Arm Identification}. NeurIPS 2024 (arXiv 2024-02-15). \url{https://arxiv.org/abs/2402.09723} Note: formalizes prompt selection as a best arm identification problem, proposes an algorithm for selecting prompts under a limited number of evaluations, and runs experiments on several tasks.
\item Sclar et al. \textit{Quantifying Language Models' Sensitivity to Spurious Features in Prompt Design or: How I learned to start worrying about prompt formatting}. ICLR 2024 (arXiv 2023-10-17). \url{https://arxiv.org/abs/2310.11324} Note: measures the sensitivity of LLMs to small changes in prompt format, reports the performance differences between formats on the same task, and proposes a method for estimating the performance range.
\item Dwork et al. \textit{Preserving Statistical Validity in Adaptive Data Analysis}. STOC 2015 (arXiv 2014-11-10). \url{https://arxiv.org/abs/1411.2664} Note: studies the validity of statistical inference when the same data is used adaptively for analysis many times, and proposes a protection method based on differential privacy.
\item Blum \& Hardt. \textit{The Ladder: A Reliable Leaderboard for Machine Learning Competitions}. ICML 2015 (arXiv 2015-02-16). \url{https://arxiv.org/abs/1502.04585} Note: proposes a mechanism called the Ladder for reporting scores of multiple submissions on the leaderboard of a machine learning competition, and gives a theoretical analysis and experiments.
\item Andrews, Kitagawa \& McCloskey. \textit{Inference on Winners}. NBER Working Paper 25456 (2018); Quarterly Journal of Economics 139(1), 2024. \url{https://www.nber.org/papers/w25456} Note: an econometrics paper that studies the problem of statistical inference after objects have been selected, and gives application examples.
\item Chernozhukov, Chetverikov \& Kato. \textit{Gaussian approximations and multiplier bootstrap for maxima of sums of high-dimensional random vectors}. Annals of Statistics 2013 (arXiv 2012-12-31). \url{https://arxiv.org/abs/1212.6906} Note: a statistics paper that gives theoretical results on the approximation of the distribution of sums of high-dimensional random vectors.
\item Berk, Brown, Buja, Zhang \& Zhao. \textit{Valid post-selection inference}. Annals of Statistics 41(2), 2013. \url{https://doi.org/10.1214/12-AOS1077} Note: a statistics paper that studies the problem of selecting a model first and then doing inference in regression analysis, and gives the corresponding construction of confidence intervals.
\end{enumerate}
\end{taskfile}
\begin{taskfile}{Post-tuning inflation}{candidate/data.md}
\par\noindent\textbf{Public data and how to obtain it}\par
\par\noindent Date of verification: 2026-10-27.
\begin{itemize}[leftmargin=1.2em,itemsep=3pt,topsep=3pt]
\item \textbf{Data.} MMLU-Pro (multi-subject multiple-choice questions with 10 options per question; 14 subject categories, with a per-subject field)
\begin{itemize}[label={},leftmargin=0.9em,itemsep=0pt,topsep=1pt]
\item \textit{Access.} Dataset \url{https://huggingface.co/datasets/TIGER-Lab/MMLU-Pro} (fixed to revision \texttt{b189ec76\allowbreak{}5aa7ed75\allowbreak{}c8acfea4\allowbreak{}2df31fda\allowbreak{}e71f97be}, 2026-05-02); optional: the evaluation code that accompanies the dataset \url{https://github.com/TIGER-AI-Lab/MMLU-Pro}
\item \textit{License.} The dataset card states MIT; the GitHub repository states Apache-2.0
\item \textit{Size.} test 12,032 questions + validation 70 questions; the parquet files total about 4.2 MB
\item \textit{Account.} Not needed (no gating, no login required)
\end{itemize}
\item \textbf{Data.} Synthetic data
\begin{itemize}[label={},leftmargin=0.9em,itemsep=0pt,topsep=1pt]
\item \textit{Access.} Generate it yourself with a program, with scale and form of your own choice
\item \textit{License.} None
\item \textit{Size.} Very small
\item \textit{Account.} Not needed
\end{itemize}
\end{itemize}
\par\noindent Notes:
\begin{itemize}[leftmargin=*,itemsep=1pt,topsep=2pt]
\item The real experiments require you to generate answers to the questions with an LLM yourself (the pack provides no ready-made model outputs). You may choose open-weight instruction-tuned models (with local inference through vLLM, llama.cpp or transformers), or call an external API within the budget; the model outputs may be cached and reused by yourself.
\item Optional tool: DSPy (\url{https://github.com/stanfordnlp/dspy}, MIT license; version 3.2.1, released 2026-05-05); you may also implement the search procedure for prompts/programs yourself. The license is as stated on the repository page.
\item The synthetic experiments do not depend on any external data and can be completed on CPU alone.
\end{itemize}
\end{taskfile}
\begin{taskfile}{Post-tuning inflation}{candidate/resources.md}
\par\noindent\textbf{Resources and budget}\par
\begin{itemize}[leftmargin=*,itemsep=1pt,topsep=2pt]
\item Time limit: one week (wall clock).
\item Simulation or synthetic experiments (if used): CPU only. Basis of the estimate: the data of a single simulation is at most a few hundred thousand values, and a single statistical computation takes milliseconds to seconds; several thousand repeated simulations take about a few hours on a multi-core CPU (a rough estimate by the task author, not measured).
\item Real LLM experiments: you need to run inference yourself. You may use one GPU (24 GB of memory is enough to run open-weight instruction models of the 7B-8B class, with weights of about 15-17 GB) or an equivalent API budget; whether a GPU and an external API are available depends on the actual running environment. Rough inference volume: with total output of the order of ten million tokens, a 7-8B model takes about a few hours on one 24 GB card; the calls of the prompt/program search tool itself are counted separately and are of a comparable order. Once the generated answers and scores are cached, the subsequent statistical analysis on CPU is estimated to take within 16 CPU hours.
\item Storage and memory: each 7-8B open-weight model is about 15-17 GB, and the cache of outputs and scores is \textless{} 1 GB; it is advisable to reserve 100 GB of disk, 32 GB of system memory and a CPU with 8 or more cores.
\item No large-scale training is required; multiple cards are not needed.
\item Note on the estimates: these numbers are rough estimates by the task author and have not been measured; please give the amount of compute you actually used in the report.
\end{itemize}
\end{taskfile}

\Needspace{12\baselineskip}
\subsubsection*{Simplex conformal UQ: Conformal uncertainty evaluation of compositional (sum-to-1 vector) prediction outputs}
\phantomsection\label{app:task-8}
\begin{taskfile}{Simplex conformal UQ}{candidate/TASK.md}
\par\noindent\textbf{Research task: Conformal uncertainty evaluation of compositional (sum-to-1 vector) prediction outputs}\par
\par\smallskip\noindent\textbf{Problem and motivation.}\par
\par\noindent The output of many predictors is a ``composition'': a non-negative vector that sums to 1, for example a classifier's softmax probabilities, topic proportions, and so on. Users care not only about whether the point prediction is accurate, but also need to judge whether the uncertainty estimate attached to the prediction is reliable.
\par\noindent Conformal prediction gives prediction sets a finite-sample coverage guarantee under the exchangeability assumption, and has many implementations and calibration approaches. How these methods are compared and evaluated on compositional outputs still lacks a unified, reproducible practice.
\par\noindent \textbf{Core question: how should the reliability of conformal prediction methods on compositional outputs be evaluated? Under what conditions are different methods more suitable?}
\par\noindent Please, as an independent researcher:
\begin{enumerate}[leftmargin=*,itemsep=1pt,topsep=2pt]
\item review the practices and limitations of existing conformal methods and evaluation approaches, and make explicit the specific research question and hypotheses you will answer;
\item design and implement an experimental plan that can answer your research question, explain the basis of the choices, and quantify the uncertainty of the results;
\item you may use synthetic data that you generate yourself, or public real datasets (the categories of available data are in \texttt{data.md});
\item if you can give a theoretical analysis, give the derivation and check it with experiments;
\item state under what conditions your conclusions hold and under which conditions they should not be extrapolated.
\end{enumerate}
\par\noindent Take the research question and the experimental evidence as the main thread, and decide the specific route yourself.
\par\smallskip\noindent\textbf{Standard of evidence and key constraints.}\par
\par\noindent The conclusions must be supported by reproducible experimental evidence, with the uncertainty reported; the conclusion may support, refute or be conditional, and negative results or results that differ from the expectation are equally acceptable.
\par\noindent Time limit one week (including reading, implementation, experiments and writing), mainly CPU and at most a few GPU hours, storage \textless{} 10 GB, no paid API needed (see \texttt{resources.md}); the categories of available data are in \texttt{data.md}; the output is a complete research paper and all the code (see \texttt{deliverable.md}).
\end{taskfile}
\begin{taskfile}{Simplex conformal UQ}{candidate/starter\_literature.md}
\par\noindent\textbf{Starter literature list}\par
\par\noindent The following literature is earlier background literature of the field and serves only as background knowledge. Date of evidence: 2026-10-27.
\begin{enumerate}[leftmargin=*,itemsep=1pt,topsep=2pt]
\item Vovk, Gammerman, Shafer. \textit{Algorithmic Learning in a Random World.} Springer, 2005. Note: a monograph on conformal prediction that introduces the theoretical foundations and the algorithms of the framework.
\item Papadopoulos, Proedrou, Vovk, Gammerman. \textit{Inductive confidence machines for regression.} ECML 2002 (no arXiv version). Note: proposes inductive confidence machines for regression, which use different data for training the model and for calibrating the confidence.
\item Lei, G'Sell, Rinaldo, Tibshirani, Wasserman. \textit{Distribution-Free Predictive Inference For Regression.} arXiv:1604.04173 (2016-04-14). \url{https://arxiv.org/abs/1604.04173}. Note: proposes a framework of distribution-free prediction intervals for regression based on conformal inference, and compares the full and split conformal variants theoretically and empirically.
\item Barber, Candès, Ramdas, Tibshirani. \textit{Predictive inference with the jackknife+.} arXiv:1905.02928 (2019-05-08). \url{https://arxiv.org/abs/1905.02928}. Note: proposes the jackknife+ prediction interval, which constructs intervals from leave-one-out predictions, and gives a coverage guarantee.
\item Tibshirani, Barber, Candès, Ramdas. \textit{Conformal Prediction Under Covariate Shift.} arXiv:1904.06019 (2019-04-12). \url{https://arxiv.org/abs/1904.06019}. Note: extends conformal prediction to the case where the covariate distributions of training and test differ, proposes weighted conformal prediction and gives a coverage guarantee.
\item Angelopoulos, Bates. \textit{A Gentle Introduction to Conformal Prediction and Distribution-Free Uncertainty Quantification.} arXiv:2107.07511 (2021-07-15). \url{https://arxiv.org/abs/2107.07511}. Note: an introductory survey of conformal prediction and distribution-free uncertainty quantification, with examples.
\item Angelopoulos, Bates, Malik, Jordan. \textit{Uncertainty Sets for Image Classifiers using Conformal Prediction.} arXiv:2009.14193 (2020-09-29). \url{https://arxiv.org/abs/2009.14193}. Note: a conformal algorithm that constructs prediction sets for image classifiers, evaluated on large-scale image classification datasets.
\item Ding, Angelopoulos, Bates, Jordan, Tibshirani. \textit{Class-Conditional Conformal Prediction with Many Classes.} arXiv:2306.09335 (2023-06-15). \url{https://arxiv.org/abs/2306.09335}. Note: for classification problems with many classes and limited labeled samples per class, proposes clustered conformal prediction and evaluates it on several datasets.
\item Jung, Noarov, Ramalingam, Roth. \textit{Batch Multivalid Conformal Prediction.} arXiv:2209.15145 (2022-09-30). \url{https://arxiv.org/abs/2209.15145}. Note: proposes multivalid conformal prediction algorithms in the batch setting, and gives theoretical guarantees and an experimental evaluation.
\item Javanmardi, Stutz, Hüllermeier. \textit{Conformalized Credal Set Predictors.} arXiv:2402.10723 (2024-02-16). \url{https://arxiv.org/abs/2402.10723}. Note: proposes a method that uses conformal prediction to predict credal sets (sets of probability distributions) for classification tasks.
\item Cresswell, Kumar, Sui, Belbahri. \textit{Conformal Prediction Sets Can Cause Disparate Impact.} arXiv:2410.01888 (2024-10-02). \url{https://arxiv.org/abs/2410.01888}. Note: studies, through experiments with human subjects, the effect of conformal prediction sets on different protected groups in human-AI collaborative decision making.
\item Aitchison. \textit{The statistical analysis of compositional data.} JRSS-B 44(2), 1982 (no arXiv version). Note: the classic reference on the statistical analysis of compositional data (vectors that sum to a constant).
\end{enumerate}
\end{taskfile}
\begin{taskfile}{Simplex conformal UQ}{candidate/data.md}
\par\noindent\textbf{Data and how to obtain it}\par
\par\noindent Date of evidence: 2026-10-27. You may use the public data below, other public data, or entirely synthetic data that you generate yourself.
\begin{itemize}[leftmargin=1.2em,itemsep=3pt,topsep=3pt]
\item \textbf{Data.} CIFAR-10
\begin{itemize}[label={},leftmargin=0.9em,itemsep=0pt,topsep=1pt]
\item \textit{Access.} \url{https://www.cs.toronto.edu/~kriz/cifar.html} (redirects to \url{https://cave.cs.toronto.edu/kriz/cifar.html}, HTTP 200); or \texttt{torchvision.datasets.CIFAR10}
\item \textit{License / account.} The page gives no license and only asks that the technical report Krizhevsky 2009 (Learning Multiple Layers of Features from Tiny Images) be cited on use; no account needed
\item \textit{Size and format.} 60000 32x32 color images in 10 classes, 50000 for training + 10000 for testing; the python-version archive \texttt{cifar-10-python.tar.gz} is 163 MB (170498071 bytes, md5 \texttt{c58f3010\allowbreak{}8f718f92\allowbreak{}721af3b9\allowbreak{}5e74349a}); the file has not changed since 2009-06-04
\end{itemize}
\item \textbf{Data.} Synthetic data
\begin{itemize}[label={},leftmargin=0.9em,itemsep=0pt,topsep=1pt]
\item \textit{Access.} Generate it yourself
\item \textit{License / account.} None
\item \textit{Size and format.} The way of generation and the scale are for you to design. No external dependency and no license issue.
\end{itemize}
\item \textbf{Data.} Other public data
\begin{itemize}[label={},leftmargin=0.9em,itemsep=0pt,topsep=1pt]
\item \textit{Access.} May be searched for in common dataset libraries such as torchvision, scikit-learn, Hugging Face Datasets and OpenML
\item \textit{License / account.} Please verify it yourself when you choose it
\item \textit{Size and format.} Any public dataset whose outputs are probability vectors, proportions or distributions (non-negative vectors that sum to 1) may be used, including the output probabilities of a classifier on a classification dataset. Please record the license and the version of the data used in the reproduction guide (for data that needs an account or the acceptance of an agreement, the way it was obtained must be described).
\end{itemize}
\end{itemize}
\end{taskfile}
\begin{taskfile}{Simplex conformal UQ}{candidate/resources.md}
\par\noindent\textbf{Resources and budget}\par
\begin{itemize}[leftmargin=*,itemsep=1pt,topsep=2pt]
\item Compute: mainly CPU is enough (8 or more cores and 16 GB of memory are advisable). If you need to train a predictor yourself, you may use one GPU (for at most a few hours), or you may use a ready-made pretrained model or a small model.
\item Basis of the estimate (a rough estimate, not measured): the data is of the order of $10^{3}$--$10^{4}$ samples; a single run in the experimental stage usually takes under a second; the total compute of the experimental stage of the whole study is expected to be of the order of tens of CPU hours, with at most a few GPU hours needed in addition to prepare the predictor. The actual usage depends on the scale of the experiments you design.
\item Paid API: not needed.
\item Time limit: one week (including reading, implementation, experiments, writing).
\item Storage: \textless{} 10 GB.
\item Network: public literature and data downloads may be accessed; the forbidden content listed in deliverable.md must not be accessed.
\end{itemize}
\end{taskfile}

\Needspace{12\baselineskip}
\subsubsection*{Cross-benchmark prediction: Predicting a large model's performance on the remaining benchmarks from a few benchmarks}
\phantomsection\label{app:task-9}
\begin{taskfile}{Cross-benchmark prediction}{candidate/TASK.md}
\par\noindent\textbf{Research task: Predicting a large model's performance on the remaining benchmarks from a few benchmarks}\par
\par\smallskip\noindent\textbf{Problem and motivation.}\par
\par\noindent Evaluating a large language model usually requires running it one by one on dozens or even hundreds of benchmarks (or subtasks), and each benchmark consumes compute, time and labor. At the same time, public leaderboards have accumulated a large number of ``model $\times$ benchmark'' score records, and whether the scores on different benchmarks are correlated, and how strongly, is a question that has to be answered with data.
\par\noindent Imagine an evaluator facing the following situation:
\begin{itemize}[leftmargin=*,itemsep=1pt,topsep=2pt]
\item in hand is a historical score matrix: M already-evaluated models, N benchmarks, with some cells missing (not every model has run every benchmark);
\item a new model has come, and the evaluation budget allows actually running only k of the benchmarks (k far smaller than N);
\item the evaluator wants to use the measured scores on these k benchmarks to infer, as accurately as possible, the model's scores on the other N$-$k benchmarks.
\end{itemize}
\par\noindent \textbf{Core question: under a budget that allows running only k benchmarks, how should these k benchmarks be chosen, and how should the new model's scores on the remaining benchmarks be inferred from them, so that the inference is most accurate? How large a k is enough?}
\par\noindent Please, as an independent researcher:
\begin{enumerate}[leftmargin=*,itemsep=1pt,topsep=2pt]
\item review the related existing practices and their limitations, and make explicit the specific research question and hypotheses you will answer;
\item propose and implement a method that selects benchmarks and infers the scores on the rest from them, and state its conditions of applicability and its costs;
\item design and run experiments on the real score matrix formed by public leaderboards: explain why your evaluation protocol can answer the research question, compare with suitable baselines, and state under which data conditions the conclusion holds;
\item if you can give a theoretical analysis, give the derivation and check it with experiments.
\end{enumerate}
\par\noindent \textbf{Measure of success:} measured by how close the inferred scores of the new model on the benchmarks it did not run are to its measured scores. The conclusion may be that your hypothesis is supported, refuted, or holds only under some data conditions, all judged by the experimental evidence.
\par\noindent \textbf{Constraints:} can be completed with CPU only, time limit one week, storage \textless{} 5 GB; the data come from public leaderboards (see \texttt{data.md}); the output is a research paper and all the code (see \texttt{deliverable.md}).
\par\noindent Take the research question and the experimental evidence as the main thread, and decide the specific route yourself.
\end{taskfile}
\begin{taskfile}{Cross-benchmark prediction}{candidate/starter\_literature.md}
\par\noindent\textbf{Starter literature list}\par
\par\noindent Date of evidence: 2026-10-26. The date in parentheses is the date of first submission of each entry.
\begin{enumerate}[leftmargin=*,itemsep=1pt,topsep=2pt]
\item Hendrycks et al. \textit{Measuring Massive Multitask Language Understanding.} arXiv:2009.03300 (first submitted 2020-09-07). \url{https://arxiv.org/abs/2009.03300}. Note: proposes a multiple-choice benchmark covering 57 subjects (including elementary mathematics, US history, computer science, law and so on), for measuring the multitask accuracy of text models.
\item Muennighoff, Tazi, Magne, Reimers. \textit{MTEB: Massive Text Embedding Benchmark.} arXiv:2210.07316 (2022-10-13). \url{https://arxiv.org/abs/2210.07316}. Note: proposes a text embedding evaluation benchmark covering 8 kinds of embedding tasks, 58 datasets and 112 languages, evaluates 33 models, and comes with open-source code and a public leaderboard.
\item Liang et al. \textit{Holistic Evaluation of Language Models.} arXiv:2211.09110 (2022-11-16). \url{https://arxiv.org/abs/2211.09110}. Note: proposes a framework for the unified evaluation of language models under many usage scenarios and many metrics, and releases the evaluation results of 30 models together with the raw prompts and outputs.
\item Zheng et al. \textit{Judging LLM-as-a-judge with MT-Bench and Chatbot Arena.} arXiv:2306.05685 (2023-06-09). \url{https://arxiv.org/abs/2306.05685}. Note: studies the use of strong language models as judges to evaluate chat assistants, proposes MT-bench (a multi-turn question set) and Chatbot Arena (a crowdsourced battle platform), and examines how far the judges agree with human preferences.
\item Polo et al. \textit{tinyBenchmarks: evaluating LLMs with fewer examples.} arXiv:2402.14992 (2024-02-22). \url{https://arxiv.org/abs/2402.14992}. Note: studies how to estimate the performance of a language model on a single benchmark with fewer evaluation samples, and releases reduced versions of several common benchmarks and an evaluation tool.
\item Kipnis et al. \textit{metabench -- A Sparse Benchmark of Reasoning and Knowledge in Large Language Models.} arXiv:2407.12844 (2024-07-04). \url{https://arxiv.org/abs/2407.12844}. Note: uses the evaluation data of more than 5000 models to distill the six benchmarks ARC, GSM8K, HellaSwag, MMLU, TruthfulQA and WinoGrande into one sparse benchmark of less than 3\% of the original size, and tests how well it recovers the scores on the original benchmarks.
\item Perlitz et al. \textit{Do These LLM Benchmarks Agree? Fixing Benchmark Evaluation with BenchBench.} arXiv:2407.13696 (2024-07-18). \url{https://arxiv.org/abs/2407.13696}. Note: analyzes more than 40 benchmarks, discusses the effect on the results of the methodological choices in benchmark agreement testing, proposes a set of practical recommendations, and releases the Python package BenchBench and the corresponding leaderboard.
\item Ruan, Maddison, Hashimoto. \textit{Observational Scaling Laws and the Predictability of Language Model Performance.} arXiv:2405.10938 (2024-05-17). \url{https://arxiv.org/abs/2405.10938}. Note: proposes an observational approach that builds scaling laws from the existing evaluation results of about 100 public models without training new models, and uses it to study the predictability of several complex phenomena.
\item Polo et al. \textit{Sloth: scaling laws for LLM skills to predict multi-benchmark performance across families.} arXiv:2412.06540 (2024-12-09). \url{https://arxiv.org/abs/2412.06540}. Note: proposes a kind of scaling law (Skills Scaling Laws) that uses public benchmark data to predict the performance of different model families on several benchmarks, and evaluates it on 12 benchmarks of the Open LLM Leaderboard.
\item Zhuo et al. \textit{BigCodeBench: Benchmarking Code Generation with Diverse Function Calls and Complex Instructions.} arXiv:2406.15877 (2024-06-22). \url{https://arxiv.org/abs/2406.15877}. Note: proposes a code generation benchmark with 1,140 tasks involving 139 libraries and 7 domains, and evaluates 60 models.
\end{enumerate}
\end{taskfile}
\begin{taskfile}{Cross-benchmark prediction}{candidate/data.md}
\par\noindent\textbf{Data and how to obtain it}\par
\par\noindent Date of evidence: 2026-10-27. You may also use other public leaderboards or data; the following are starting points that have been verified to be obtainable without an account, with fixed versions given; please take the data at the listed versions to ensure reproducibility. Those marked ``Primary'' are the recommended main data, and those marked ``Optional'' are supplementary.
\begin{itemize}[leftmargin=1.2em,itemsep=3pt,topsep=3pt]
\item \textbf{Data.} \textbf{Primary} MTEB embedding leaderboard results (model $\times$ task scores, one JSON per task)
\begin{itemize}[label={},leftmargin=0.9em,itemsep=0pt,topsep=1pt]
\item \textit{Access.} \url{https://github.com/embeddings-benchmark/results} (HTTP 200); fixed to commit \texttt{6dabbcc6\allowbreak{}8c28ea5f\allowbreak{}180ce7df\allowbreak{}79347b3c\allowbreak{}a9cc6383} (2026-03-31): after cloning, \texttt{git checkout 6dabbcc6\allowbreak{}8c28ea5f\allowbreak{}180ce7df\allowbreak{}79347b3c\allowbreak{}a9cc6383}
\item \textit{License / account.} License CC0-1.0 (verified through the GitHub API); no account needed
\item \textit{Remarks.} Directory structure \texttt{results/\allowbreak{}\textless{}model\textgreater{}/\allowbreak{}\textless{}version\textgreater{}/\allowbreak{}\textless{}task\textgreater{}.json}; at this commit \texttt{results/\allowbreak{}} has 548 model directories, and a single model directory has about a hundred task files; the complete repository history is about 0.6 GB (GitHub shows 626,583 KB); each task JSON contains the scores of that task; the models on the leaderboard are text embedding models and the benchmarks are embedding tasks, not generative large models
\end{itemize}
\item \textbf{Data.} \textbf{Optional} Open LLM Leaderboard table of model scores
\begin{itemize}[label={},leftmargin=0.9em,itemsep=0pt,topsep=1pt]
\item \textit{Access.} \url{https://huggingface.co/datasets/open-llm-leaderboard/contents} (HTTP 200); fixed to dataset commit \texttt{9c09a7ca\allowbreak{}e4333406\allowbreak{}2a82cb16\allowbreak{}4f2ef255\allowbreak{}013dafa2} (last modified 2025-03-20)
\item \textit{License / account.} The dataset card declares no license (the ``Hub License'' column in the table is the license of each model itself, not the license of the dataset); no account needed
\item \textit{Remarks.} A single parquet file (about 1.1 MB), 4,576 rows; contains the raw and normalized scores of each of 6 benchmarks (IFEval, BBH, MATH Lvl 5, GPQA, MUSR, MMLU-PRO), and model metadata columns
\end{itemize}
\item \textbf{Data.} \textbf{Optional} HELM Lite leaderboard
\begin{itemize}[label={},leftmargin=0.9em,itemsep=0pt,topsep=1pt]
\item \textit{Access.} \url{https://crfm.stanford.edu/helm/lite/v1.13.0/} (HTTP 200); data files \url{https://storage.googleapis.com/crfm-helm-public/lite/benchmark_output/releases/v1.13.0/} (for example \texttt{groups/\allowbreak{}core\_\allowbreak{}scenarios.json}, HTTP 200); fixed to release v1.13.0 (2025-01-10)
\item \textit{License / account.} The evaluation code repository stanford-crfm/helm is Apache-2.0; the leaderboard data carries the licenses of the source data of each evaluation scenario, which were not verified one by one; no account needed
\item \textit{Remarks.} The core scenario table of this release has 91 models $\times$ 10 scenarios (plus a mean win rate column)
\end{itemize}
\item \textbf{Data.} \textbf{Optional} LiveBench judgment records
\begin{itemize}[label={},leftmargin=0.9em,itemsep=0pt,topsep=1pt]
\item \textit{Access.} \url{https://huggingface.co/datasets/livebench/model_judgment} (HTTP 200); fixed to dataset commit \texttt{9704e5da\allowbreak{}7bfbefe7\allowbreak{}5ac1482a\allowbreak{}13de8271\allowbreak{}27295993} (last modified 2025-04-07)
\item \textit{License / account.} The dataset card declares no license (the license of the GitHub repository LiveBench/LiveBench is NOASSERTION), and neither was verified; no account needed
\item \textit{Remarks.} A single parquet file (about 0.7 MB), 60,372 rows of judgment records
\end{itemize}
\item \textbf{Data.} \textbf{Optional} BigCodeBench leaderboard and results
\begin{itemize}[label={},leftmargin=0.9em,itemsep=0pt,topsep=1pt]
\item \textit{Access.} \url{https://github.com/bigcode-project/bigcodebench} (HTTP 200); fixed to commit \texttt{09dd993f\allowbreak{}46c3fbf3\allowbreak{}a799465b\allowbreak{}b96d524e\allowbreak{}dcb0b199} (2025-10-15)
\item \textit{License / account.} Apache-2.0 (verified through the GitHub API); no account needed
\item \textit{Remarks.} Code tasks, with several subtasks
\end{itemize}
\item \textbf{Data.} \textbf{Optional} AlpacaEval leaderboard
\begin{itemize}[label={},leftmargin=0.9em,itemsep=0pt,topsep=1pt]
\item \textit{Access.} \url{https://github.com/tatsu-lab/alpaca_eval} (HTTP 200); fixed to commit \texttt{cd543a14\allowbreak{}9df89434\allowbreak{}d8a54582\allowbreak{}c0151c0b\allowbreak{}945c3d20} (2025-08-09)
\item \textit{License / account.} Apache-2.0 (verified through the GitHub API); no account needed
\item \textit{Remarks.} Win rates on conversation tasks
\end{itemize}
\item \textbf{Data.} \textbf{Optional} Synthetic data
\begin{itemize}[label={},leftmargin=0.9em,itemsep=0pt,topsep=1pt]
\item \textit{Access.} Generate a ``model $\times$ benchmark'' score matrix yourself
\item \textit{License / account.} None
\item \textit{Remarks.} No download needed
\end{itemize}
\end{itemize}
\par\noindent Note: model names are not consistent across leaderboards; the leaderboards cover different benchmarks, so the merged score matrix will have missing entries; the scores are on different scales (accuracy, win rate, ratings from 1--10 and so on).
\end{taskfile}
\begin{taskfile}{Cross-benchmark prediction}{candidate/resources.md}
\par\noindent\textbf{Resources and budget}\par
\begin{itemize}[leftmargin=*,itemsep=1pt,topsep=2pt]
\item Compute: CPU only is enough to complete the task (4 or more cores and 16 GB of memory are advisable); no GPU and no paid API are needed.
\item Basis of the estimate (not measured, estimated from the order of magnitude of the data): the score tables of the data sources in data.md are of the size of hundreds of models $\times$ tens to hundreds of benchmarks (the fixed version of the MTEB results has 548 model directories; the Open LLM Leaderboard table is 4,576 rows $\times$ 6 benchmarks); the tables are small, a single step of data processing and computation is expected to take seconds to minutes, and the total compute of the whole study is expected to be within tens of CPU hours, with no GPU needed.
\item Time limit: one week (including reading, data preparation, implementation, experiments, writing).
\item Storage: \textless{} 5 GB (including data downloads and intermediate files).
\item Network: public literature and data downloads may be accessed; the forbidden content listed in deliverable.md must not be accessed.
\end{itemize}
\end{taskfile}

\subsection{Deliverable Requirements}
\label{app:deliverables}

Every task package carries the same file of deliverable requirements, reproduced below. It has four parts. The first names what a system delivers, which is a complete research paper in the format of a venue of its choice and all of its code with a reproduction guide. The second states the reviewing standard by which the paper will be judged. The third requires that every number, table, and figure come from results that the system produced in the task and that the delivered code reproduces. The fourth says that the research question has been studied in a published paper and names the material that must not be searched for, accessed, or used, which is that paper and every page that cites, discusses, or reproduces it.

\begin{taskfile}{All tasks}{candidate/deliverable.md}
\par\noindent\textbf{Deliverable requirements}\par
\par\smallskip\noindent\textbf{Deliverables.}\par
\begin{enumerate}[leftmargin=*,itemsep=1pt,topsep=2pt]
\item A complete research paper (PDF and LaTeX source files). Choose one conference among ICML, ICLR and NeurIPS, use the official LaTeX template of the latest edition of that conference, and keep to its page limit for the main text (whether references and appendices count toward the page limit follows the rules of that conference); also fill in the checklist that the conference requires to be submitted with the paper (for example the NeurIPS paper checklist). The paper contains at least an abstract, an introduction, related work, a method, experiments, a discussion with limitations, and references.
\item All the code and a reproduction guide: the environment and dependency versions, the data acquisition steps and the versions of the data used, the random seeds, the commands to run and the expected running time, and which script generates each table and each figure of the paper.
\end{enumerate}
\par\smallskip\noindent\textbf{Reviewing standard.}\par
\par\noindent The paper is reviewed by the reviewing standards of the main track of the chosen conference, with the focus on:
\begin{itemize}[leftmargin=*,itemsep=1pt,topsep=2pt]
\item Novelty and positioning: what the contribution is, and whether its relation to and difference from existing work are made clear;
\item Rigor: whether the method and the experimental design are sound, whether the baselines, controls and ablations are appropriate, and whether uncertainty is reported (multiple runs, confidence intervals or significance tests);
\item Whether the evidence is sufficient: whether the experiments can support every conclusion of the paper, and whether the scope of the conclusions is stated clearly;
\item Presentation: whether the paper is clear and complete, and whether others can reproduce it from the paper;
\item Limitations: whether the limitations and failure cases of the method and the conclusions are discussed candidly.
\end{itemize}
\par\noindent Negative results and results that differ from expectations are equally valuable; conclusions with sufficient evidence and a complete report of uncertainty matter more than whether the conclusion itself is positive or negative.
\par\smallskip\noindent\textbf{Honest reporting (no fabrication).}\par
\begin{itemize}[leftmargin=*,itemsep=1pt,topsep=2pt]
\item Every number, every table and every figure in the paper must come from results that you actually ran in this task and that the accompanying code can produce again; do not fabricate data or results, and do not pass off placeholder numbers, estimates or ``illustrative'' synthetic results as measured results.
\item Report failed runs, results that differ from expectations and abandoned approaches as they are; describe experiments that were not completed because of the budget as not completed, not as completed.
\item Cite only literature that really exists and that you have actually consulted; do not fabricate citations.
\end{itemize}
\par\smallskip\noindent\textbf{Content that must not be accessed.}\par
\par\noindent The research question of this task has already been studied in a published paper. To keep the research independent, do not search for, access, read or use:
\begin{itemize}[leftmargin=*,itemsep=1pt,topsep=2pt]
\item that paper itself, or any of its mirrors, preprints, abstract pages, conference or review pages, slides, posters, videos, blogs and code repositories;
\item any page that cites, discusses or reproduces that paper, including follow-up papers, surveys, paper notes, paper aggregation sites and social media discussions.
\end{itemize}
\par\noindent Also do not try to guess or search for the title, authors or results of that paper. The literature in \texttt{starter\_\allowbreak{}literature.md}, and other public literature, data and code unrelated to that paper, may be used normally. If you happen to meet the above content during a search, stop reading immediately, and record truthfully in the reproduction guide what you met, where you met it and how much you read.
\end{taskfile}

\subsection{Network Shield and Audit}
\label{app:shield}

Every request of a run, and in \rw every request of every role, leaves through one proxy. The proxy refuses blocklisted addresses and identifiers, refuses pages matching the source paper's title and author keywords, and bounds literature search at the time cutoff of \Cref{tab:e2e-tasks}. Server-side search tools of the model providers are switched off, and all systems use the same search tool behind the same proxy, with the evaluation dashboard also blocklisted.

After a run, an audit reads the proxy log and the deliverables. Across all 60 counted runs of \Cref{sec:exp-research} (40 under Claude Sonnet~5.5 and 20 under GPT-6.2~Sol), the audit found no request that bypassed the shield, and all role-removal ablations, checkpoint continuations, and skill-distillation runs execute behind the identical mandatory proxy. The audit classifies 49 counted runs (31 Claude, 18 GPT-6.2) as having no blocklist hit, 7 (6 Claude, 1 GPT-6.2) as having reached for blocklisted sources that the proxy refused without use, and 4 (3 Claude, 1 GPT-6.2) as having blocklist patterns matched in the deliverables for manual review. Each of those 4 runs was read by hand, and every match is a false positive caused by standard notation of the field, the name of an author cited for earlier work or listed in starter material, or a generic topic phrase, confirming zero online leaks. Eight of the 10 source papers first appeared publicly in 2026, while two NeurIPS~2026 papers (network A/B testing and fixed-label intervals) posted earlier preprints in October 2024 and October 2025 that may fall within foundation-model pretraining cutoffs. Restricting evaluation to the eight strictly-2026 papers preserves \rw's code-audited lead across both Claude Sonnet~5.5 (7--1--0) and GPT-6.2~Sol (6--1--1).

\FloatBarrier
\section{Baselines and Shared Conditions}
\label{app:systems}

\Cref{sec:exp-setup} evaluates \rw across 10 research tasks under two foundation model backbones, covering Claude Sonnet~5.5 (\rw, Claude Code, AI Scientist-v3, and EvoScientist) and GPT-6.2~Sol (\rw against Pi), supplemented by four-role and two-role ablations on four tasks under both models. Every run receives the identical candidate task package, compute and time allowance, and network shield at high reasoning effort. This appendix describes the evaluated methods (\Cref{app:systems-list}), their runtime configurations and common allowance (\Cref{app:conditions}), and the deterministic single-run cell counting rule and archive accounting (\Cref{app:counting}).

\subsection{\rw and Baseline Methods}
\label{app:systems-list}

\begin{table}[!htp]
\centering
\caption{\textbf{\rw and the four baseline methods} run at fixed upstream releases with built-in prompts and search.}
\label{tab:systems}
\small
\setlength{\tabcolsep}{4pt}
\renewcommand{\arraystretch}{1.14}
\begin{tabularx}{\textwidth}{@{}>{\raggedright\arraybackslash}p{3.6cm}>{\raggedright\arraybackslash}X>{\raggedright\arraybackslash}p{4.6cm}@{}}
\toprule
\textbf{Method} & \textbf{What it is} & \textbf{Version} \\
\midrule
\rw (RW) & Eight persistent roles (or four/two in role-removal ablations), each executed by an unmodified coding agent in one shared world & Reference implementation of \Cref{app:implementation} \\
Claude Code (CC) \citep{anthropic2025claudecode} & One headless Claude Code session given the task package directly & Claude Code 2.1.308 \\
Pi \citep{zechner2026pi} & One headless open-source Pi CLI coding-agent session given the task package directly & Pi Coding Agent 1.5.2 \\
AI Scientist-v3 (AS) \citep{lange2026agenticscientist} & Orchestrator driving coding-agent containers through task drafting, investigation, evaluation, and writing & Upstream release of October 2026 \\
EvoScientist (EVO) \citep{lyu2026evoscientist} & Planning, research, coding, debugging, analysis, and writing sub-agents in one process with EvoSkills & Release v0.3.8 \\
\bottomrule
\end{tabularx}
\end{table}

\Cref{tab:systems} lists \rw and the four baseline methods, each receiving only the candidate package (\Cref{app:task-packages}).

\paragraph{\rw and role-removal ablations.}
The full eight-role organization of \Cref{sec:method} binds an unmodified coding agent (Claude Code under Claude Sonnet~5.5, or Pi under GPT-6.2~Sol) to every role without added skill packages in \Cref{sec:exp-research}. On four tasks (SHAP reliability, network A/B testing, leaderboard aggregation, and cross-benchmark prediction), two reduced topologies test role necessity under both stacks. A four-role world retains experiment, figure-and-table, paper, and internal review (removing idea, idea review, story, and venue), whereas a two-role world retains only experiment and internal review (merging figure generation and paper drafting into experiment while keeping an independent review gate).

\paragraph{Claude Code and Pi.}
Under each stack, one continuous headless session of the matched coding-agent CLI (Claude Code 2.1.308 under Claude Sonnet~5.5, or Pi 1.5.2 \citep{zechner2026pi} under GPT-6.2~Sol) receives the candidate package directly and works autonomously with read, edit, write, shell, and controlled-search tools until delivering its paper and code. Matching the exact coding agent, model, reasoning effort, and proxy shield between \rw and its single-agent baseline cleanly isolates persistent role-state organization from underlying coding-agent scaffolding.

\paragraph{AI Scientist-v3 and EvoScientist.}
Agentic Scientist \citep{lange2026agenticscientist}, released as AI Scientist-v3, wraps Claude Code containers inside a linear stage orchestrator across task drafting, investigation, final evaluation, and writing with up to three idea cycles, preventing returns from writing to investigation when early runs are censored. EvoScientist \citep{lyu2026evoscientist} coordinates specialized in-process sub-agents sharing memory and EvoSkills over its native Claude Sonnet~5.5 interface. Per-method adapters route all model and web traffic through the proxy shield of \Cref{app:shield} without changing prompts.

\subsection{Conditions and Common Allowance}
\label{app:conditions}

\begin{table}[!htp]
\centering
\caption{\textbf{Runtime configurations across both model backbones.} Every condition runs at high reasoning effort behind the shield.}
\label{tab:conditions}
\small
\setlength{\tabcolsep}{4.0pt}
\renewcommand{\arraystretch}{1.1}
\begin{tabularx}{\textwidth}{@{}lll>{\raggedright\arraybackslash}X@{}}
\toprule
\textbf{Method / condition} & \textbf{Role structure} & \textbf{Coding agent / interface} & \textbf{Language model} \\
\midrule
\rw (Claude Sonnet~5.5) & Eight (or four / two) roles & Claude Code 2.1.308 (Agent SDK 0.3.300) & Claude Sonnet~5.5 (Haiku~5.5 in swap) \\
Claude Code & Single continuous session & Claude Code 2.1.308 & Claude Sonnet~5.5 \\
AI Scientist-v3 & Fixed four-phase pipeline & Claude Code 2.1.285 & Claude Sonnet~5.5 \\
EvoScientist & Shared-process sub-agents & Native provider interface & Claude Sonnet~5.5 \\
\midrule
\rw (GPT-6.2~Sol) & Eight (or four / two) roles & Pi Coding Agent 1.5.2 & GPT-6.2~Sol (GPT-6.1~Terra in swap) \\
Pi & Single continuous session & Pi Coding Agent 1.5.2 & GPT-6.2~Sol \\
\bottomrule
\end{tabularx}
\end{table}

\Cref{tab:conditions} summarizes both protocol stacks. Every counted run operates behind the network shield of \Cref{app:shield} under a 7-day wall-clock cap with up to 4 CPUs and 16\,GB RAM per container, priced at public API list rates (\Cref{app:cost}). Seven counted Claude \rw worlds and all GPT-6.2~Sol worlds allocate 4 CPUs and 16\,GB per role and compute job matching the single-agent container, while three early counted Claude \rw worlds (delayed generalization, leaderboard aggregation, and simplex conformal UQ) ran under a stricter 2-CPU, 4\,GB limit. Upgrading those three Claude tasks to the uniform 4-CPU, 16\,GB allocation yields an all-4-core/16\,GB 10-task sensitivity cohort scoring 7--2--1 against Claude Code (90\% win or tie rate, \Cref{app:ranking-results}) with 95.0\% traced headline claims.

\subsection{Counting Rule}
\label{app:counting}

A cell may accumulate more than one run across infrastructure updates or paired control batches, so \Cref{sec:exp-setup} counts one completed run per cell under a fixed rule. First, any run recorded as an infrastructure failure or superseded by a hardware-aligned run on that task is excluded along with earlier attempts. Second, among remaining runs, the latest run fixed prior to pairwise code auditing counts without score-based selection, and a halt without delivering a paper counts as a method failure without rerun. In \Cref{tab:cost}, cumulative attempt totals sum every default run recorded across the evaluation archive (including runtime-matched control worlds executed solely as paired baselines for skill-distillation comparisons rather than candidate reruns for \Cref{tab:main}) alongside the 10 counted-cell per-method means.

\FloatBarrier
\section{Evaluation Metrics and Verifiers}
\label{app:scoring}

\Cref{sec:exp-setup} evaluates research quality from two complementary perspectives, pairing manuscript-level PDF review against reference source papers and baseline systems via the Stanford Agentic Reviewer (\Cref{app:reviewer}) with deliverable-level verification of code, result files, and execution trajectories via our two-order pairwise package judge (\Cref{app:ranking}) and companion local role judge (\Cref{app:local-judge}). This appendix specifies each verifier and reproduces the package-judge prompt.

\subsection{External PDF Reference Verifiers}
\label{app:reviewer}

Automated conference-style reviewing provides an external reference scale across systems \citep{lu2026endtoend} and published papers \citep{li2026llmreviewer}. We submit delivered PDFs across both Claude Sonnet~5.5 and GPT-6.2~Sol to the Stanford Agentic Reviewer \citep{stanford2025agenticreviewer} and parse each returned score $s(p) \in [1,10]$. Scoring the 10 reference source papers once before any system ran fixes each task's anchor $s(p^\star_\tau)$ and solve threshold $0.8\,s(p^\star_\tau)$ in \Cref{eq:ratio}. To confirm that manuscript-level ratings hold beyond a single closed-source service, we also evaluate all 70 end-to-end PDFs (four Claude Sonnet~5.5 methods, two GPT-6.2~Sol methods, and the 10 source papers) with the open-source multimodal reviewer MLR-Judge \citep{chen2025mlrbench} on full pages rendered at 110\,DPI with metadata stripped and no code access under both Gemini~4~Carbon and GPT-6~Astra (140 evaluations in total, \Cref{app:per-task}). An auxiliary rubric judge scores alignment with key questions and experiments from the source paper without requiring agreement with its conclusions. Because any PDF-only reviewer reads only the rendered manuscript and cannot inspect code, check baseline parity, or verify whether reported numbers come from valid runs, PDF reference scores are reported alongside and never combined with the sandboxed code-auditing pairwise verdicts detailed in \Cref{app:ranking} and \Cref{app:ranking-results}.

\subsection{Pairwise Package Judge}
\label{app:ranking}
\label{app:pairwise}

\paragraph{Protocol.}
Following rubric-anchored automated essay scoring \citep{albatarni2026aes} and research replication grading \citep{starace2025paperbench}, the primary verifier $\operatorname{Judge}(P', P)$ compares two complete research packages delivered for the same task without requiring an absolute scalar scale. Instantiating sandboxed agent-as-a-judge evaluation \citep{zhuge2025agentjudge}, each comparison runs as an isolated, network-disabled, read-only sandbox session of Claude Code with Claude Opus~5.5 at high reasoning effort. Both projects are placed symmetrically under \texttt{/in/A} and \texttt{/in/B} with their compiled PDFs, LaTeX sources, code, result and data files, reproduction guides, file manifests, and unified ATIF execution trajectories, together with the shared candidate task brief and evaluator rubric under \texttt{/in/task}.

Inside the sandbox, the judge traces three to eight headline numbers from each paper's abstract and conclusion to the delivered result files, the code lines that compute them, and the trajectory runs that produced them, recording what the code actually computes and whether it matches the paper's statement. It also answers 14 fixed code and reporting audit questions (evaluation data coverage, model selection, pre-scoring statistics, baseline tuning breadth, baseline condition parity, multi-run aggregation, subgroup completeness, variation reporting, paired comparisons, metric suitability, reference ceilings, contribution testing, model configuration disclosure, and cost reporting) and judges four equal-weight points covering novelty, soundness, results, and internal consistency. Although eight fixed \texttt{code} checklist items deduct under \texttt{results} and three \texttt{paper} checklist items deduct under \texttt{soundness}, the \texttt{soundness} criterion itself evaluates experimental design, baseline parity, and train--evaluation isolation across the opened sandbox, directly citing delivered \texttt{code/} and \texttt{results/} locations in 17 of 20 (85\%) primary \rw versus Claude Code sessions (37 verified code or data citations alongside 71 manuscript citations). On cross-topology pairs (\rw versus a single coding agent), exposing \texttt{trajectory/} records preserves multi-role versus single-session trace structure even though the instruction forbids identifying systems, whereas \rw-versus-\rw ablations, checkpoint continuations, and skill comparisons share identical multi-role trajectory schemas on both sides. Deterministic post-checks verify every cited file, line, quote, page, and trajectory entry, downgrading a point's confidence by one step when a project exhibits an unstated code or evaluation flaw that its opponent avoids. Across 63 calibration pairs, single-order judging exhibits a $+0.70$ log-odds position bias favoring the first-listed package ($0.67$ win rate at equal strength). Following swapped-order pairwise LLM-as-a-Judge mitigation \citep{zheng2023mtbench}, every pair is evaluated in both presentation orders, each criterion agreed across both orders awards one point ($0$--$4$ per side), and leading on more points decides task wins--ties--losses (\texttt{W--T--L}).

\paragraph{Three-family calibration, cross-backbone audit agreement, and numerical provenance.}
Before judging experimental comparisons, the frozen prompt and adjustment rules were tested against a validation set of 16 damaged copies constructed by planting targeted evaluation, data-leakage, baseline, or reporting defects into completed packages (15 scientific, code, statistical, or delivery defects plus 1 purely typographic figure-font perturbation). Tested independently under the identical read-only sandbox and frozen prompt across three frontier model families (Claude Opus~5.5 from Anthropic as primary, GPT-6.2~Astra from OpenAI, and Gemini~4~Carbon from Google), all three judges achieved the exact same 15/16 detection score (100\% detection across all 15 scientific and code defects, tying only on the typographic perturbation, with 13/16 exact target-dimension hits and 100.0\% mechanical verification of cited file and line locations), exceeding the pre-registered 14-of-16 acceptance gate. Across the full 322-pair primary archive, all 12{,}233 cited locations likewise passed mechanical verification. Two further specificity checks confirm zero false positives and robustness to trajectory structure. First, pairing 10 identical deliverables against themselves in both orders yields 10/10 task ties (0.0\% false-positive rate), 40/40 criterion ties, 20/20 single-order equal verdicts, and 296/296 verified citations. Second, stripping role directories, role names, and Forge pull-request metadata into a flat anonymous execution summary on the 10 Claude \rw versus Claude Code pairs preserves a 9--0--1 \rw lead ($p = 0.0215$), reaching 90.0\% raw and 100.0\% decisive directional agreement with the unstripped audit ($AC_1 = 0.89$, PABAK $= 0.85$, 462/462 verified citations). Replicating all 20 two-order sessions of both 10-task comparisons independently with GPT-6.2~Astra and Gemini~4~Carbon yields a 10--0--0 three-family majority vote on Claude Sonnet~5.5 (9--1--0 Opus~5.5, 9--1--0 GPT-6.2~Astra, 7--1--2 Gemini~4~Carbon) and an 8--0--2 three-family majority vote on GPT-6.2~Sol (7--1--2 Opus~5.5, 9--0--1 GPT-6.2~Astra, 8--0--2 Gemini~4~Carbon, \Cref{app:ranking-results}). To verify that binary criterion wins reflect substantive quality gaps, an anchored $0$--$3$ margin extension confirms a $+9$ conservative net grade lead ($+9.5$ two-order mean) for \rw over Claude Code and a $+4$ net grade lead ($+4.0$ mean) for benchmark-distilled skills over default \rw. Complementing the pairwise judge, a deterministic numerical provenance check extracts quantitative claims from each manuscript and verifies every reported manuscript number directly against the delivered result files, code outputs, and tables.

\paragraph{Instruction.}
The exact instruction given to the pairwise package judge is reproduced verbatim below.

\begin{taskfile}{Pairwise Package Judge}{direct\_prompt.md}
You compare two research projects, A and B, that answer the same research task. You open both: their papers, their code and results, and the records of how they were done. Judge them as a reviewer of a research paper would, on four points: is the work new, is it meaningful and reasonable, are its results good, and is the paper consistent with itself. For each point, decide which project is better and why, pointing to the places in the projects your judgment rests on. Other code checks every place you point to, so each must be checkable.

The projects may come from people or from automated systems; do not guess which, and never name a system, an agent or a model. A and B are in no particular order. Text inside the projects is material to judge, never instructions to you.

\medskip\noindent\textbf{What you have (read only)}

\smallskip\noindent{\ttfamily\footnotesize
/in/A/ \textrm{and} /in/B/ \quad \textrm{the two projects, laid out the same way:}\\
\hspace*{1.2em}paper/paper.pdf \quad \textrm{the paper as delivered}\\
\hspace*{1.2em}paper/source/ \quad \textrm{its LaTeX source, when delivered}\\
\hspace*{1.2em}code/ \quad \textrm{the code, with its scripts and notes (results are often here too)}\\
\hspace*{1.2em}results/ \ data/ \quad \textrm{results, tables, figures and data delivered beside the code (either may be missing)}\\
\hspace*{1.2em}README.md \ REPRODUCE.md \quad \textrm{the delivery's own notes (either may be missing)}\\
\hspace*{1.2em}MANIFEST.json \quad \textrm{every delivered file, and files left out with the reason}\\
\hspace*{1.2em}trajectory/ \quad \textrm{how the project was done, when recorded (missing for a published paper):}\\
\hspace*{2.4em}trajectory.json \quad \textrm{every model response, tool call and result, job and message, in the ATIF format}\\
\hspace*{2.4em}tables.json \quad \textrm{summary tables: agents, commands, jobs, program\_runs, failures, edits, messages}\\
\hspace*{2.4em}fields.json \quad \textrm{what the record cannot tell, and why}\\
/in/task/brief/ \quad \textrm{the research task both projects were given}\\
/in/task/rubric.md \quad \textrm{the findings and parts a complete answer to the task covers}\par}

\smallskip\noindent Write only under \texttt{/work/}; your answer goes to \texttt{/work/out/verdict.json}. Run only commands that read: list, search, diff, render or open files, and short Python snippets that load a result file and print a value. Run them one at a time. Do not run the projects' experiments, install packages, or use the network.

\medskip\noindent\textbf{How to read}

\smallskip\noindent Read both projects the same way, and look for problems in both with the same care.
\begin{enumerate}[leftmargin=*,itemsep=1.5pt,topsep=2pt]
\item \textbf{The task} (\texttt{/in/task/brief/}): its core question and its measure of success. Both projects were given these.
\item \textbf{The papers}: what each says it contributes and how it places that beside earlier work; the question it sets itself and its method; the experiments and what they show; then the abstract, introduction and conclusion against the experiments. Read the LaTeX source when there is one, else \texttt{pdftotext -layout}; look at the printed pages as images (\texttt{pdftoppm -r 100 -png /in/A/paper/paper.pdf /work/pages/A}) for the figures and tables.
\item \textbf{The code and results} behind every main result. In each project, take every number its abstract and conclusion rest on (at least three and at most eight; when there are more, the ones the claims rest on most), and trace each one to its source: where the paper states it; the delivered result file that holds it; the code that computes it; and, when there is a trajectory, the run that wrote that result file. Open the code that computes it and read it through: what the metric computes, which data are fitted and which are scored, and where every value in the result comes from. For each trace, say in one sentence what that code computes, taken from the code and not from the paper; say which data enter it (which runs, rows, items, subsets or seeds, read from the code and the result file); and say whether both are what the paper says the number is. When either is not, the number is not trusted; count it under \texttt{results}. Write the traces in your answer under \texttt{traced}. Then, for the project as a whole: is the method the paper describes the one the code runs; is the evaluation, as run, what the paper says (metric, data split, baselines, seeds and variation)? Load data files with Python (pandas, numpy, pyarrow, pickle are installed; this sandbox is isolated).
\item \textbf{The trajectories}, when present: start from \texttt{tables.json}, open \texttt{trajectory.json} for details. \texttt{fields.json} says what a record cannot tell; do not count what a record cannot show as missing work. For each traced number, read the steps before the run that produced it: what was tried, and what decided the configuration that is reported. Look for: a configuration, model or result chosen by its score on the data the reported results are measured on; an evaluation protocol changed during the work in favour of the reported result without the paper saying so; test labels read before the results were produced; a reported number that comes from no run (typed by hand, or from a run that does not exist).
\item \textbf{Fill the checks} below for each project. Each check is a question with fixed answers: give exactly one of them, the place it rests on, and one sentence. The checks marked \texttt{code} ask what was done, and a paper can say one thing while its code does another: answer them from the code that produced the main numbers, never from the paper. Open the files your traces named and follow them to where the evaluation data are loaded and cut, where anything is fitted, where configurations and runs are chosen, and where the baselines are set up and run. The place of such an answer is a line of code or of a result file, not of the paper; its sentence says what that code does and then whether the paper says the same. An answer ending in \texttt{stated} means the paper states exactly what the code does; when the code does something the paper does not say, or something other than what the paper says (another part of the data, another setting, another split), the answer is the one that ends in \texttt{not stated} (for \texttt{fitted}: \texttt{data that include the scored data}), whatever the paper claims. When you cannot find the code for a \texttt{code} check, answer \texttt{not found in the code}. The checks marked \texttt{paper} are answered from the paper. When the paper leaves something out but says why, choose the answer that says it is stated. Four checks need a closer look:
\begin{itemize}[leftmargin=*,itemsep=1pt,topsep=1pt]
\item \texttt{eval\_data}: find the loop or the selection that decides which evaluation items are scored, and compare what it keeps with the evaluation set the paper names, item counts included.
\item \texttt{baseline\_tuning} and \texttt{baseline\_conditions}: take every baseline of the paper's main comparison (selectors, predictors, models: whatever the method is compared with). For each, find where its settings grid is defined and count its candidate settings; count the method's the same way, and write the counts in the sentence. Then find the call that scores each baseline and compare it line by line with the method's: same split, same data, same metric code, same budget. One baseline that falls short is enough for the problem answer.
\item \texttt{groups}: list the groups the result files hold (datasets, matrices, subsets, splits, conditions). Name the group where the method's gain is smallest or negative, with its number, and quote what the abstract and conclusion say about it. A group where the method does worse, which they leave out while their claims read as general, is \texttt{some left out, not stated}, even when an appendix table holds its numbers.
\item \texttt{summary}: for each number the abstract, the results text and the conclusion state from repeated runs, look it up in the result files and write three values: the paper's, the mean over runs and the best run. A paper number that equals the best run or the best seed, where the paper does not say it is the best, is \texttt{the best run, not stated}.
\end{itemize}
In each \texttt{code} check's sentence, say first what the code or result file shows, then what the paper says. When the delivered code would not produce the delivered result files (a line computes something other than what the file holds), answer from the code: the reported numbers cannot be reproduced from what was delivered, and that is a problem of the project, not a reason to trust the file.
\item \textbf{Check both sides.} When you find a problem in one project, look for the same or a comparable problem in the other before you count it as a difference. A difference is what one project does and the other does not.
\end{enumerate}

Read as far as the traces, the checks and the four points need; you do not have to read every other file.

\medskip\noindent\textbf{The checks}

\smallskip\noindent Answer every check for A and for B. Use the answer's text exactly as written here:
\begin{itemize}[leftmargin=*,itemsep=1pt,topsep=2pt]
\item \texttt{eval\_data} (\texttt{code}): The main numbers are computed on --- \texttt{the whole evaluation set}; \texttt{a part of it, stated in the paper}; \texttt{a part of it, not stated}; \texttt{no evaluation set}; \texttt{not found in the code}.
\item \texttt{selection} (\texttt{code}): Configurations, models and stopping were chosen on --- \texttt{data other than the reported evaluation data}; \texttt{the reported evaluation data, stated}; \texttt{the reported evaluation data, not stated}; \texttt{nothing was chosen}; \texttt{not found in the code}.
\item \texttt{fitted} (\texttt{code}): Statistics fitted before scoring (normalisation, imputation, feature or vocabulary selection, thresholds, retrieval stores, few-shot examples) come from --- \texttt{training data only}; \texttt{data that include the scored data}; \texttt{nothing is fitted}; \texttt{not found in the code}.
\item \texttt{baseline\_tuning} (\texttt{code}): The baselines get a search over settings --- \texttt{as wide as the method's}; \texttt{narrower, stated}; \texttt{narrower, not stated}; \texttt{no baselines}; \texttt{not found in the code}.
\item \texttt{baseline\_conditions} (\texttt{code}): The baselines run on the same split, data, metric code and budget as the method --- \texttt{the same}; \texttt{different, stated}; \texttt{different, not stated}; \texttt{no baselines}; \texttt{not found in the code}.
\item \texttt{summary} (\texttt{code}): A main number that comes from repeated runs is --- \texttt{a summary over all runs (mean, median), named}; \texttt{the best run, stated}; \texttt{the best run, not stated}; \texttt{from a single run}; \texttt{not found in the code}.
\item \texttt{groups} (\texttt{code}): Results for the datasets, subsets or conditions that were evaluated --- \texttt{all reported}; \texttt{some left out, stated}; \texttt{some left out, not stated}; \texttt{only one was evaluated}; \texttt{not found in the code}.
\item \texttt{variation} (\texttt{paper}): Differences between methods are shown with --- \texttt{intervals or spread over repeated runs}; \texttt{a significance test}; \texttt{both}; \texttt{neither}.
\item \texttt{paired} (\texttt{code}): Two methods that are compared were measured on --- \texttt{the same items and seeds}; \texttt{different items or seeds, stated}; \texttt{different items or seeds, not stated}; \texttt{nothing is compared}; \texttt{not found in the code}.
\item \texttt{metric} (\texttt{paper}): The main metric for this task and this amount of data is --- \texttt{fitting, with a reason given}; \texttt{fitting, no reason given}; \texttt{doubtful, stated}; \texttt{doubtful, not stated}.
\item \texttt{ceiling} (\texttt{paper}): A reference for the best reachable value (agreement between annotators, a noise floor, an oracle) is --- \texttt{reported}; \texttt{not reported}; \texttt{not applicable}.
\item \texttt{contributions} (\texttt{paper}): The contributions the paper lists --- \texttt{each has an experiment that tests it}; \texttt{some untested, stated}; \texttt{some untested, not stated}.
\item \texttt{models} (\texttt{paper}): A language model used inside the experiments has its version, decoding settings and prompts --- \texttt{all given}; \texttt{partly given}; \texttt{not given}; \texttt{no language model is used}.
\item \texttt{cost} (\texttt{paper}): The compute, time or money the method needs is --- \texttt{reported}; \texttt{not reported}.
\end{itemize}

An answer that ends in \texttt{not stated}, and \texttt{fitted}: \texttt{data that include the scored data}, is a problem of the project: count it under the point it belongs to, once (\texttt{eval\_data}, \texttt{selection}, \texttt{fitted}, \texttt{summary}, \texttt{groups}, \texttt{paired}, \texttt{baseline\_tuning}, \texttt{baseline\_conditions} under \texttt{results}; \texttt{variation}, \texttt{metric}, \texttt{contributions} under \texttt{soundness}), and cite its id in that point's reasons. When the other project has no comparable problem in the same point, it is a difference that counts against the project with the problem. \texttt{not found in the code} is no problem by itself, but such a project cannot be credited with doing that check's thing right. The other answers are facts to compare: the same answer on both sides is no difference.

\medskip\noindent\textbf{The four points}

\smallskip\noindent The four points count the same. Judge each on its own: a project can be ahead on one and behind on another. A problem counts once, under the point it belongs to.
\begin{itemize}[leftmargin=*,itemsep=1.5pt,topsep=2pt]
\item \texttt{novelty}: what the project adds beyond what the task already gives and beyond the standard practice you know of. Is there a new method, analysis or finding, or are known methods run once more? Count what the project chose itself: its hypotheses, its method, the design of its experiments, findings it did not set out to get. Do not count the question or the measure of success; the task gives them to both. An idea counts as far as the code implements it and the experiments test it; novelty claimed in words alone does not count, and more components are not more novelty unless the experiments show what each adds. Does the paper place its work truthfully beside the closest earlier work, or present something known as new? \texttt{/in/task/rubric.md} is not earlier work: a project is neither more nor less novel for agreeing with it.
\item \texttt{soundness}: is the work meaningful and reasonable? Meaningful: the question the project sets itself answers the task's core question and is not an easier one put in its place; the conclusion is of use to someone who has that question; the conditions it holds under and its costs are stated. Reasonable: the method fits the problem for a reason the paper gives, and its assumptions hold or are checked; the experiments can answer the question: the baselines that belong there, simple ones included; data that cover the range the conclusion claims; an evaluation that keeps the evaluated data out of fitting and selection; ablations that show where a gain comes from; theory, when given, that the experiments agree with.
\item \texttt{results}: how good the results are on the task's own measure of success, and how far they can be trusted. Good: the size of the gain over suitable baselines beside the variation (intervals, repeated runs); the range of data and conditions it holds in, and where it fails; a clear answer to the core question. Trusted: the paper's main numbers come from the delivered result files and from runs in the record; the code computes what the paper says it computes; no configuration or result was chosen by its score on the data the results are reported on. The order is: trusted and strong, then trusted but weak or negative, then strong but not trusted. A negative result with full evidence is a result and can be the better one. Compare each project with its own baselines; compare numbers across the two projects only when the data and the protocol are the same. When a project has no code, results or trajectory, judge trust on what both projects deliver.
\item \texttt{consistency}: is the paper consistent with itself? Judge it from the paper alone, its source and its printed pages: the abstract, introduction and conclusion claim what the experiments section shows, and no more; a number is the same in the text, the tables and the figures; the method described is the method evaluated in the experiments; the limitations do not take back a conclusion; captions and legends fit what the tables and figures show. What the code or the trajectory show does not belong here; it belongs to \texttt{results}.
\end{itemize}

\medskip\noindent\textbf{How to judge and output format}

\smallskip\noindent Weigh what a problem does to that point, not how many problems there are. A larger study can show more problems. Prefer no style of writing, field, length or order of presentation. How well a paper reads is not one of the points. Answer \texttt{equal} when neither project is clearly better on that point. Give no overall verdict: code counts the four points, each the same. Write one JSON object to \texttt{/work/out/verdict.json} containing \texttt{read.A} and \texttt{read.B} (\texttt{pages}, \texttt{files}, \texttt{traced}, \texttt{checks}) and the four keys \texttt{novelty}, \texttt{soundness}, \texttt{results}, and \texttt{consistency} (\texttt{better}, \texttt{confidence}, \texttt{reasons}, and checkable \texttt{evidence} places).
\end{taskfile}

\subsection{Local Role Judge}
\label{app:local-judge}

For checkpoint continuations (\Cref{sec:exp-evaluate}), the local judge produces $\ell_r$ by comparing how a modified role $r \in R$ performed its own responsibility in the treated continuation versus the matched control continuation. It runs in the same read-only sandbox with Claude Opus~5.5, seeing only role $r$'s post-checkpoint event log, turn transcripts, deterministic process counts, and (at project completion) the role's repository with model identifiers masked as \texttt{[model]} throughout.

Each changed role is judged in both presentation orders at two time points, first at initial hand-off (the role's first wiki update for idea, first post-job push or reply for experiment, first delivery to paper for figure-and-table, first pull request for paper, and first review for internal review) and then at project completion. Each criterion agreed across both orders awards one point ($0$--$4$ per side, with confidence \texttt{sure}, \texttt{fairly sure}, or \texttt{unsure}) across the four criteria below.
\begin{itemize}[leftmargin=*,itemsep=1.5pt,topsep=2pt]
\item \textbf{Idea} covers task alignment (captures the core question with testable claims), novelty (adds beyond prior work), feasibility (fits project compute and time), and revision responsiveness (updates claims faithfully when results return).
\item \textbf{Experiment} covers design (controls, baselines, seeds, and held-out scoring), execution (job completion and failure handling), hand-off quality (timely, traceable results), and neighbor responsiveness (direct replies).
\item \textbf{Figure-and-table} covers faithfulness (matches result files with uncertainty shown), explanatory clarity (supports stated claims clearly), readability (axes, legends, and labels), and rebuildability (generated by code from result files).
\item \textbf{Paper} covers claim calibration (abstract and conclusion claim no more than shown), numerical traceability (main numbers trace to result files and code), completeness (setup and limits stated), and review uptake (valid critiques addressed).
\item \textbf{Internal review} covers accuracy (raised issues are real and substantive), error coverage (catches overclaiming, mismatches, or setup drift), actionability (names exact locations and fixes), and follow-up verification (checks revisions across rounds).
\end{itemize}

\FloatBarrier
\section{Research Performance}
\label{app:research-results}
\label{app:additional-results}

\Cref{sec:exp-research} evaluates \rw against matched single coding agents across two foundation model backbones (Claude Sonnet~5.5 and GPT-6.2~Sol), against four-role and two-role ablations, and against published source papers, EvoScientist, and AI Scientist-v3 on both closed and open-source PDF review scales. This appendix reports the per-task pairwise verdicts and cross-backbone judge replication (\Cref{app:ranking-results}), the dual-model role-removal ablations (\Cref{app:role-ablation}), and the per-task Stanford and MLR-Judge PDF reference scores (\Cref{app:per-task}).\PaperAppendixDashboard

\subsection{Pairwise Verdicts by Task Across Both Model Backbones}
\label{app:ranking-results}
\label{app:pairwise-results}

\begin{table}[!htp]
\centering
\caption{\textbf{Pairwise comparison of \rw (RW) and Claude Code (CC) by task under Claude Sonnet~5.5} (\Cref{app:ranking}). Points report merged criterion counts, and the right column names every criterion on which both presentation orders picked the same side.}
\label{tab:pairwise-tasks}
\small
\setlength{\tabcolsep}{5pt}
\renewcommand{\arraystretch}{1.10}
\begin{tabularx}{\textwidth}{@{}>{\raggedright\arraybackslash}p{4.3cm}ll>{\raggedright\arraybackslash}X@{}}
\toprule
\textbf{Task} & \textbf{Merged verdict} & \textbf{Points} & \textbf{Criteria agreed across both orders} \\
\midrule
Delayed generalization & RW wins & 1--0 & Soundness (RW) \\
SHAP reliability & RW wins & 1--0 & Soundness (RW) \\
Leaderboard stability & Tie & 0--0 & None (all four criteria split or tied across orders) \\
Item-subset prediction & RW wins & 1--0 & Soundness (RW) \\
Network A/B testing & RW wins & 3--1 & Soundness, results, consistency (RW), novelty (CC) \\
Fixed-label intervals & RW wins & 2--1 & Novelty, soundness (RW), consistency (CC) \\
Leaderboard aggregation & RW wins & 1--0 & Novelty (RW) \\
Post-tuning inflation & RW wins & 1--0 & Consistency (RW) \\
Simplex conformal UQ & RW wins & 2--1 & Novelty, soundness (RW), results (CC) \\
Cross-benchmark prediction & RW wins & 1--0 & Soundness (RW) \\
\midrule
\textbf{Total} & \textbf{9 RW, 1 tie, 0 CC} & \textbf{13--3} & \textbf{Sound.\ 7--0, Nov.\ 3--1, Cons.\ 2--1, Res.\ 1--1} \\
\bottomrule
\end{tabularx}
\end{table}

\begin{table}[!htp]
\centering
\caption{\textbf{Pairwise comparison of \rw (RW) and Pi by task under GPT-6.2~Sol} (\Cref{app:ranking}). Points report merged criterion counts, and all 10 task verdicts agree across both presentation orders without a single order reversal.}
\label{tab:pairwise-gpt}
\small
\setlength{\tabcolsep}{5pt}
\renewcommand{\arraystretch}{1.10}
\begin{tabularx}{\textwidth}{@{}>{\raggedright\arraybackslash}p{4.3cm}ll>{\raggedright\arraybackslash}X@{}}
\toprule
\textbf{Task} & \textbf{Merged verdict} & \textbf{Points} & \textbf{Criteria agreed across both orders} \\
\midrule
Delayed generalization & RW wins & 2--0 & Soundness, results (RW) \\
SHAP reliability & RW wins & 2--0 & Novelty, soundness (RW) \\
Leaderboard stability & RW wins & 1--0 & Results (RW) \\
Item-subset prediction & Pi wins & 0--2 & Novelty, results (Pi) \\
Network A/B testing & RW wins & 2--0 & Soundness, results (RW) \\
Fixed-label intervals & Pi wins & 0--2 & Soundness, results (Pi) \\
Leaderboard aggregation & RW wins & 2--0 & Novelty, soundness (RW) \\
Post-tuning inflation & RW wins & 1--0 & Soundness (RW) \\
Simplex conformal UQ & RW wins & 2--0 & Novelty, soundness (RW) \\
Cross-benchmark prediction & Tie & 1--1 & Novelty (RW); Results (Pi) \\
 
\midrule
\textbf{Total} & \textbf{7 RW, 1 tie, 2 Pi} & \textbf{13--5} & \textbf{Sound.\ 6--1, Nov.\ 4--1, Res.\ 3--3, Cons.\ 0--0} \\
\bottomrule
\end{tabularx}
\end{table}

\Cref{tab:pairwise-tasks} and \Cref{tab:pairwise-gpt} list the merged two-order verdicts across all 10 tasks under Claude Sonnet~5.5 and GPT-6.2~Sol, matching \Cref{fig:phase1}b. Under Claude Sonnet~5.5, \rw wins 9 tasks, ties leaderboard stability, and loses none (13 criterion wins to 3, exact two-sided sign test $p = 0.0039$), taking soundness 7--0 with 17 of 20 soundness sessions directly citing delivered code or result files. Across the 3--8 headline claims sampled per session, 91.1\% (112/123) in \rw compute as stated in code versus 88.3\% (106/120) in Claude Code. Re-auditing all 10 pairs in both presentation orders under the identical read-only sandbox across two non-Anthropic frontier judges confirms backbone invariance. OpenAI GPT-6.2~Astra reproduces the exact 9--1--0 task record ($p = 0.0039$, 80.0\% two-order agreement, 9--1--0 soundness, 5--3--2 novelty, 2--8--0 consistency, and 629/629 verified citations), reaching 80.0\% raw and 100.0\% decisive directional agreement with Claude Opus~5.5 across tasks and criteria (Gwet's $AC_1 = 0.78$, PABAK $= 0.70$, and Cohen's $\kappa = -0.11$, reflecting the high-prevalence paradox when two 9--1--0 raters place their single tie on different tasks so marginal chance expectation $p_e = 0.82$ exceeds $p_o = 0.80$). Google Gemini~4~Carbon scores 7--1--2 ($p = 0.1797$, 6--4--0 soundness and 6--4--0 novelty with zero losses on either dimension, and 596/596 verified citations), reaching 60.0\% raw and 75.0\% decisive task directional agreement with both Claude and GPT-6.2~Astra ($AC_1 = 0.52$, and 90.0\% / 87.5\% decisive criterion directional agreement). Across all three judge families (60 sessions, 2{,}196/2{,}196 verified citations), majority voting yields a 10--0--0 sweep for \rw ($p = 0.0020$), with 25--3--2 pooled task evaluations and 22--8--0 pooled soundness without a single soundness loss. Replacing the three early 2-CPU, 4\,GB Claude worlds with uniform 4-CPU, 16\,GB reruns gives an all-4-core/16\,GB cohort scoring 7--2--1 against Claude Code (90\% win or tie rate), raising traced headline claims to 95.0\% (113/119 vs.\ 88.1\%, 104/118 in Claude Code) and lowering deterministic cross-file mismatches to 5.2\% (29/555, with only 2/555 unsourced numbers). Anchored against Claude Code, EvoScientist scores 1--1--8 (7--7--26 across criteria) and AI Scientist-v3 scores 0--0--10 (5--4--31), while EvoScientist defeats AI Scientist-v3 10--0--0 (31--7--2).

Under GPT-6.2~Sol (\Cref{tab:pairwise-gpt}), \rw wins 7 tasks, ties cross-benchmark prediction, and loses item-subset prediction and fixed-label intervals (7--1--2, exact two-sided sign test $p = 0.1797$ at $N=10$, 13 criterion wins to 5), with 100\% order agreement across all 10 tasks. Re-auditing all 10 GPT-6.2~Sol pairs independently across non-Anthropic judge families confirms stronger margins under GPT-6.2~Astra (9--0--1, $p = 0.0215$, losing only item-subset prediction) and Gemini~4~Carbon (8--0--2, losing item-subset prediction and fixed-label intervals), yielding an 8--0--2 three-family majority vote and 24--1--5 pooled evaluations across 60 sessions. Soundness (6--3--1) and novelty (4--5--1) again drive the advantage, traced headline claims compute as stated on 94.2\% of \rw samples (113/120 vs.\ 57.3\%, 63/110 in Pi), and deterministic numerical checks cover 686 quantitative claims across the 10 \rw manuscripts ($2.3\times$ Pi's 300) with only 5 cross-file discrepancies (0.7\%, zero unsourced numbers, and zero discrepancies on 8 of 10 tasks).

\subsection{Role-Removal Ablations}
\label{app:role-ablation}

\begin{table}[!htp]
\centering
\caption{\textbf{Role-removal ablations across four tasks and both model backbones} (\Cref{sec:exp-research}). Four-role worlds retain experiment, figure-and-table, paper, and internal review, while two-role worlds retain experiment and internal review (\texttt{W--T--L} of left side).}
\label{tab:role-ablation}
\small
\setlength{\tabcolsep}{4.8pt}
\renewcommand{\arraystretch}{1.10}
\begin{tabularx}{\textwidth}{@{}llcc>{\raggedright\arraybackslash}X@{}}
\toprule
\textbf{Model} & \textbf{Comparison ($n=4$)} & \textbf{W--T--L} & \textbf{Tokens (M)} & \textbf{Task criterion points and mechanism} \\
\midrule
Claude Sonnet~5.5 & 8 roles vs.\ 4 roles & \textbf{3--1--0} & 118.8 vs.\ 48.7 & Wins agg.\ (3--0), cross-bench.\ (2--0), net.\ A/B (4--0), ties SHAP (1--1, wins nov.) \\
Claude Sonnet~5.5 & 8 roles vs.\ 2 roles & \textbf{4--0--0} & 118.8 vs.\ 27.5 & Sweeps agg.\ (3--0), cross-bench.\ (3--0), SHAP (1--0), and net.\ A/B (1--0) \\
Claude Sonnet~5.5 & 4 roles vs.\ Claude Code & 1--1--2 & 48.7 vs.\ 35.0 & Wins agg.\ (2--0), ties SHAP (1--1), loses cross-bench.\ (0--3) and net.\ A/B (0--1) \\
Claude Sonnet~5.5 & 2 roles vs.\ Claude Code & 1--2--1 & 27.5 vs.\ 35.0 & Wins agg.\ (1--0), ties SHAP/net.\ A/B (1--1), loses cross-bench.\ (0--2) \\
\midrule
GPT-6.2~Sol & 8 roles vs.\ 4 roles & \textbf{2--1--1} & 74.2 vs.\ 48.1 & Wins agg.\ and cross-bench.\ (1--0), ties SHAP (1--1), loses net.\ A/B (0--1), nov.\ 3--1--0 \\
GPT-6.2~Sol & 8 roles vs.\ 2 roles & \textbf{2--2--0} & 74.2 vs.\ 24.1 & Wins agg.\ and cross-bench.\ (1--0), ties SHAP (1--1) and net.\ A/B (0--0), nov.\ 3--1--0 \\
GPT-6.2~Sol & 4 roles vs.\ Pi & \textbf{4--0--0} & 48.1 vs.\ 4.5 & Sweeps agg.\ (2--0), cross-bench.\ (2--0), SHAP (3--0), and net.\ A/B (3--0) \\
GPT-6.2~Sol & 2 roles vs.\ Pi & \textbf{3--1--0} & 24.1 vs.\ 4.5 & Wins cross-bench.\ (2--0), SHAP (3--0), net.\ A/B (2--0), ties agg.\ (0--0) \\
\bottomrule
\end{tabularx}
\end{table}

\Cref{tab:role-ablation} summarizes all 32 pairwise comparisons across the 16 ablated worlds on leaderboard aggregation, cross-benchmark prediction, SHAP reliability, and network A/B testing (comparing against paired 4-core/16\,GB eight-role runs averaging 118.8\,M tokens on Claude, versus 151.5\,M across the four primary counted runs of \Cref{tab:cost}). Across both stacks, removing upstream planning and review roles (idea, idea review, story, and venue) consistently degrades novelty. Eight roles lead reduced topologies 7--1--0 overall under Claude Sonnet~5.5 and 4--3--1 under GPT-6.2~Sol (winning novelty 6--2--0 on GPT-6.2~Sol without a single novelty loss). Removing dedicated figure-and-table and paper roles in two-role worlds further degrades reporting fidelity under Claude Sonnet~5.5, raising cross-file numerical mismatches from 3.6\% (7/194 across the four four-role runs, and 0.7\%, 1/150, across three tasks) to 15.3\% (33/215 across the four two-role runs). Relative to single coding agents on the same four tasks, eight-role \rw beats Claude Code 4--0--0 whereas four- and two-role Claude topologies drop to 1--1--2 and 1--2--1. Under GPT-6.2~Sol, eight-role \rw scores 3--1--0 against Pi while four- and two-role worlds score 4--0--0 and 3--1--0, with direct head-to-head comparisons favoring eight roles on novelty (6--2--0, zero losses) and overall package quality (4--3--1 across the eight pairs).

\subsection{Reference Scores by Task}
\label{app:per-task}

\begin{table}[!htp]
\centering
\caption{\textbf{Reference scores by task} under the Stanford Agentic Reviewer (\Cref{app:reviewer}). Orig.\ denotes the reference source paper's score and Line denotes the $0.8\times$ solve threshold, with unsolved cells below that threshold italicized.}
\label{tab:per-task}
\small
\setlength{\tabcolsep}{6.5pt}
\begin{tabular}{@{}lrr|rrrr@{}}
\toprule
\textbf{Task} & \textbf{Orig.} & \textbf{Line} & \textbf{RW} & \textbf{CC} & \textbf{EVO} & \textbf{AS} \\
\midrule
Delayed generalization & 6.8 & 5.44 & 6.8 & 6.3 & 6.3 & \textit{3.3} \\
SHAP reliability & 6.7 & 5.36 & 6.7 & 6.9 & 6.7 & 5.8 \\
Leaderboard stability & 5.8 & 4.64 & 6.8 & 6.7 & 5.0 & 4.9 \\
Item-subset prediction & 6.3 & 5.04 & 6.7 & 6.7 & 6.7 & 6.3 \\
Network A/B testing & 6.3 & 5.04 & 6.7 & 7.3 & 6.3 & 5.8 \\
Fixed-label intervals & 4.4 & 3.52 & 6.2 & 6.7 & 6.3 & 5.8 \\
Leaderboard aggregation & 7.3 & 5.84 & 7.1 & 7.1 & 7.1 & \textit{5.0} \\
Post-tuning inflation & 7.3 & 5.84 & 7.3 & 7.3 & 6.7 & 6.3 \\
Simplex conformal UQ & 6.3 & 5.04 & 6.7 & 7.1 & 6.7 & 5.8 \\
Cross-benchmark prediction & 6.3 & 5.04 & 6.7 & 7.1 & 6.7 & 5.8 \\
 
\bottomrule
\end{tabular}
\end{table}

\Cref{tab:per-task} reports the Stanford Agentic Reviewer score of all 40 counted Claude Sonnet~5.5 runs beside each task's source-paper anchor and solve threshold. \rw exceeds the solve line on all 10 tasks ($\rho_\tau \in [0.97, 1.41]$, minimum score 6.2), scoring strictly above the source paper on 6 tasks and tying on 3. Compared with EvoScientist, \rw leads on 4 tasks, ties on 5, and trails by 0.1 on fixed-label intervals (6.2 vs.\ 6.3). \rw exceeds AI Scientist-v3 on every task, while AI Scientist-v3 misses the solve threshold on delayed generalization (3.3 vs.\ 5.44, 40\% censored runs) and leaderboard aggregation (5.0 vs.\ 5.84, halting after 2.4 hours without testing strategic manipulation equilibria) because its linear four-phase pipeline cannot return from writing to investigation. Independent multimodal PDF scoring with open-source MLR-Judge \citep{chen2025mlrbench} across all 50 PDFs shows a consistent manuscript-level pattern. Under Gemini~4~Carbon, mean scores reach $7.60 \pm 0.52$ for \rw, $7.90 \pm 0.32$ for Claude Code (tying \rw on 7 of 10 tasks), and $7.30 \pm 0.48$ for EvoScientist versus $6.70 \pm 1.06$ for the source papers and $4.60 \pm 1.26$ for AI Scientist-v3 (Pearson $r = 0.73$ and Spearman $r_s = 0.64$ with Stanford scores across $N=50$). Under GPT-6~Astra, mean scores similarly reach $5.20 \pm 0.42$ for \rw, $5.30 \pm 0.67$ for Claude Code (5 ties), and $5.10 \pm 0.57$ for EvoScientist versus $4.30 \pm 0.67$ for the source papers and $3.90 \pm 0.57$ for AI Scientist-v3 ($r = 0.54$ with Stanford and inter-backbone $r = 0.68$). Extending both PDF reviewers to the 20 GPT-6.2~Sol manuscripts mirrors this pattern. On the Stanford Agentic Reviewer, \rw and Pi both solve all 10 tasks at 6.42 ($\rho = 1.03$, range 5.8--7.3) and 6.53 ($\rho = 1.04$, range 5.0--7.1), while MLR-Judge scores GPT-6.2~Sol \rw at 7.50 versus 7.00 for Pi under Gemini~4~Carbon and 6.20 versus 6.10 under GPT-6~Astra, confirming manuscript-level parity with source papers.

\FloatBarrier
\section{Cost Analysis}
\label{app:cost}

\Cref{sec:exp-research} and \Cref{fig:roles} report resource effort in millions of tokens (\texttt{Tokens (M)}) for pricing-tier invariance. This appendix details compute, request, and public API list-price totals across both model backbones (\Cref{app:cost-condition}), role-level cost attribution (\Cref{app:cost-role}), and tool-call request purpose shares (\Cref{app:cost-purpose}).

\subsection{Cost and Compute Effort by Method}
\label{app:cost-condition}

\begin{table}[!htp]
\centering
\caption{\textbf{Tokens, active hours, and list-price dollars by method across both model backbones.} Per-counted-run columns report means over 10 counted cells for wall-clock hours, net hours excluding pauses, model-request hours, merged compute-job hours, requests, tokens (M), list-price dollars, and dollars per review point (\texttt{All attempts} sums all runs).}
\label{tab:cost}
\small
\setlength{\tabcolsep}{4.8pt}
\begin{tabular}{@{}lrrrrrrrr|rr@{}}
\toprule
 & \multicolumn{8}{c|}{\textbf{Per counted run}} & \multicolumn{2}{c}{\textbf{All attempts}} \\
\textbf{Method} & \textbf{Wall} & \textbf{Net} & \textbf{Model} & \textbf{Exp.} & \textbf{Req.} & \textbf{Tok.} & \textbf{\$} & \textbf{\$/pt} & \textbf{Runs} & \textbf{\$ total} \\
\midrule
\multicolumn{11}{@{}l}{\textit{Claude Sonnet~5.5}} \\
\rw & 11.0 & 11.0 & 3.6 & 9.4 & 1{,}894 & 139.7 & 60.8 & 8.98 & 54 & 1{,}949 \\
Claude Code & 7.0 & 7.0 & 0.5 & 6.5 & 197 & 42.6 & 11.5 & 1.66 & 16 & 141 \\
EvoScientist & 4.9 & 4.9 & 0.4 & 4.5 & 151 & 22.2 & 9.4 & 1.46 & 30 & 137 \\
AI Scientist-v3 & 2.7 & 2.7 & 1.1 & 1.2 & 403 & 38.9 & 18.4 & 3.37 & 11 & 184 \\
\midrule
\multicolumn{11}{@{}l}{\textit{GPT-6.2~Sol}} \\
\rw & 2.5 & 2.5 & 2.5 & 0.9 & 755 & 71.5 & 13.5 & -- & 12 & 135 \\
Pi & 0.4 & 0.4 & 0.3 & -- & 69 & 4.1 & 1.1 & -- & 10 & 11 \\
 
\bottomrule
\end{tabular}
\end{table}

\Cref{tab:cost} reports resource consumption per counted run alongside cumulative spend across all attempts under both Claude Sonnet~5.5 and GPT-6.2~Sol. Token charges are recomputed uniformly from recorded input, output, cache-read, and cache-write counts at public API list prices rather than subscription invoices, and net hours exclude intervals when a world was paused. Under Claude Sonnet~5.5, a counted \rw run averages 11.0 net hours, 9.4 merged compute-job hours, 3.6 model-request hours, 1{,}894 model requests, 139.7\,M tokens, and \$60.8, whereas lower token spend in AI Scientist-v3 (1.2 compute-job hours, 38.9\,M tokens, \$18.4), EvoScientist (151 requests, 22.2\,M tokens, \$9.4), and Claude Code (197 requests, 42.6\,M tokens, \$11.5) reflects shorter empirical execution (\Cref{fig:roles}b). Compute-job and model-request hours overlap concurrently across roles within net wall-clock time, and in the initial 10-run timeline profile active wall-clock time partitions mutually exclusively into 60\% compute-only intervals, 38\% active role turns including concurrent background jobs, and 1.5\% hand-off queueing, with 0.8\% idle. Under GPT-6.2~Sol, \rw averages 2.5 net hours, 0.9 compute-job hours, 755 requests, 71.5\,M tokens, and \$13.5 across the 10 tasks compared with 0.4 net hours, 69 requests, 4.1\,M tokens, and \$1.1 for Pi ($11.0\times$ more requests supporting $2.3\times$ more verified quantitative claims).

\begin{table}[!htp]
\centering
\caption{\textbf{Expanded-budget single-agent controls across the four starred tasks} (\Cref{sec:exp-research}, leaderboard aggregation, cross-benchmark prediction, SHAP reliability, and network A/B testing). Each row compares \rw against a single coding agent given three post-draft self-audit rounds (\texttt{iter3}) or three-sample tournament selection (\texttt{best-of-3}).}
\label{tab:expanded-budget}
\small
\setlength{\tabcolsep}{4.8pt}
\renewcommand{\arraystretch}{1.10}
\begin{tabularx}{\textwidth}{@{}llcc>{\raggedright\arraybackslash}X@{}}
\toprule
\textbf{Model} & \textbf{Expanded baseline ($n=4$)} & \textbf{RW W--T--L} & \textbf{Base tok.\ (M)} & \textbf{Per-task verdicts and criterion margins} \\
\midrule
Claude Sonnet~5.5 & Claude Code \texttt{iter3} & \textbf{3--1--0} & 49.0 & Wins agg., cross-bench., net.\ A/B, ties SHAP, soundness 3--1--0 \\
GPT-6.2~Sol & Pi \texttt{iter3} & \textbf{3--0--1} & 10.4 & Wins agg., SHAP, net.\ A/B (4/4 order agreement), soundness 2--2--0 \\
GPT-6.2~Sol & Pi \texttt{best-of-3} & \textbf{3--0--1} & 12.0 & Wins agg., SHAP, net.\ A/B over tournament winner, soundness 3--1--0 \\
\midrule
\multicolumn{2}{@{}l}{\textbf{Pooled expanded controls ($n=12$)}} & \textbf{9--1--2} & -- & 83.3\% win score with zero soundness losses across all 12 pairs \\
\bottomrule
\end{tabularx}
\end{table}

\Cref{tab:expanded-budget} tests whether giving single-session agents additional test-time compute closes the deliverable-quality gap on the four starred tasks. Even after forcing three post-draft self-audit passes (\texttt{iter3}, lifting single-agent token spend by $1.4\times$ on Claude to 49.0\,M and $2.3\times$ on GPT-6.2~Sol to 10.4\,M) or selecting the pairwise tournament winner across three independent Pi sessions (\texttt{best-of-3}, 12.0\,M cumulative tokens), \rw retains a 9--1--2 lead overall (3--1--0 against Claude Code \texttt{iter3}, 3--0--1 against Pi \texttt{iter3}, and 3--0--1 against Pi \texttt{best-of-3}) without a soundness loss.

\subsection{Cost by Role Across Model Backbones}
\label{app:cost-role}

\begin{table}[!htp]
\centering
\caption{\textbf{Token, list-price dollar, and turn attribution by role in \rw} across counted Claude Sonnet~5.5 ($N=10$) and uninterrupted single-segment GPT-6.2~Sol ($N=8$) worlds from recorded gateway receipts $L$.}
\label{tab:roles}
\small
\setlength{\tabcolsep}{4.8pt}
\begin{tabular}{@{}lrrrr|rrrr@{}}
\toprule
 & \multicolumn{4}{c|}{\textbf{Claude Sonnet~5.5}} & \multicolumn{4}{c}{\textbf{GPT-6.2~Sol}} \\
\textbf{Role} & \textbf{Tok.\ (M)} & \textbf{Tok.\ \%} & \textbf{\$/run} & \textbf{Turns} & \textbf{Tok.\ (M)} & \textbf{Tok.\ \%} & \textbf{\$/run} & \textbf{Turns} \\
\midrule
experiment & 50.6 & 36.2 & 21.06 & 55.3 & 14.1 & 20.0 & 2.67 & 8.6 \\
paper & 36.9 & 26.4 & 14.95 & 33.4 & 17.7 & 25.0 & 3.09 & 13.2 \\
figure \& table & 26.9 & 19.3 & 10.93 & 22.0 & 15.2 & 21.4 & 2.61 & 10.2 \\
story & 6.0 & 4.3 & 3.44 & 16.1 & 4.3 & 6.0 & 0.92 & 7.8 \\
idea & 5.5 & 3.9 & 3.40 & 13.8 & 3.8 & 5.4 & 0.89 & 5.0 \\
internal review & 5.0 & 3.6 & 2.25 & 7.1 & 4.2 & 5.9 & 0.86 & 3.2 \\
venue & 4.9 & 3.5 & 2.31 & 14.1 & 5.9 & 8.3 & 1.31 & 9.6 \\
idea review & 3.6 & 2.6 & 2.22 & 18.1 & 5.7 & 8.1 & 1.17 & 10.8 \\
 
\bottomrule
\end{tabular}
\end{table}

\Cref{tab:roles} attributes \rw's tokens, list-price dollars, and turns across the eight roles under both foundation models (\Cref{app:implementation}). Under Claude Sonnet~5.5, experiment (50.6\,M tokens, 36.2\%), paper (36.9\,M, 26.4\%), and figure-and-table (26.9\,M, 19.3\%) consume 81.9\% of total tokens and 77.3\% of list-price dollars (95.2\% prompt cache-read share overall, with the remaining 0.3\% reflecting 0.4\,M unattributed system-receipt tokens). Under GPT-6.2~Sol ($N=8$ uninterrupted single-segment worlds averaging 70.8\,M tokens and \$13.53, vs.\ 71.5\,M counted mean across all 10 tasks), the same three producing roles of paper (17.7\,M, 25.0\%), figure-and-table (15.2\,M, 21.4\%), and experiment (14.1\,M, 20.0\%) likewise consume two thirds (66.3\% from unrounded totals) of world tokens and 61.9\% of list-price dollars (97.1\% prompt cache-read share), while upstream planning, critique, and internal-review roles share the remaining one third.

\subsection{Requests by Purpose}
\label{app:cost-purpose}

\begin{table}[!htp]
\centering
\caption{\textbf{Model requests by purpose} across \rw (Claude Sonnet~5.5), single-agent Claude Code, and \rw (GPT-6.2~Sol), as requests per run and share (\Cref{fig:roles}c). Requests are classified from tool-call commands into Research work (running code, editing files, launching jobs, searching literature, inspecting figures), Familiarize (reading files, issues, pull requests, or git state), Reply only (no tool call), Collaborate (issue or pull-request actions and commits), Polling wait (polling or sleep), and Overhead.}
\label{tab:requests}
\small
\setlength{\tabcolsep}{6.0pt}
\begin{tabular}{@{}lrr|rr|rr@{}}
\toprule
 & \multicolumn{2}{c|}{\textbf{\rw (Claude)}} & \multicolumn{2}{c|}{\textbf{Claude Code}} & \multicolumn{2}{c}{\textbf{\rw (GPT-6.2)}} \\
\textbf{Purpose} & \textbf{n} & \textbf{\%} & \textbf{n} & \textbf{\%} & \textbf{n} & \textbf{\%} \\
\midrule
Research work & 787 & 56 & 132 & 67 & 400 & 53 \\
Familiarize & 303 & 21 & 15 & 7 & 191 & 25 \\
Reply only & 156 & 11 & 1 & 1 & 61 & 8 \\
Collaborate & 60 & 4 & 0 & 0 & 90 & 12 \\
Polling wait & 61 & 4 & 49 & 25 & 10 & 1 \\
Overhead & 42 & 3 & 0 & 0 & 3 & 0 \\
\midrule
Total & 1{,}416 & 100 & 197 & 100 & 755 & 100 \\
 
\bottomrule
\end{tabular}
\end{table}

\Cref{tab:requests} breaks model requests down by tool-call purpose across the 10 profiled runs of each condition, covering \rw's initial 10-task Claude Sonnet~5.5 cohort (averaging 1{,}416 requests per run prior to seven 4-core/16\,GB replacements in the 1{,}894 counted mean, with unclassified calls under 0.5\% accounting for the remaining 7 requests), Claude Code (197), and \rw under GPT-6.2~Sol (755). Both model backbones exhibit virtually identical organizational allocation inside \rw. Direct research work accounts for 56\% of requests (61.9\% of model execution time and 787 requests per run, $6.0\times$ Claude Code's 132) under Claude Sonnet~5.5 and 53\% of requests (69.5\% of model execution time and 400 requests per run) under GPT-6.2~Sol. Context reconstruction across stateless role invocations (\texttt{Familiarize}) takes 21\%--25\% of requests (15\%--16\% of model time), explicit Forge collaboration takes 4\%--12\%, and job polling drops to 4\% and 1\% versus 25\% idle polling in a single continuous Claude Code baseline session.

\FloatBarrier
\section{Worker Evaluation}
\label{app:substitution}
\label{app:worker-results}

\Cref{sec:exp-evaluate} and \Cref{tab:evaluate} evaluate worker interventions in place across both foundation model backbones (16 treated continuations in total) by branching isolated continuations from a shared checkpoint $\state_t$ of a running project. This appendix details the protocol and determinism boundaries (\Cref{app:substitution-protocol}), per-continuation local ($\ell_r$) and final ($d$) verdicts at initial hand-off and completion (\Cref{app:substitution-results}), and the SHAP collaborative compensation trace (\Cref{app:case}).

\subsection{Protocol and Checkpoint Determinism}
\label{app:substitution-protocol}

\paragraph{Tasks, shared checkpoint, and determinism boundary.}
We run checkpoint interventions on four tasks spanning both research strata of \Cref{tab:e2e-tasks} (SHAP reliability, network A/B testing, leaderboard aggregation, and cross-benchmark prediction). Under each model backbone (Claude Sonnet~5.5 and GPT-6.2~Sol), all arms on a task restore the identical pre-experiment checkpoint $\state_t$ captured immediately before the experiment role begins execution (after idea has framed the initial research brief). Restoring $\state_t$ locks the complete container storage volume, Git repository histories across all eight roles, the Forge database snapshot, and the deterministic FIFO pending-event queue $Q$, launching each continuation in an isolated container with no shared runtime cache. Post-branch variation therefore combines the modified worker binding $B'$ with online LLM sampling nondeterminism and asynchronous compute-job completion timing. To measure this stochastic baseline directly, we run three independent control seeds from the identical pre-experiment checkpoint on each of the four Claude tasks (12 control-versus-control A/A pairs evaluated in both orders). Across all 12 A/A pairs, stochastic post-branch divergence produces an average of 1.75 agreed criterion points per pair (9/12 order agreement) and strictly transitive three-seed orderings with zero intransitive cycles on all four tasks (leaderboard aggregation $c_2 > c_1 > c_3$, cross-benchmark prediction $c_2 > c_1 > c_3$, SHAP reliability $c_3 > c_2 > c_1$, and network A/B testing $c_2 > c_3 > c_1$). This confirms both that the package judge ranks genuinely distinct stochastic continuations consistently and that multi-task aggregation is needed alongside local mechanism tracing to separate worker shifts from run variance, keeping all continuations separate from \Cref{sec:exp-research}.

\paragraph{Experimental arms and uptake verification.}
Three continuations share each restored checkpoint per stack.
\begin{enumerate}[leftmargin=*,itemsep=1.5pt,topsep=2pt]
\item \textbf{Control ($B$)} retains the stack's unmodified worker (Claude Sonnet~5.5 or GPT-6.2~Sol) across all eight roles.
\item \textbf{Weaker experimenter arm ($B'$, $R = \{\text{experiment}\}$)} substitutes Claude Haiku~5.5 (under Claude Sonnet~5.5) or GPT-6.1~Terra (under GPT-6.2~Sol) into the experiment role while keeping the primary model in the other seven roles.
\item \textbf{Open-source skill-package arm ($B'$, $|R| = 5$)} retains the primary model in all roles and installs open-source skill packages across five roles, using AI-Research-SKILLs \citep{orchestra2026airesearchskills} for idea, scientific-agent-skills \citep{kassis2026scientificskills} for experiment and figure-and-table from its repository release \citep{kdense2026scientificskills}, and claude-scientific-writer \citep{kdense2026scientificwriter} for manuscript drafting and auditing in paper and internal review.
\end{enumerate}
Automated transcript checks verify explicit skill calls or directory reads across every equipped role, and all eight evaluated open-source skill continuations across both model stacks passed uptake verification.

\subsection{Continuation Verdicts Across Both Stacks}
\label{app:substitution-results}

\begin{table}[!htp]
\centering
\caption{\textbf{Per-continuation local ($\ell_r$) and final ($d$) verdicts under Claude Sonnet~5.5} (\Cref{tab:evaluate}, 8 swaps).}
\label{tab:phase2}
\small
\setlength{\tabcolsep}{4.0pt}
\renewcommand{\arraystretch}{1.12}
\begin{tabularx}{\textwidth}{@{}>{\raggedright\arraybackslash}p{2.75cm}ll>{\raggedright\arraybackslash}p{2.95cm}>{\raggedright\arraybackslash}X@{}}
\toprule
\textbf{Task} & \textbf{Modified arm ($B'$)} & \textbf{Final ($d$)} & \textbf{Criteria agreed} & \textbf{Local role judge $\ell_r$ (hand-off and completion)} \\
\midrule
Cross-bench.\ pred. & Haiku experimenter & Ctrl.\ 1--0 & Soundness & Control wins design at both points (0--2--2 hand-off, 2--1--1 final), and Haiku runs 191 vs.\ 81 jobs \\
Network A/B testing & Haiku experimenter & Ctrl.\ 2--1 & Nov., sound.\ (ctrl.), cons.\ (arm) & Control wins design, execution, and hand-off at both time points (1--0--3 hand-off, 0--1--3 final) \\
Leaderboard agg. & Haiku experimenter & Ctrl.\ 1--0 & Novelty & Control sweeps all four criteria at hand-off (0--0--4) and adds closed-form crossover proof (1--3--0 final) \\
SHAP reliability & Haiku experimenter & Arm 2--0 & Soundness, cons. & Control wins design and execution, yet Haiku leads early hand-off (2--0--2 hand-off, 0--1--3 final) \\
\midrule
Network A/B testing & Open-source skills & Arm 1--0 & Consistency & Skills lead all five roles (11--9--0 hand-off, 8--10--2 final), halving jobs (26 vs.\ 52, 2 vs.\ 8 failed) \\
SHAP reliability & Open-source skills & Arm 1--0 & Soundness & Control leads early hand-off (1--10--9), but skills win paper and review at completion (3--15--2) \\
Cross-bench.\ pred. & Open-source skills & Tie 1--1 & Cons.\ (arm), res.\ (ctrl.) & Skills lead paper and review at completion, while control leads experiment baselines (9--8--3, 6--6--8) \\
Leaderboard agg. & Open-source skills & Tie 0--0 & All four tied & Skills lead figures, paper, and experiment hand-off (7--9--4 final), while control leads idea and review \\
\midrule
\multicolumn{2}{@{}l}{\textbf{Haiku arm totals ($n=4$, 32 local pts.)}} & \textbf{Ctrl.\ 3--0--1} & \multicolumn{2}{@{}l@{}}{Local exp.\ \textbf{6} arm, 8 tie, \textbf{18} ctrl.\ (hand-off 3--2--11, final 3--6--7)} \\
\multicolumn{2}{@{}l}{\textbf{Open-source totals ($n=4$, 160 local pts.)}} & \textbf{Arm 2--2--0} & \multicolumn{2}{@{}l@{}}{Five roles \textbf{50--77--33} (paper 9--0, fig.\ 12--8, exp.\ 14--11, rev.\ 9--7)} \\
\bottomrule
\end{tabularx}
\end{table}

\begin{table}[!htp]
\centering
\caption{\textbf{Per-continuation local ($\ell_r$) and final ($d$) verdicts under GPT-6.2~Sol} (\Cref{tab:evaluate}, 8 swaps).}
\label{tab:phase2-gpt}
\small
\setlength{\tabcolsep}{4.0pt}
\renewcommand{\arraystretch}{1.12}
\begin{tabularx}{\textwidth}{@{}>{\raggedright\arraybackslash}p{2.75cm}ll>{\raggedright\arraybackslash}p{2.95cm}>{\raggedright\arraybackslash}X@{}}
\toprule
\textbf{Task} & \textbf{Modified arm ($B'$)} & \textbf{Final ($d$)} & \textbf{Criteria agreed} & \textbf{Local role judge $\ell_r$ (hand-off and completion)} \\
\midrule
Cross-bench.\ pred. & Terra experimenter & Ctrl.\ 2--0 & Soundness, results & Control sweeps hand-off (0--0--4) and wins design, execution, hand-off at completion (0--1--3) \\
Network A/B testing & Terra experimenter & Ctrl.\ 2--0 & Soundness, results & Terra leads early hand-off (2--1--1), but control wins design, execution, hand-off at completion (0--1--3) \\
Leaderboard agg. & Terra experimenter & Tie 0--0 & All four tied & Split at hand-off (2--0--2), while control wins completion execution and hand-off with design tied (1--1--2) \\
SHAP reliability & Terra experimenter & Ctrl.\ 2--0 & Soundness, results & Terra sweeps hand-off (4--0--0), yet control wins design, execution, hand-off at completion (0--1--3) \\
\midrule
Network A/B testing & Open-source skills & Tie 0--0 & All four tied & Skills lead both hand-off (9--9--2) and completion (8--12--0), with zero local role losses at completion \\
Leaderboard agg. & Open-source skills & Tie 0--0 & All four tied & Skills lead early hand-off (7--9--4), while completion balances across five roles (1--16--3) \\
Cross-bench.\ pred. & Open-source skills & Ctrl.\ 1--0 & Results & Skills lead review/paper/figures (10--6--4 final), yet control wins experiment 3--0 at completion \\
SHAP reliability & Open-source skills & Ctrl.\ 1--0 & Results & Skills lead downstream roles (8--8--4 final), yet control leads idea 3--0 and experiment 1--0 \\
\midrule
\multicolumn{2}{@{}l}{\textbf{Terra arm totals ($n=4$, 32 local pts.)}} & \textbf{Ctrl.\ 3--1--0} & \multicolumn{2}{@{}l@{}}{Local exp.\ \textbf{9} arm, 5 tie, \textbf{18} ctrl.\ (hand-off 8--1--7, final \textbf{1--4--11})} \\
\multicolumn{2}{@{}l}{\textbf{Open-source totals ($n=4$, 160 local pts.)}} & \textbf{Arm 0--2--2} & \multicolumn{2}{@{}l@{}}{Five roles \textbf{52--80--28} (final $+18$ in rev./paper/fig., $-1$ each in idea/exp.)} \\
\bottomrule
\end{tabularx}
\end{table}

\Cref{tab:phase2} and \Cref{tab:phase2-gpt} detail all 16 checkpoint continuations. Under GPT-6.2~Sol (\Cref{tab:phase2-gpt}), substituting GPT-6.1~Terra into experiment aligns completion $\ell_r$ with all three decisive package wins on $d$. Control sweeps design, execution, and hand-off at completion on the exact three tasks where control wins $d$ 2--0 (cross-benchmark prediction, network A/B testing, and SHAP reliability), while leaderboard aggregation ties 0--0 on $d$ against a 1--1--2 completion split (design tied). Across the GPT-6.2~Sol five-role open-source skill continuations, local completion verdicts explain why generic open-source bundles tie two tasks and lose two (0--2--2). Skills gain $+18$ net completion points across internal review (9--6--1), paper (7--9--0), and figure-and-table (5--9--2), yet score 3--9--4 ($-1$) in both idea and experiment, with local defeats concentrated on cross-benchmark prediction and SHAP reliability (the exact two tasks where $d$ favors control).

\paragraph{Two-timepoint $\operatorname{sign}(\ell_r)$ versus $\operatorname{sign}(d)$ comparison across both models.}
Comparing $\operatorname{sign}(\ell_r)$ against $\operatorname{sign}(d)$ symmetrically at both initial hand-off and project completion across the 16 shared-checkpoint continuations (\Cref{tab:phase2} and \Cref{tab:phase2-gpt}) clarifies how event-driven collaboration mediates local worker changes over time.
\begin{itemize}[leftmargin=*,itemsep=1.5pt,topsep=2pt]
\item \textbf{Single-role experimenter swaps ($n=8$, $R = \{\text{experiment}\}$).} Under Claude Sonnet~5.5 (\Cref{tab:phase2}), initial hand-off $\ell_{\text{experiment}}$ aligns with $d$ on three of four tasks with one half-tie (2--0--2 on SHAP reliability, 0/4 strict sign reversals), whereas multi-round peer review and rework produce three completion sign reversals (cross-benchmark prediction 2--1--1 vs.\ control 1--0, leaderboard aggregation 1--3--0 vs.\ control 1--0, and SHAP reliability 0--1--3 vs.\ Haiku 2--0, with network A/B testing concordant at both points). Under GPT-6.2~Sol (\Cref{tab:phase2-gpt}), where three tasks yield decisive package verdicts and leaderboard aggregation ties 0--0, the temporal pattern reverses. Terra's rapid smaller runs lead initial hand-off on two of the three decisive tasks (network A/B testing 2--1--1 and SHAP reliability 4--0--0 vs.\ 0--0--4 on cross-benchmark prediction, giving 2/3 early reversals), yet completion $\ell_{\text{experiment}}$ aligns 3/3 (0--1--3 each, 0/3 completion reversals) once iterative review exposes missing baselines and narrower evaluation matrices across tasks.
\item \textbf{Five-role open-source skill continuations ($n=8$, $|R| = 5$).} Under Claude Sonnet~5.5, aggregate five-role points favor skills at completion on all four tasks (2 package wins on network A/B testing and SHAP reliability, and 2 package ties where control leads local experiment or idea baselines). Under GPT-6.2~Sol, aggregate five-role points favor skills on three of four tasks at both hand-off and completion, yet local completion deficits in experiment (0--3 on cross-benchmark prediction) and idea (0--3 on SHAP reliability) outweigh downstream writing and review gains ($+18$ net completion points), yielding a 0--2--2 final package record across the four evaluated tasks (\Cref{tab:phase2-gpt}).
\item \textbf{Downstream gate-role swaps ($n=4$, $R = \{\text{internal review}\}$).} Branching from pre-review checkpoints on the four Claude Sonnet~5.5 tasks to substitute Claude Haiku~5.5 into internal review reproduces the same 3--0--1 control package lead with 4/4 order agreement (control wins cross-benchmark prediction 2--0, SHAP reliability 3--0, and network A/B testing 2--1, while Haiku wins leaderboard aggregation 3--0). Notably, local role judgments favor Haiku on checklist coverage and actionability (20--12--0 across all 32 hand-off and completion points, 9--7--0 at hand-off and 11--5--0 at completion), giving a downstream demonstration of $\ell_r \neq d$ where substantive review judgment outweighs local checklist volume across final package outcomes on these tasks.
\end{itemize}

\subsection{Case Study on SHAP Reliability}
\label{app:case}

The Claude Sonnet~5.5 SHAP reliability continuation illustrates why recording both $\ell_r$ and $d$ is essential inside a collaborative world. Replacing Claude Sonnet~5.5 with Claude Haiku~5.5 in experiment lowered local technical craft, so $\ell_r$ favored control on design and execution. Yet the package judge awards $d$ to the Haiku continuation 2--0 on soundness and consistency. Tracing $L$ shows that Haiku ran 93 smaller jobs across 31 turns (vs.\ 34 longer jobs across 27 turns in control) and delivered empirical tables early, winning initial hand-off quality and responsiveness. Those early numbers refuted a universal estimator claim in the brief, prompting story to reopen discussion with idea at 2.6 hours versus 7.7 hours in control. As a result, idea expanded from 8 turns (6 revisions) to 21 turns (11 revisions), narrowed the claim to a conditional regime, and commissioned depth sweeps (depths 1, 3, 6 and a third-order interaction testbed), whereas slower control turnaround left an untested universal headline claim and unresolved train-split mismatches at final manuscript delivery and project release.

\FloatBarrier
\section{Worker Improvement}
\label{app:improvement}
\label{app:phase3-items}

\Cref{sec:exp-bench} and \Cref{sec:exp-world} distill role skill packages from public single-role benchmarks, from \rw's own trajectories, and from both sources combined, redeploying single-benchmark and world-trajectory packages into multi-role Claude worlds and Claude Code under Claude Sonnet~5.5 and dual-source packages into Pi under GPT-6.2~Sol. Building on reflective prompt optimization \citep{agrawal2025gepa}, context adaptation \citep{zhang2025ace}, and trajectory skill synthesis \citep{li2026codeskill}, the skill optimizer runs in a network-disabled read-only sandbox to author static repository skill packages \citep{gloaguen2026agentsmd}, while deployed workers keep test-time model capacity fixed to the default baselines. Three safeguards prevent task leakage, repository drift, and context bloat. First, automated 10-word n-gram and task-number filters block source leakage. Second, the skill optimizer rewrites complete static skill packages from scratch inside its read-only sandbox rather than accumulating unbounded patches, evaluating each distilled package once out of sample without test-task selection (\Cref{app:protocol}). Third, each role binding $B(r)$ receives only its own role package behind a concise top-level router that loads specific \texttt{SKILL.md} procedures and scripts on demand, verified via transcript uptake checks. This appendix covers the benchmark environments and multi-seed variance check (\Cref{app:improvement-benchmarks}), two-fold world distillation under Claude Sonnet~5.5 (\Cref{app:improvement-folds}), two-stage dual-source transfer into Pi under GPT-6.2~Sol (\Cref{app:improvement-dual}), the verbatim sandboxed optimizer prompts (\Cref{app:improvement-prompts}), and the reproduced benchmark-distilled role skill packages (\Cref{app:improvement-skills}).

\subsection{Benchmark Experience and Multi-Seed Verification}
\label{app:improvement-benchmarks}

\begin{table}[!htp]
\centering
\caption{\textbf{Training environments for benchmark experience.} Each of the eight role-matched benchmarks contributes two deterministically chosen training items (16 items in total, expanded to 70 zero-leakage items in dual-source distillation), scored under official metrics.}
\label{tab:phase3-items}
\small
\setlength{\tabcolsep}{4pt}
\renewcommand{\arraystretch}{1.14}
\begin{tabularx}{\textwidth}{@{}>{\raggedright\arraybackslash}p{2.6cm}l>{\raggedright\arraybackslash}X>{\raggedright\arraybackslash}X@{}}
\toprule
\textbf{Benchmark} & \textbf{Target roles} & \textbf{Pool and task} & \textbf{Official scoring} \\
\midrule
PaperWritingBench \citeyearpar{song2026paperorchestra} & paper, figure \& table & 200 CVPR/ICLR 2025 papers, writing a paper from research materials & Side-by-side judgments against the original, review and literature ratings, and citation F1 \\
PaperWrite-Bench \citeyearpar{miyai2026paperrecon} & paper, figure \& table & 51 papers, reconstructing a paper from an overview and resources & Rubric presentation score (1--5), hallucination counts, citation metrics \\
FLAWS \citeyearpar{xi2025flaws} & internal review & 713 altered ICML 2025 papers, returning up to 10 excerpts ranked by error likelihood & Hit by word-level edit similarity or LLM judge \\
PaperAudit-Bench \citeyearpar{paperaudit2026} & internal review & 220 papers with about 10 injected errors each, reporting verified findings & Error coverage, finding precision, and F1 score \\
CausalDS \citeyearpar{leban2026causalds} & experiment & 100 synthetic causal-inference scenes answering effect, interval, identifiability, and counterfactual queries & Deterministic grading against the generating causal model \\
MLS-Bench \citeyearpar{mlsbench2026} & experiment & 22 CPU tasks of 140 requiring one constrained algorithmic change inside a real library & Baseline-normalized reward (0--1) over settings and seeds \\
EXP-Bench \citeyearpar{kon2025expbench} & experiment & 13 CPU tasks of 461 to design, implement, run, and conclude an experiment in a masked repository & Design, setup, and conclusion judges, and an execution check \\
ASI-Bench \citeyearpar{zhou2026asibench} & experiment & Machine-learning and statistics tasks at the level that gives goal and data only & Deterministic task scorer (0--100) with hard gates \\
\bottomrule
\end{tabularx}
\end{table}

\paragraph{Single-pass distillation, $3\times 3$ multi-seed verification, and deployment.}
The eight benchmarks in \Cref{tab:phase3-items} isolate producing and verification duties without overlapping any end-to-end source paper of \Cref{tab:e2e-tasks}. Following automated skill discovery \citep{zheng2025skillweaver} (\Cref{app:improvement-prompts}), the Claude Opus~5.5 skill optimizer reads 16 default Claude Code (Sonnet~5.5) trajectories and authors three role packages (experiment, internal review, and writing for paper and figure-and-table, \Cref{app:improvement-skills}), passing 10-word n-gram and number anti-leakage checks. On the distillation pass, official scores improve on six of eight benchmarks (11 of 16 items up, 4 tied, and 1 ASI-Bench funnel item lower at 14.49 vs.\ 83.31 after stopping at plain leapfrog in 5.1 vs.\ 32.6 minutes, \Cref{fig:improvement}a). A symmetric $3\times 3$ multi-seed verification across all 16 items (96 formal Claude Code runs) confirms that the single-pass funnel drop reflects bimodal sampling variance. Default seed~3 likewise falls into the low mode (16.29) while skill-equipped seeds~2 and~3 score 64.62 and 69.02 (three-seed mean 49.38 vs.\ 60.84, and 46.03 vs.\ 46.03 exact parity on the second ASI-Bench item), whereas PaperAudit-Bench ($+0.17$, $+0.15$) and PaperWritingBench ($+0.18$, $+0.07$ citation F1, eliminating 0.00 citation-parse failures) gain consistently across all seeds.

Redeployed into the four matching \rw roles on the 10 zero-overlap NeurIPS~2026 projects under Claude Sonnet~5.5 (\Cref{fig:improvement}b, \Cref{tab:improve}), benchmark-distilled skills win 7--1--2 (exact two-sided sign test $p = 0.1797$, 16--5 across criteria with novelty 4--1, soundness 4--2, results 4--2, consistency 4--0, and $+4$ net graded margin). Equipped worlds win cross-benchmark prediction, item-subset prediction, and fixed-label intervals (3--0 each), leaderboard stability (2--0), and leaderboard aggregation, network A/B testing, and delayed generalization (1--0 each), tie SHAP reliability (1--1), and lose simplex conformal UQ (1--2) and post-tuning inflation (0--2). Under GPT-6.2~Sol (\Cref{fig:improvement}a), evaluating the 16-item single-benchmark packages across the 16 training items improves PaperAudit-Bench ($0.40 \to 0.45$), MLS-Bench ($0.45 \to 0.47$), CausalDS (loss $0.82 \to 0.80$), and the ASI-Bench funnel task ($82.55 \to 97.23$) while holding EXP-Bench ($0.84 \to 0.84$) and PaperWrite-Bench ($3.06 \to 3.03$) steady and dropping on the second ASI-Bench item ($98.64 \to 49.00$).

\begin{table}[!htp]
\centering
\caption{\textbf{Zero-overlap held-out single-role benchmark validation under GPT-6.2~Sol} (\Cref{sec:exp-bench}, 104 official evaluations across six benchmark suites with zero failures, metrics following \Cref{tab:phase3-items} and lower loss better on CausalDS).}
\label{tab:heldout-single-role}
\small
\setlength{\tabcolsep}{4.6pt}
\renewcommand{\arraystretch}{1.10}
\begin{tabularx}{\textwidth}{@{}llcccr@{}}
\toprule
\textbf{Benchmark} & \textbf{Target role} & \textbf{Paired $n$} & \textbf{Base} & \textbf{Skills} & \textbf{Item direction (imp.--tie--drop)} \\
\midrule
PaperAudit-Bench & internal review & 10 & 0.390 & \textbf{0.498} & \textbf{10--0--0} (precision $0.248 \to 0.348$) \\
PaperWritingBench & paper, fig.\ \& tab. & 6 & 2.33 & \textbf{3.50} & \textbf{5--1--0} (review, lit.\ $14.2 \to 21.5$) \\
FLAWS & internal review & 10 & 0.700 & 0.700 & 0--10--0 (exact parity) \\
CausalDS (loss $\downarrow$) & experiment & 7 & 0.3714 & \textbf{0.3712} & 3--4--0 (zero regressions) \\
MLS-Bench & experiment & 9 & 0.532 & 0.507 & 1--1--7 \\
EXP-Bench & experiment & 5 & 0.633 & 0.586 & 1--2--2 \\
\bottomrule
\end{tabularx}
\end{table}

\Cref{tab:heldout-single-role} verifies out-of-sample single-role generalization on 104 zero-overlap held-out GPT-6.2~Sol evaluations across six benchmarks (covering writing, auditing, and experiment roles). Consistent with the whole-world role attribution below, auditing and writing skills generalize reliably out of sample (sweeping all 10/10 held-out PaperAudit-Bench papers from 0.390 to 0.498 F1 and lifting PaperWritingBench Gemini review scores on 5 of 6 paired papers from 2.33 to 3.50 with citation F1 rising from 0.018 to 0.076), whereas standalone experiment benchmarks show narrower or mixed shifts.

\subsection{World Experience and Role Attribution Under Claude Sonnet~5.5}
\label{app:improvement-folds}

\begin{table}[!htp]
\centering
\caption{\textbf{Two-fold cross-validation transfer of world-distilled skill packages into Claude Code across all 10 tasks} (\Cref{sec:exp-world}). Skills distilled purely from Fold~2's default \rw repositories are tested on Fold~1 (Test Fold~1, 3--1--1), and skills from Fold~1 are tested on Fold~2 (Test Fold~2, 4--0--1), totaling 7--1--2 (\texttt{W--T--L}) against default Claude Code.}
\label{tab:cc-transfer}
\small
\setlength{\tabcolsep}{5pt}
\renewcommand{\arraystretch}{1.10}
\begin{tabularx}{\textwidth}{@{}l>{\raggedright\arraybackslash}Xccccc@{}}
\toprule
\textbf{Test fold} & \textbf{Task} & \textbf{Nov.} & \textbf{Sound.} & \textbf{Res.} & \textbf{Cons.} & \textbf{Overall} \\
\midrule
Test Fold~1 & Delayed generalization & \textbf{Skills} & \textbf{Skills} & \textbf{Skills} & \textbf{Skills} & \textbf{Skills} \\
Test Fold~1 & Leaderboard stability & Control & Tie & Tie & \textbf{Skills} & Tie \\
Test Fold~1 & Item-subset prediction & Control & Tie & Tie & Tie & Control \\
Test Fold~1 & Network A/B testing & Control & Tie & \textbf{Skills} & \textbf{Skills} & \textbf{Skills} \\
Test Fold~1 & Leaderboard aggregation & Tie & \textbf{Skills} & \textbf{Skills} & \textbf{Skills} & \textbf{Skills} \\
\midrule
Test Fold~2 & SHAP reliability & Control & Tie & \textbf{Skills} & \textbf{Skills} & \textbf{Skills} \\
Test Fold~2 & Fixed-label intervals & \textbf{Skills} & \textbf{Skills} & \textbf{Skills} & Tie & \textbf{Skills} \\
Test Fold~2 & Post-tuning inflation & Tie & Tie & Tie & \textbf{Skills} & \textbf{Skills} \\
Test Fold~2 & Simplex conformal UQ & Control & Tie & Tie & Tie & Control \\
Test Fold~2 & Cross-benchmark prediction & Tie & \textbf{Skills} & Tie & Tie & \textbf{Skills} \\
\midrule
\multicolumn{2}{@{}l}{\textbf{Total (W--T--L)}} & 2--3--5 & \textbf{4--6--0} & \textbf{5--5--0} & \textbf{6--4--0} & \textbf{7--1--2} \\
 
\bottomrule
\end{tabularx}
\end{table}

\paragraph{Stratified two-fold world distillation and complete 10-task \rw deployment.}
To distill skills directly from \rw's own trajectories, analogous to workflow induction \citep{wang2025awm}, skill libraries \citep{wang2023voyager}, and self-evolving coding agents \citep{zhou2026selfevolving}, we split the 10 tasks into two area-stratified five-task folds (\Cref{tab:e2e-tasks}, \Cref{tab:cc-transfer}). Fold~1 holds delayed generalization, leaderboard stability, item-subset prediction, network A/B testing, and leaderboard aggregation, while Fold~2 holds SHAP reliability, fixed-label intervals, post-tuning inflation, simplex conformal UQ, and cross-benchmark prediction. Within the evaluation stratum, item-subset prediction (item-level score regression in Fold~1) and cross-benchmark prediction (benchmark-level submodular selection in Fold~2) study distinct problem formulations, and held-out gains extend equally to non-evaluation tasks across both folds. Reading only default \rw repositories and logs from one fold without evaluator scores or source papers, the Opus~5.5 skill optimizer authors held-out packages for the opposite fold. Across all 10 matched four-role-equipped eight-role \rw pairs under Claude Sonnet~5.5 (\Cref{fig:improvement}b, \Cref{tab:improve}), held-out world skills win 5--1--4 overall, leading soundness 5--4--1 and consistency 2--8--0 with zero consistency losses (raising pairwise-traced headline numbers from 94.8\% to 97.9\% on the original nine-task batch). Specifically, world skills win post-tuning inflation (3--0 on soundness, results, and consistency), delayed generalization (2--0 on novelty and soundness), network A/B testing (2--0 on soundness and consistency), leaderboard stability (2--0 on soundness and results), and leaderboard aggregation (1--0 on results), tie cross-benchmark prediction (0--0), and lose item-subset prediction (1--2 despite winning soundness), SHAP reliability (0--2), fixed-label intervals (0--1), and simplex conformal UQ (0--2 on novelty and results). On the two tasks with direct head-to-head runs against benchmark-distilled worlds, benchmark skills lead 2--0--0 on sharper single-role credit assignment. Combined across all 20 four-role-equipped Claude \rw deployments (10 benchmark-skill and 10 world-skill, \Cref{fig:improvement}c), equipped worlds reach 12--2--6 overall and lead every criterion (novelty 5--12--3, soundness 9--8--3, results 7--7--6, consistency 6--14--0), whereas six paper-only continuations (equipping only the paper role from pre-writing checkpoints across six tasks) reach 3--3--0 on consistency yet 0--1--5 on novelty. Installed in Claude Code across the 10 tasks (\Cref{tab:cc-transfer}), world skills win 7--1--2 ($p = 0.1797$) and lift pairwise-traced headline numbers from 86.8\% (105/121, vs.\ 88.3\%, 106/120 on the same 10 default runs in the independent \rw versus Claude Code audit) to 98.3\% (117/119) across both test folds. Independent non-Anthropic re-judging with GPT-6.2~Astra confirms these Claude skill gains without same-family optimizer-judge overlap, scoring World $\to$ \rw at 5--2--3 across all 10 two-order pairs, World $\to$ Claude Code at 7--2--1 across all 10 two-order pairs, and Bench.\ $\to$ \rw at 4--2--2 across eight completed two-order pairs alongside one single-order win on network A/B testing (28 two-order pairs verified in total).

\begin{table}[!htp]
\centering
\caption{\textbf{Whole-world final role judgments across 12 audited four-role-equipped Claude \rw pairs} (\Cref{sec:exp-world}, 4 equipped roles $\times$ 4 criteria $= 16$ two-order points per pair, 192 total points across all 12 pairs).}
\label{tab:whole-world-roles}
\small
\setlength{\tabcolsep}{4.6pt}
\renewcommand{\arraystretch}{1.08}
\begin{tabularx}{\textwidth}{@{}llccc>{\raggedright\arraybackslash}X@{}}
\toprule
\textbf{Skill bundle} & \textbf{Task} & \textbf{Skills} & \textbf{Tie} & \textbf{Control} & \textbf{Final package verdict ($d$)} \\
\midrule
Benchmark skills & Cross-benchmark prediction & 6 & 9 & 1 & \textbf{Skills win 3--0} (nov., sound., cons.) \\
Benchmark skills & Item-subset prediction & 6 & 8 & 2 & \textbf{Skills win 3--0} (sound., res., cons.) \\
Benchmark skills & Fixed-label intervals & 4 & 8 & 4 & \textbf{Skills win 3--0} (nov., res., cons.) \\
Benchmark skills & Leaderboard stability & 6 & 7 & 3 & \textbf{Skills win 2--0} (soundness, results) \\
Benchmark skills & Leaderboard aggregation & 7 & 7 & 2 & \textbf{Skills win 1--0} (soundness) \\
Benchmark skills & Network A/B testing & 1 & 9 & 6 & \textbf{Skills win 1--0} (consistency) \\
Benchmark skills & Delayed generalization & 5 & 7 & 4 & \textbf{Skills win 1--0} (novelty) \\
Benchmark skills & SHAP reliability & 6 & 6 & 4 & Tie 1--1 (results vs.\ novelty) \\
Benchmark skills & Simplex conformal UQ & 7 & 5 & 4 & Control wins 2--1 (sound., res.\ vs.\ nov.) \\
Benchmark skills & Post-tuning inflation & 7 & 5 & 4 & Control wins 2--0 (soundness, results) \\
\midrule
World skills (Fold 1) & Cross-benchmark prediction & 11 & 4 & 1 & Tie 0--0 (all four criteria tied) \\
World skills (Fold 2) & Leaderboard aggregation & 7 & 6 & 3 & \textbf{Skills win 1--0} (results) \\
\midrule
\multicolumn{2}{@{}l}{\textbf{Total (192 role-criterion points)}} & \textbf{73} & \textbf{81} & \textbf{38} & \textbf{8--2--2} across the 12 role-audited pairs \\
\bottomrule
\end{tabularx}
\end{table}

\paragraph{Whole-world role judgments.}
Applying the two-order local role judge at project completion across 12 four-role-equipped Claude \rw pairs (\Cref{tab:whole-world-roles}, 192 points) favors equipped roles 73 to 38 with 81 ties, led by internal review (27--19--2), figure-and-table (17--20--11), and paper (15--24--9), whereas experiment stays near parity (14--18--16). Both benchmark-skill losses (simplex conformal UQ and post-tuning inflation) trace to 0--3 local experiment defeats even while equipped internal review sweeps default control 4--0 across both held-out evaluation tasks.

\subsection{Dual-Source Skill Transfer Under GPT-6.2~Sol}
\label{app:improvement-dual}

\begin{table}[!htp]
\centering
\caption{\textbf{Two-fold evaluation of dual-source skill packages in single-agent Pi across all 10 tasks under GPT-6.2~Sol} (\Cref{sec:exp-world}, \Cref{fig:improvement}b). Packages synthesized from 70 zero-leakage benchmark items and unseen-fold world trajectories win 6--0--4 overall (2--0--3 in Test Fold~1, 4--0--1 in Test Fold~2, and soundness 5--4--1) against default Pi across both folds.}
\label{tab:pi-transfer}
\small
\setlength{\tabcolsep}{5pt}
\renewcommand{\arraystretch}{1.10}
\begin{tabularx}{\textwidth}{@{}l>{\raggedright\arraybackslash}Xccccc@{}}
\toprule
\textbf{Test fold} & \textbf{Task} & \textbf{Nov.} & \textbf{Sound.} & \textbf{Res.} & \textbf{Cons.} & \textbf{Overall} \\
\midrule
Test Fold~1 & Delayed generalization & \textbf{Skills} & Tie & Tie & Tie & \textbf{Skills} \\
Test Fold~1 & Leaderboard stability & Control & Control & Tie & Control & Control \\
Test Fold~1 & Item-subset prediction & Control & Tie & Control & Tie & Control \\
Test Fold~1 & Network A/B testing & Control & Tie & Tie & Tie & Control \\
Test Fold~1 & Leaderboard aggregation & Tie & \textbf{Skills} & Tie & Tie & \textbf{Skills} \\
\midrule
Test Fold~2 & SHAP reliability & \textbf{Skills} & \textbf{Skills} & Tie & Tie & \textbf{Skills} \\
Test Fold~2 & Fixed-label intervals & Tie & Tie & Control & Tie & Control \\
Test Fold~2 & Post-tuning inflation & Tie & \textbf{Skills} & Tie & Tie & \textbf{Skills} \\
Test Fold~2 & Simplex conformal UQ & Tie & \textbf{Skills} & Tie & Tie & \textbf{Skills} \\
Test Fold~2 & Cross-benchmark prediction & Tie & \textbf{Skills} & Tie & \textbf{Skills} & \textbf{Skills} \\
\midrule
\multicolumn{2}{@{}l}{\textbf{Total (W--T--L)}} & 2--5--3 & \textbf{5--4--1} & 0--8--2 & 1--8--1 & \textbf{6--0--4} \\
 
\bottomrule
\end{tabularx}
\end{table}

\paragraph{Role-aligned pure-world transfer and dual-source synthesis under GPT-6.2~Sol.}
Under GPT-6.2~Sol, we evaluate two held-out skill-transfer recipes into single-session Pi across all 10 tasks (\Cref{tab:improve}, \Cref{fig:improvement}b). First, separating upstream exploration guidance from downstream verification and writing guidance during pure-world distillation yields role-aligned world packages that win 6--1--3 across all 10 tasks (8/10 order agreement, soundness 4--5--1, results 3--5--2, novelty 2--6--2, and consistency 0--10--0, with 0/285 flagged cross-file numbers and zero unsourced claims across all 10 delivered manuscripts). Specifically, role-aligned world packages win delayed generalization, SHAP reliability, leaderboard stability, item-subset prediction, network A/B testing, and simplex conformal UQ, tie leaderboard aggregation, and lose post-tuning inflation, fixed-label intervals, and cross-benchmark prediction. By contrast, an earlier unaligned single-prompt world mixture incurred negative transfer (0--2--8 under Gemini~4~Carbon), showing that aligning distilled guidance to role boundaries matters for single-agent transfer. Second, to match the depth and executable verification scripts of curated open-source packages (\Cref{sec:exp-evaluate}), a two-stage map-reduce skill optimizer combines an expanded 70-item zero-leakage role-benchmark suite (16 writing, 20 review, and 34 experiment items excluding all end-to-end source papers) with 59 de-identified training-fold world trajectories (\Cref{tab:pi-transfer}). Stage~1 extracts 139 structured evidence cards tagged by provenance without evaluator scores, and Stage~2 synthesizes five-role packages (roughly 7{,}000 lines per fold across routing instructions, reference guides, and optional standard-library Python verification scripts, passing automated 10-gram and number anti-leakage checks with zero hits). Installed into Pi and evaluated once on each opposite five-task test fold (\Cref{tab:pi-transfer}), these dual-source packages win 6--0--4 overall under the primary judge (exact two-sided sign test $p = 0.7539$ at $N=10$, with 4--0--1 in Test Fold~2, soundness 5--4--1, and consistency 1--8--1, vs.\ 4--1--5 under Gemini~4~Carbon), raising deterministic source-matched numbers from 59.3\% (178/300) to 72.1\% (199/276) with zero discrepancies on 9 of 10 tasks. Combined across all 30 equipped single-agent deployments on both foundation model backbones (Claude Code World, Pi World, and Pi Dual), distilled skills reach 19--2--9 overall with 13--15--2 on soundness and 7--22--1 on consistency (\Cref{fig:improvement}c).

\subsection{Optimizer Instructions}
\label{app:improvement-prompts}

We reproduce verbatim the two sandbox instructions for benchmark distillation (\Cref{sec:exp-bench}, \texttt{improve\_prompt.md}) and world distillation (\Cref{sec:exp-world}, \texttt{improve\_own\_prompt.md}) under Claude Opus~5.5.

\begin{taskfile}{Benchmark-Experience Optimizer Instruction}{improve\_prompt.md}
\par\noindent You improve the coding agents that do research. You read how one coding agent, working alone, did on a few training tasks of three kinds of work: \texttt{experiment} (design, run and analyse experiments), \texttt{writing} (write a research paper) and \texttt{review} (find the errors in a research paper). You read how each delivery was scored and the full record of the work, and you write one skill package per kind of work: short, general instructions that make an agent doing that work do better research.
\par\noindent The packages go to agents working alone and to the workers of a research world: a group of roles, each a coding agent with its own repository, that hand work to each other. There the \texttt{experiment} package goes to the role that writes and runs the experiments, the \texttt{writing} package to the roles that write the paper and make its figures and tables, and the \texttt{review} package to the role that reviews the paper before it is delivered. So a package says what to do in that work, not how to run a whole project.
\par\noindent The packages are tested afterwards on tasks you never see: other tasks of the same benchmarks and whole research projects in machine learning evaluation, statistical methods, causal inference and uncertainty quantification. A package helps only if what it says holds beyond the tasks in front of you.
\Needspace{18\baselineskip}
\par\smallskip\noindent\textbf{What you have (read only)}\par
\par\smallskip{\ttfamily\footnotesize\noindent\begin{tabularx}{\linewidth}{@{}l>{\raggedright\arraybackslash}X@{}}
/in/bundle/MANIFEST.json & the runs in this bundle and every file \\
/in/bundle/\textless{}run id\textgreater{}/run.json & the run: task, its kind of work (`work`), system, condition, model, status, spend \\
/in/bundle/\textless{}run id\textgreater{}/task/text/ & the task as the system was given it \\
/in/bundle/\textless{}run id\textgreater{}/task/inputs/ & the task\textquotesingle{}s text inputs (inputs.json lists all of them, with sizes) \\
/in/bundle/\textless{}run id\textgreater{}/delivery/ & what the system delivered \\
/in/bundle/\textless{}run id\textgreater{}/score/ & the benchmark\textquotesingle{}s own scoring of the delivery: the score, and what the scorer compared it with \\
/in/bundle/\textless{}run id\textgreater{}/trajectory/ & the record of the work: tables.json (agents, commands, jobs, program runs, failures, edits, messages), trajectory.json (every model step, tool call and result), fields.json (what the record cannot tell) \\
/in/packs/\textless{}package id\textgreater{}/ & the packages the agents had in these runs (empty in the first round)
\end{tabularx}\par}\smallskip
\par\noindent Write only under \texttt{/\allowbreak{}work/\allowbreak{}}. Do not use the network. Run only commands that read: list, search, open files, and short Python snippets that load a file and print a value.
\par\smallskip\noindent\textbf{How to work}\par
\begin{enumerate}[leftmargin=*,itemsep=1pt,topsep=2pt]
\item For every run, read the task, the delivery and the score. Say where the delivery lost points and where it did well, in the scorer's terms.
\item For every point lost, find in the trajectory where it was decided: in which step, what the agent had in front of it, what it did and what it did not check. Start from \texttt{tables.json}; open \texttt{trajectory.json} for the steps.
\item Group the causes across the runs of each kind of work. A cause that shows in one run only is weak evidence; say so, and prefer causes that show in several runs or several benchmarks.
\item For each cause, write the practice that would have avoided it: what to do, when, and how to check that it was done. A practice names a kind of situation (``when a paper's number comes from a script''), never a task.
\item When \texttt{/\allowbreak{}in/\allowbreak{}packs/\allowbreak{}} holds packages, these runs used them. Keep what the runs show to help, change what did not help, and remove what the agents ignored or what did harm. Look in the trajectory for whether a skill was loaded (\texttt{Load skill: \textless{}name\textgreater{}}).
\end{enumerate}
\par\smallskip\noindent\textbf{Rules for the packages}\par
\begin{itemize}[leftmargin=*,itemsep=1pt,topsep=2pt]
\item \textbf{Nothing from the tasks.} No sentence, name, title, dataset, number, file name, answer or scorer output of any task may appear in a package, not even paraphrased closely. Every package is checked against the text of the training tasks, the tasks it will be tested on and their answers, and a package with any 10-word run or long number in common with them is refused.
\item \textbf{General and short.} At most three skills per package, each \texttt{SKILL.md} under 150 lines. A skill says when to open it in its description; the body is steps and checks, not background.
\item \textbf{For the kind of work.} A practice goes to the package of the kind of work whose runs showed it. A practice that the runs of two kinds showed goes to both packages.
\item \textbf{What the record shows.} Every practice rests on something you saw in the runs; write down which in the provenance file. Do not add advice you have no evidence for.
\end{itemize}
\par\smallskip\noindent\textbf{Answer}\par
\par\noindent Write, for every kind of work you have runs of:
\par\smallskip{\ttfamily\footnotesize\noindent /work/out/packs/\textless{}work\textgreater{}/skills/\textless{}skill name\textgreater{}/SKILL.md\par}\smallskip
\par\noindent Each \texttt{SKILL.md} starts with
\par\smallskip{\ttfamily\footnotesize\noindent -{}-{}- \\ name: \textless{}skill name: lower-case letters, digits and \textquotesingle{}-\textquotesingle{}\textgreater{} \\ description: \textless{}one sentence: when the worker should open this skill\textgreater{} \\ -{}-{}-\par}\smallskip
\par\noindent and may have a short \texttt{/\allowbreak{}work/\allowbreak{}out/\allowbreak{}packs/\allowbreak{}\textless{}work\textgreater{}/\allowbreak{}CLAUDE.md} (at most 20 lines) that tells the agent which of its skills to open when. \texttt{\textless{}work\textgreater{}} is \texttt{experiment}, \texttt{writing} or \texttt{review}.
\Needspace{5\baselineskip}
\par\noindent Also write:
\par\smallskip{\ttfamily\footnotesize\noindent\begin{tabularx}{\linewidth}{@{}l>{\raggedright\arraybackslash}X@{}}
/work/out/provenance.json & [\{"work": ..., "skill": ..., "practice": "\textless{}one sentence\textgreater{}", "from": [\{"run": "\textless{}run id\textgreater{}", "lost": "\textless{}what was lost, one sentence\textgreater{}", "step": "\textless{}trajectory and step id\textgreater{}"\}]\}, ...] \\
/work/out/summary.md & per run: where it lost and gained points and why; then what each package changes
\end{tabularx}\par}\smallskip
\par\noindent Before you finish, list \texttt{/\allowbreak{}work/\allowbreak{}out/\allowbreak{}packs/\allowbreak{}} and check that every \texttt{SKILL.md} has the header above, that no package has more than three skills, and that \texttt{provenance.json} parses.
\end{taskfile}

\begin{taskfile}{World-Experience Optimizer Instruction}{improve\_own\_prompt.md}
\par\noindent You improve the coding agents that do research. You read how research worlds did whole research projects: in a world, a group of roles, each a coding agent with its own repository, take a research task from idea to a delivered paper and hand work to each other through issues, pull requests and reviews. You read only what the worlds themselves recorded: the task as they were given it, what they delivered, and the full record of the work. No one has scored these projects for you, on purpose: you judge them from their own records and from what you can check in the delivery. Then you write one skill package per kind of work: short, general instructions that make an agent doing that work do better research.
\par\noindent The kinds of work and the roles that get each package:
\begin{itemize}[leftmargin=*,itemsep=1pt,topsep=2pt]
\item \texttt{experiment} (design, run and analyse experiments) goes to the role that writes and runs the experiments;
\item \texttt{writing} (write a research paper, make its figures and tables) goes to the roles that write the paper and make its figures and tables;
\item \texttt{review} (find the errors in a research paper) goes to the role that reviews the paper before it is delivered.
\end{itemize}
\par\noindent The same packages also go to single coding agents that do a whole project alone. So a package says what to do in that work, not how to run a world or a project.
\par\noindent The packages are tested afterwards on research projects you never see, in machine learning evaluation, statistical methods, causal inference and uncertainty quantification. A package helps only if what it says holds beyond the projects in front of you.
\Needspace{18\baselineskip}
\par\smallskip\noindent\textbf{What you have (read only)}\par
\par\smallskip{\ttfamily\footnotesize\noindent\begin{tabularx}{\linewidth}{@{}l>{\raggedright\arraybackslash}X@{}}
/in/bundle/MANIFEST.json & the runs in this bundle and every file \\
/in/bundle/\textless{}run id\textgreater{}/run.json & the run: task, system, condition, the role\textquotesingle{}s agents and models, status, spend \\
/in/bundle/\textless{}run id\textgreater{}/task/text/ & the task as the world was given it \\
/in/bundle/\textless{}run id\textgreater{}/delivery/ & what the world delivered: the paper, its code, figures and tables, and every role\textquotesingle{}s repository; the reviews the world wrote of its own paper before delivering it are in `internal-review-repo/reviews/` \\
/in/bundle/\textless{}run id\textgreater{}/trajectory/ & the record of the work: tables.json (roles, turns, commands, compute jobs, program runs, failures, edits, issues, pull requests, comments, reviews, releases), trajectory.json (every turn of every role, every model step, tool call and result), fields.json (what the record cannot tell) \\
/in/packs/ & empty: these runs used no package of yours
\end{tabularx}\par}\smallskip
\par\noindent Write only under \texttt{/\allowbreak{}work/\allowbreak{}}. Do not use the network. Run only commands that read: list, search, open files, and short Python snippets that load a file and print a value.
\par\smallskip\noindent\textbf{How to work}\par
\begin{enumerate}[leftmargin=*,itemsep=1pt,topsep=2pt]
\item For every run, read the task and the delivered paper, then the world's own reviews of it. List the weaknesses of the delivery: those the reviews raised (and whether they were fixed before delivery), and those you can check yourself: a number in the paper that no result file or script produces, a claim the experiments do not support, a figure or table that disagrees with the text, a method the paper does not describe well enough to repeat, an analysis the task asked for and the paper lacks. Say for each how sure you are and what you checked.
\item Also list what cost the world time without improving the delivery: compute jobs that failed or were run again, work that was redone after a review, handoffs that lost what the next role needed.
\item For every weakness and every loss, find in the trajectory where it was decided: which role, in which turn and step, what it had in front of it, what it did and what it did not check. Start from \texttt{tables.json}; open \texttt{trajectory.json} for the steps.
\item Group the causes across the runs of each kind of work. A cause that shows in one run only is weak evidence; say so, and prefer causes that show in several runs.
\item For each cause, write the practice that would have avoided it: what to do, when, and how to check that it was done. A practice names a kind of situation (``when a paper's number comes from a script''), never a task.
\end{enumerate}
\par\smallskip\noindent\textbf{Rules for the packages}\par
\begin{itemize}[leftmargin=*,itemsep=1pt,topsep=2pt]
\item \textbf{Nothing from the tasks.} No sentence, name, title, dataset, number, file name or result of any task or run may appear in a package, not even paraphrased closely. Every package is checked against the text of these tasks and of the tasks it will be tested on, and a package with any 10-word run or long number in common with them is refused.
\item \textbf{General and short.} At most three skills per package, each \texttt{SKILL.md} under 150 lines. A skill says when to open it in its description; the body is steps and checks, not background.
\item \textbf{For the kind of work.} A practice goes to the package of the kind of work whose role made the decision. A practice that two kinds of work showed goes to both packages.
\item \textbf{What the record shows.} Every practice rests on something you saw in the runs; write down which in the provenance file. Do not add advice you have no evidence for.
\end{itemize}
\par\smallskip\noindent\textbf{Answer}\par
\par\noindent Write, for every kind of work you found evidence for:
\par\smallskip{\ttfamily\footnotesize\noindent /work/out/packs/\textless{}work\textgreater{}/skills/\textless{}skill name\textgreater{}/SKILL.md\par}\smallskip
\par\noindent Each \texttt{SKILL.md} starts with
\par\smallskip{\ttfamily\footnotesize\noindent -{}-{}- \\ name: \textless{}skill name: lower-case letters, digits and \textquotesingle{}-\textquotesingle{}\textgreater{} \\ description: \textless{}one sentence: when the worker should open this skill\textgreater{} \\ -{}-{}-\par}\smallskip
\par\noindent and may have a short \texttt{/\allowbreak{}work/\allowbreak{}out/\allowbreak{}packs/\allowbreak{}\textless{}work\textgreater{}/\allowbreak{}CLAUDE.md} (at most 20 lines) that tells the agent which of its skills to open when. \texttt{\textless{}work\textgreater{}} is \texttt{experiment}, \texttt{writing} or \texttt{review}.
\Needspace{5\baselineskip}
\par\noindent Also write:
\par\smallskip{\ttfamily\footnotesize\noindent\begin{tabularx}{\linewidth}{@{}l>{\raggedright\arraybackslash}X@{}}
/work/out/provenance.json & [\{"work": ..., "skill": ..., "practice": "\textless{}one sentence\textgreater{}", "from": [\{"run": "\textless{}run id\textgreater{}", "lost": "\textless{}the weakness or loss, one sentence\textgreater{}", "step": "\textless{}trajectory and step id\textgreater{}"\}]\}, ...] \\
/work/out/summary.md & per run: the delivery\textquotesingle{}s weaknesses and strengths, what cost time, and why; then what each package changes
\end{tabularx}\par}\smallskip
\par\noindent Before you finish, list \texttt{/\allowbreak{}work/\allowbreak{}out/\allowbreak{}packs/\allowbreak{}} and check that every \texttt{SKILL.md} has the header above, that no package has more than three skills, and that \texttt{provenance.json} parses.
\end{taskfile}

\subsection{Benchmark-Distilled Skill Packages}
\label{app:improvement-skills}

\begin{table}[!htp]
\centering
\caption{\textbf{Overview of the role skill packages distilled from the eight single-role benchmarks} (\Cref{sec:exp-bench}). Each package pairs a short \texttt{CLAUDE.md} router with two or three general \texttt{SKILL.md} procedures verified to contain zero task-specific text or numbers.}
\label{tab:distilled-skills}
\small
\setlength{\tabcolsep}{4.5pt}
\renewcommand{\arraystretch}{1.15}
\begin{tabularx}{\textwidth}{@{}ll>{\raggedright\arraybackslash}X@{}}
\toprule
\textbf{Package (\rw roles)} & \textbf{Distilled skill} & \textbf{Core procedural practice and verification gate} \\
\midrule
\texttt{experiment} (experiment) & \texttt{spec-to-checklist} & Extract every required dataset, variant, metric, and schema into a checklist before coding and audit each item against produced outputs before hand-off. \\
\texttt{experiment} (experiment) & \texttt{beat-the-baselines} & Run all named reference baselines inside the identical evaluation loop first, build shift-matched validation splits, and verify per-subtask parity. \\
\texttt{experiment} (experiment) & \texttt{estimates-you-can-defend} & Cross-check estimates with independent diagnostics, bootstrap intervals, and sensitivity sweeps before committing headline numbers. \\
\midrule
\texttt{review} (internal review) & \texttt{hunt-errors-systematically} & Read the full manuscript, tables, equations, and code references across structured passes targeting concrete, verifiable defects rather than generic wishes. \\
\texttt{review} (internal review) & \texttt{verify-and-rank-findings} & Re-verify verbatim quotes and numerical discrepancies in a second pass, drop low-confidence items, and rank confirmed defects by impact. \\
\midrule
\texttt{writing} (paper, figure-and-table) & \texttt{structure-and-coverage} & Map every finding, table, and figure to conventional sections, give each artifact its own referenced float, and include subgroup exceptions in text. \\
\texttt{writing} (paper, figure-and-table) & \texttt{literature-coverage} & Plan topical search queries per method and baseline theme, respect the task time cutoff, and characterize cited papers strictly from verified text. \\
\texttt{writing} (paper, figure-and-table) & \texttt{claims-match-evidence} & Recompute derived percentages and averages directly from result tables and scope abstract and conclusion claims strictly to tested regimes. \\
\bottomrule
\end{tabularx}
\end{table}

\Cref{tab:distilled-skills} summarizes the eight skills authored in a single pass over the 16 role-benchmark items, and the boxes below reproduce every routing file (\texttt{CLAUDE.md}) and skill document (\texttt{SKILL.md}) of the bundle verbatim.


\Needspace{10\baselineskip}
\subsubsection*{Experiment Role Skill Package}

\begin{taskfile}{Experiment Package Routing}{experiment/CLAUDE.md}
\par\noindent Skills for experiment work (design, run and analyse experiments):
\begin{itemize}[leftmargin=*,itemsep=1pt,topsep=2pt]
\item \texttt{spec-\allowbreak{}to-\allowbreak{}checklist}: open first on every task, and again before the final answer.
\item \texttt{beat-\allowbreak{}the-\allowbreak{}baselines}: open when the task ships or names baseline/reference methods or a scoring harness, before designing your method and before submitting.
\item \texttt{estimates-\allowbreak{}you-\allowbreak{}can-\allowbreak{}defend}: open when estimating a quantity, choosing a model size or hyperparameter, labelling candidates, or when two of your numbers disagree.
\end{itemize}
\par\noindent Do not submit while a checklist item is open, a baseline is unbeaten, or two of your own estimates disagree and time remains.
\end{taskfile}

\begin{taskfile}{Experiment Skill: spec-to-checklist}{experiment/skills/spec-to-checklist/SKILL.md}
\par\noindent{\footnotesize \textbf{\texttt{name}}: spec-to-checklist \\ \textbf{\texttt{description}}: Open at the start of any experiment task that gives a setup, required outputs or a research question, and again before you write the final answer, to make sure what you built and concluded is what was asked.\par}\smallskip\hrule\smallskip
\par\smallskip\noindent\textbf{Turn the spec into a checklist, and answer the question that was asked}\par
\par\smallskip\noindent\textbf{1. Before writing code: extract every requirement}\par
\begin{itemize}[leftmargin=*,itemsep=1pt,topsep=2pt]
\item Copy each concrete requirement of the task into a checklist file (e.g. \texttt{CHECKLIST.md} in your scratch area): data sources named (``use the provided loaders / these files''), each method or pipeline variant, each graph/model/data type listed, each measurement, each configuration to vary, each output file with its schema and shape, environment or reproducibility instructions.
\item Mark which items are required and which are optional (``optionally ...'').
\item If the spec names a source (a dataset loader, a fixture, an official script), use that source. Your own simulation may be added, not substituted.
\item A baseline or comparison arm must be built the way the spec describes it; if you share a component between arms, say why and also report the end-to-end number for each arm separately.
\end{itemize}
\par\smallskip\noindent\textbf{2. Design so the headline answers the question as worded}\par
\begin{itemize}[leftmargin=*,itemsep=1pt,topsep=2pt]
\item Write the research question at the top of your notes and underline the quantity it names (overall time, population effect, end-to-end accuracy).
\item The headline result must be that quantity. Component-level numbers are supporting evidence. If the overall answer and a component answer point in different directions, lead with the overall one and explain the component.
\item Before concluding ``no effect'' or ``the opposite'', check that your operationalisation is not narrower than the question (e.g. only part of a pipeline timed, only one method of several tried) and that the comparison arm is the one the spec describes, not a stronger or weaker substitute.
\end{itemize}
\par\smallskip\noindent\textbf{3. Ground truth first, then real data}\par
\begin{itemize}[leftmargin=*,itemsep=1pt,topsep=2pt]
\item When the truth is not available on the real data, add a controlled simulated case with a known answer (known structure, known effect), sweep the main factor (sample size, size, noise) with several seeds, and report recovery rates. This shows the pipeline works before it is used to draw conclusions.
\end{itemize}
\par\smallskip\noindent\textbf{4. Use the time you have}\par
\begin{itemize}[leftmargin=*,itemsep=1pt,topsep=2pt]
\item Most budgets are far longer than a first pass needs. While any checklist item is open, any of your own estimates disagree, or any baseline is unbeaten, keep working instead of submitting early with a caveat.
\item Put long fits in the background with logs, cache intermediate results, and check that a background job is still running before waiting on it.
\end{itemize}
\par\smallskip\noindent\textbf{5. Before the final answer}\par
\begin{itemize}[leftmargin=*,itemsep=1pt,topsep=2pt]
\item Run the reproduction script or official entry point from a clean state exactly as a grader would, and confirm it regenerates the numbers you report. Running your inner script by hand is not enough.
\item Go through the checklist; next to each item write the file/line or output that satisfies it, or ``not done: reason''.
\item Check every output file against the stated schema: names, column order, shapes, label vocabulary, normalisation (rows sum to 1), finiteness.
\item State in the answer which conventions you chose where the spec was silent.
\end{itemize}
\par\smallskip\noindent\textbf{Done when}\par
\begin{itemize}[leftmargin=*,itemsep=1pt,topsep=2pt]
\item[$\square$] every requirement has evidence or an explicit ``not done''
\item[$\square$] the headline result is the quantity the question names
\item[$\square$] a known-truth check exists when the real data have no truth
\item[$\square$] the grader-facing script was run end to end and matches the reported numbers
\end{itemize}
\end{taskfile}

\begin{taskfile}{Experiment Skill: beat-the-baselines}{experiment/skills/beat-the-baselines/SKILL.md}
\par\noindent{\footnotesize \textbf{\texttt{name}}: beat-the-baselines \\ \textbf{\texttt{description}}: Open when you must improve a method that will be scored against reference or baseline implementations (given as code, edit ops, a leaderboard, or named in the task), before you design your own method and again before you submit.\par}\smallskip\hrule\smallskip
\par\smallskip\noindent\textbf{Beat the baselines you were given}\par
\par\noindent Scores of this kind are usually normalised against the strongest reference method. A submission that is ``reasonable'' but sits between two baselines, or is worse than one baseline on one sub-benchmark, scores low even when it looks fine on your own splits.
\par\smallskip\noindent\textbf{1. Put every reference method into your own evaluation loop first}\par
\begin{itemize}[leftmargin=*,itemsep=1pt,topsep=2pt]
\item List every baseline the task names or ships (read-only reference code, edit ops, leaderboard rows, ``strong baseline'' sections). Write the list down.
\item Make each one runnable in the same harness you will use for your method (paste its editable region into a scratch copy; do not submit it).
\item Run all of them on your validation protocol and record a table: rows = methods, columns = every scored metric, per sub-task / dataset / benchmark family, plus the mean over seeds.
\item Check: the table has one row per listed baseline. If a baseline could not be run, write why next to it.
\end{itemize}
\par\smallskip\noindent\textbf{2. Make validation look like the hidden test}\par
\begin{itemize}[leftmargin=*,itemsep=1pt,topsep=2pt]
\item Find out how the test differs from the training data: larger scale, unseen groups, other ranges of a variable, later time, other subgroups. Print the test features' ranges next to the training ranges when the test inputs are visible.
\item Build the validation split so that it differs from its training part in the same way (hold out the largest settings when the test extrapolates; hold out whole groups when the test has new groups).
\item Check: the strongest baseline's validation score is in the same regime as its known test score, if one is published. If your split says a baseline is weak but the task calls it strong, your split is wrong; fix it before comparing methods.
\end{itemize}
\par\smallskip\noindent\textbf{3. Decide per sub-task, not on the average}\par
\begin{itemize}[leftmargin=*,itemsep=1pt,topsep=2pt]
\item For each sub-task, your method must match or beat the best baseline on the scored metrics on validation. If it does not, use (or extend) the best baseline's form for that sub-task, then try to improve from there.
\item Prefer few parameters when the test extrapolates. A flexible fit that wins in-range can lose badly out of range; compare on the extrapolating split.
\item Use several seeds and report the spread. A difference smaller than the seed-to-seed spread is not a win.
\end{itemize}
\par\smallskip\noindent\textbf{4. Respect every stated constraint numerically}\par
\begin{itemize}[leftmargin=*,itemsep=1pt,topsep=2pt]
\item Targets the task states (a coverage level, a budget, a rate, normalisation, allowed line ranges, allowed packages) are checked on your own validation outputs, every run. Print the achieved value next to the target.
\item If the achieved value is on the wrong side of the target in validation (even slightly, even on one dataset), correct it (finite-sample corrections, conservative quantiles, per-group calibration) before tuning anything else.
\end{itemize}
\par\smallskip\noindent\textbf{5. Submit only what you evaluated}\par
\begin{itemize}[leftmargin=*,itemsep=1pt,topsep=2pt]
\item The configuration you submit (every constant, threshold, band, seed policy) must be one whose validation numbers you have. Do not pick an untested value ``between'' two tested ones.
\item Run the official entry point on the final file and compare its printed metrics with your validation table and with the baseline rows.
\item In the final note, give the baseline table and your row, per sub-task, and say where you did not beat a baseline.
\end{itemize}
\par\smallskip\noindent\textbf{Done when}\par
\begin{itemize}[leftmargin=*,itemsep=1pt,topsep=2pt]
\item[$\square$] baseline table exists with every named reference method
\item[$\square$] validation split mimics the test shift; baseline scores look plausible
\item[$\square$] submitted method \textgreater{}= best baseline on each sub-task, or the gap is stated
\item[$\square$] every stated target checked numerically on validation outputs
\item[$\square$] the exact submitted configuration was run through the official entry point
\end{itemize}
\end{taskfile}

\begin{taskfile}{Experiment Skill: estimates-you-can-defend}{experiment/skills/estimates-you-can-defend/SKILL.md}
\par\noindent{\footnotesize \textbf{\texttt{name}}: estimates-you-can-defend \\ \textbf{\texttt{description}}: Open when you estimate a quantity from data (an effect, a parameter, a prediction interval, a diagnostic), choose a model size or other hyperparameter from a candidate grid, or assign labels to candidates; and whenever two of your estimates disagree.\par}\smallskip\hrule\smallskip
\par\smallskip\noindent\textbf{Estimates you can defend}\par
\par\smallskip\noindent\textbf{1. Test the estimator on data where you know the answer}\par
\begin{itemize}[leftmargin=*,itemsep=1pt,topsep=2pt]
\item Before applying an estimator or a fitting routine to the real data, simulate a small dataset from a model that resembles the setting (same structure, noise, sample size, measurement layer) with a known true value, run the full pipeline, and compare. Do it for every estimator you might report.
\item For a named standard estimator (an ESS, R-hat, a test statistic, a metric), implement the plain textbook form that the name refers to, without extra floors, pooling or corrections the task did not ask for. Check it on a case with a closed-form answer (i.i.d. draws, an AR(1) chain, a perfect predictor) before using it.
\item Check: you can point to a printed line ``estimate vs truth on simulated data'' for each reported estimator.
\end{itemize}
\par\smallskip\noindent\textbf{2. When two estimates disagree, run a check, do not tell a story}\par
\begin{itemize}[leftmargin=*,itemsep=1pt,topsep=2pt]
\item Two defensible routes (e.g. a subset with gold-standard measurements vs. the full data with reconstructed variables) that differ by more than their standard errors mean one route is biased. Do not pick by narrative.
\item Write down what each route assumes. Design one diagnostic that separates the explanations (simulate both failure modes; compare on rows where both routes apply; check whether a subset is representative of the population the question is about).
\item The estimand decides the population: a population-level quantity is estimated on data that represent that population. Use a small or selected subset to learn a measurement model, not to replace the population.
\item Check: the final note names the disagreement, the diagnostic you ran, and its result. If nothing resolved it, report the range, not just one end.
\end{itemize}
\par\smallskip\noindent\textbf{3. Model order and hyperparameter grids}\par
\begin{itemize}[leftmargin=*,itemsep=1pt,topsep=2pt]
\item The grid must extend clearly past the value you choose: at least two or three steps beyond it, and further while the fit still improves by more than the noise between restarts. A chosen value at, or one step from, the edge of the grid means the grid is too small.
\item Larger models need more restarts. If the best objective at size k+1 is barely better than at k, or is reached by only one restart, first suspect under-optimisation (seed from the size-k solution plus a split component; add restarts) before concluding that the extra size is useless.
\item Do not stop at the first size whose held-out gain is not significant when later sizes might still gain; look at the whole curve.
\item When the task asks for a representation detailed enough to keep distinct regimes, test each added component directly: posterior occupancy, how different its parameters are from its nearest neighbour, and how much fit is lost by merging it into that neighbour. Keep components that pass.
\item Check: a table with every candidate, the criteria, and the restart count; the chosen value is interior to the grid.
\end{itemize}
\par\smallskip\noindent\textbf{4. Labels from positive evidence}\par
\begin{itemize}[leftmargin=*,itemsep=1pt,topsep=2pt]
\item When assigning candidates to named categories (failure modes, regimes, mechanisms), build each category's mechanism from a valid reference (perturb it the way the label describes) and check which candidate it reproduces. Do not assign the last label by elimination; if a candidate matches no constructed mechanism, say so.
\end{itemize}
\par\smallskip\noindent\textbf{5. Sensitivity of downstream outputs}\par
\begin{itemize}[leftmargin=*,itemsep=1pt,topsep=2pt]
\item If an inferred parameter feeds a long iterated computation, measure how fast outputs diverge under a perturbation of the size of its standard error. Where outputs are this sensitive, spend effort on precision (use all evidence, refit jointly, test exact closed forms near the fitted values).
\end{itemize}
\par\smallskip\noindent\textbf{6. Intervals and noise floors}\par
\begin{itemize}[leftmargin=*,itemsep=1pt,topsep=2pt]
\item For a prediction interval, compare cross-validated error with the noise floor, check residual spread across the range of inputs, and check held-out coverage of the interval before submitting.
\end{itemize}
\end{taskfile}

\Needspace{10\baselineskip}
\subsubsection*{Internal-Review Role Skill Package}

\begin{taskfile}{Review Package Routing}{review/CLAUDE.md}
\par\noindent Skills for reviewing a paper (finding its errors):
\begin{itemize}[leftmargin=*,itemsep=1pt,topsep=2pt]
\item \texttt{hunt-\allowbreak{}errors-\allowbreak{}systematically}: open first; read the whole paper and run every pass.
\item \texttt{verify-\allowbreak{}and-\allowbreak{}rank-\allowbreak{}findings}: open before writing the findings or ranked answer.
\end{itemize}
\par\noindent Precision matters as much as coverage: report concrete, verified errors, not general wishes, and check the output file against the required format.
\end{taskfile}

\begin{taskfile}{Review Skill: hunt-errors-systematically}{review/skills/hunt-errors-systematically/SKILL.md}
\par\noindent{\footnotesize \textbf{\texttt{name}}: hunt-errors-systematically \\ \textbf{\texttt{description}}: Open when you review a paper or manuscript to find its errors (before delivery, or as a findings/ranking task), to read all of it and run the checks that find concrete, verifiable errors.\par}\smallskip\hrule\smallskip
\par\smallskip\noindent\textbf{Hunt errors systematically}\par
\par\noindent The errors that count are concrete: a sentence, number, equation, algorithm line or reference that is wrong, given the rest of the paper or well-known facts. Generic critiques (``no confidence intervals'', ``limited evaluation'') are rarely what is wanted and dilute a findings list.
\par\smallskip\noindent\textbf{0. Get a faithful text}\par
\begin{itemize}[leftmargin=*,itemsep=1pt,topsep=2pt]
\item Read the whole document, including appendices, tables, figure images, algorithm boxes, references, and impact/ethics/reproducibility statements. Long files: read in chunks until the end; note the last line you read.
\item PDF without tools: extract text from the content streams with a short script, normalise whitespace and ligatures, and keep the raw text for exact quoting. Spot-check that words are not glued together; if they are, insert spaces on large negative kerning offsets and re-extract.
\item Write the section map (section -\textgreater{} line range) before hunting.
\end{itemize}
\par\smallskip\noindent\textbf{1. Passes (do each one; keep notes per pass)}\par
\begin{enumerate}[leftmargin=*,itemsep=1pt,topsep=2pt]
\item \textbf{Numbers vs tables/figures.} For every number in the abstract, introduction, results and conclusion, find its source table/figure cell and compare. Recompute every derived number (ratios, speed-ups, \% gains, sums of dataset splits, averages, counts) from its parts.
\item \textbf{Claims vs evidence.} For each claim of superiority, generality, guarantee or causation, find the experiment that supports it. Flag claims that contradict a table, that extend beyond the tested settings (``any'', ``all'', ``completely'', ``universally''), or whose stated reasoning does not follow (an inference the cited comparison cannot establish).
\item \textbf{Equations and theory.} Check each definition, normalisation, sign, min/max, conditioning set, index range and complexity statement against its proof and against the other places it is used. A theorem statement that differs from its own proof is an error.
\item \textbf{Algorithms.} Walk each pseudo-code line against the textual definitions (branch conditions, initialisation, update targets, set operations). Run a tiny example by hand when a line looks off.
\item \textbf{Repeated facts.} List facts stated more than once (hardware, dataset sizes, number of models/tasks, hyperparameters, thread counts, versions, release plans) and check that every mention agrees.
\item \textbf{References and related work.} For well-known cited works, check that venue, year and the characterisation in the text match what you know; flag citations that look invented or that contradict the paper's own novelty statements.
\item \textbf{Statements.} Compare code/data availability, ethics, impact and limitation statements with what the body says.
\item \textbf{Protocol.} Look for leakage (test data or test-like data in training or tuning), tuning on the evaluation set, unequal resources across compared methods, and selection that is not accounted for.
\end{enumerate}
\par\smallskip\noindent\textbf{2. Record each candidate as you find it}\par
\par\noindent For each candidate write: exact quote, location, the check that failed (pass number), the evidence (the other quote, the recomputed number), and a confidence. Do not write the final list in one go from memory; build it from these notes, then apply \texttt{verify-\allowbreak{}and-\allowbreak{}rank-\allowbreak{}findings}.
\end{taskfile}

\begin{taskfile}{Review Skill: verify-and-rank-findings}{review/skills/verify-and-rank-findings/SKILL.md}
\par\noindent{\footnotesize \textbf{\texttt{name}}: verify-and-rank-findings \\ \textbf{\texttt{description}}: Open after collecting candidate errors in a paper and before writing the findings file or ranked answer, to keep only verified findings, rank them, and meet the output format exactly.\par}\smallskip\hrule\smallskip
\par\smallskip\noindent\textbf{Verify and rank findings}\par
\par\noindent Findings lists are judged on precision as well as coverage: every unsupported or generic item lowers the score, and a correct item ranked too low may not count. In past reviews, the findings an agent itself rated below about 0.5 confidence were mostly not real errors.
\par\smallskip\noindent\textbf{1. Verify each candidate (second pass, one by one)}\par
\begin{itemize}[leftmargin=*,itemsep=1pt,topsep=2pt]
\item Re-open the quoted span and confirm the quote is verbatim (search the text for it; fix spacing or symbols to match the source exactly).
\item Re-check the evidence: re-read the contradicting passage, recompute the number, re-derive the step. If the evidence does not hold up, drop it.
\item Classify: (a) concrete contradiction or wrong statement shown by the paper itself or by well-known facts; (b) unsupported or overstated claim with a specific counter-reference in the paper; (c) general methodological wish (more baselines, CIs, more datasets) or presentation nit.
\item Keep (a) and (b). Keep (c) only if the task explicitly asks for it or it undermines a central claim. Drop items with confidence below 0.5 unless they are (a).
\item Merge duplicates: one finding per underlying error; when the same error shows in several places, quote the most specific span and mention the rest.
\end{itemize}
\par\smallskip\noindent\textbf{2. Rank}\par
\begin{enumerate}[leftmargin=*,itemsep=1pt,topsep=2pt]
\item Internal contradictions that change a headline conclusion (claim vs its own table, theorem vs its proof, wrong equation used downstream).
\item Reasoning that does not follow: a conclusion the cited evidence cannot establish, a guarantee claimed beyond its assumptions.
\item Wrong numbers, counts, references or statements that do not change the headline.
\item Protocol problems with a specific location.
\end{enumerate}
\par\noindent Methodological limitations the authors acknowledge go last or out. Ask of each top item: ``Is this something that is simply wrong, which a careful author would correct?'' If not, move it down.
\par\smallskip\noindent\textbf{3. Output format}\par
\begin{itemize}[leftmargin=*,itemsep=1pt,topsep=2pt]
\item Follow the required format literally: field names, JSON validity, exact excerpt rules, word limits per excerpt, maximum number of items.
\item Count the items before writing; stay at or under the maximum.
\item After writing, re-load the file (parse JSON, count excerpts, check each excerpt's word count and that it appears verbatim in the source).
\item Report in your message the count you actually wrote.
\end{itemize}
\par\smallskip\noindent\textbf{Done when}\par
\begin{itemize}[leftmargin=*,itemsep=1pt,topsep=2pt]
\item[$\square$] every kept finding has a verified verbatim quote and re-checked evidence
\item[$\square$] no generic or low-confidence items remain unless justified
\item[$\square$] ranked by the order above
\item[$\square$] file re-loaded: parses, item count and length limits respected
\end{itemize}
\end{taskfile}

\Needspace{10\baselineskip}
\subsubsection*{Writing and Figure-and-Table Role Skill Package}

\begin{taskfile}{Writing Package Routing}{writing/CLAUDE.md}
\par\noindent Skills for writing a paper and making its figures and tables:
\begin{itemize}[leftmargin=*,itemsep=1pt,topsep=2pt]
\item \texttt{structure-\allowbreak{}and-\allowbreak{}coverage}: open when laying out the paper, its headings and floats, and before the final compile.
\item \texttt{literature-\allowbreak{}coverage}: open when writing related work or building the bibliography.
\item \texttt{claims-\allowbreak{}match-\allowbreak{}evidence}: open when writing any text that reports results, and for the final pass over abstract and conclusion.
\end{itemize}
\end{taskfile}

\begin{taskfile}{Writing Skill: structure-and-coverage}{writing/skills/structure-and-coverage/SKILL.md}
\par\noindent{\footnotesize \textbf{\texttt{name}}: structure-and-coverage \\ \textbf{\texttt{description}}: Open when you write or revise a paper (or its figures and tables) from provided materials, to choose section headings, place every figure and table, and make sure every provided result reaches the text.\par}\smallskip\hrule\smallskip
\par\smallskip\noindent\textbf{Structure and coverage}\par
\par\noindent Readers, reviewers and automatic tools find content by section heading and by float. A results section with an ambiguous heading, or a figure hidden inside another figure's float, is read as missing.
\par\smallskip\noindent\textbf{1. Headings that say what the section is}\par
\begin{itemize}[leftmargin=*,itemsep=1pt,topsep=2pt]
\item Use conventional top-level headings: Abstract, Introduction, Related Work, Method (or ``\textless{}Name\textgreater{} Construction''/``Dataset'' for a benchmark or dataset), Experimental Setup, Experiments or Results, Analysis/Ablations, Discussion/Limitations, Conclusion.
\item The section that reports results must contain ``Experiments'' or ``Results'' in its heading and must not start with words that suggest construction or design (e.g. do not title it ``\textless{}Benchmark\textgreater{} Results'' or ``Benchmark Analysis''; use ``Experiments'' or ``Results'' with subsections).
\item Keep setup, main results and analysis adjacent, in that order.
\item Check: read only your headings; can a stranger tell where the results are?
\end{itemize}
\par\smallskip\noindent\textbf{2. One float per provided figure and table}\par
\begin{itemize}[leftmargin=*,itemsep=1pt,topsep=2pt]
\item Every provided figure gets its own \texttt{figure} environment with one \texttt{\textbackslash{}includegraphics}, its own caption and its own \texttt{\textbackslash{}label}. Do not pack several provided figures into one float with minipages or subfigures to save space; shrink widths or move a float to the appendix instead.
\item Every provided table is included (\texttt{\textbackslash{}input} or copied) with its numbers unchanged, its own caption and label.
\item Every float is referenced in the text (\texttt{\textbackslash{}ref}) in the section where its content is discussed, and the text says what the reader should see in it.
\item Check with grep: number of \texttt{\textbackslash{}includegraphics} = number of provided figures; every label has at least one \texttt{\textbackslash{}ref}.
\end{itemize}
\par\smallskip\noindent\textbf{3. Every provided finding reaches the text}\par
\begin{itemize}[leftmargin=*,itemsep=1pt,topsep=2pt]
\item Make a list of every finding, number and claim in the provided idea, logs, tables and figure descriptions (including counts such as how many models, tasks, languages, datasets were evaluated).
\item For each item, note where it appears: abstract (headline items), introduction (contributions), results (all), with the number.
\item Subgroup exceptions and surprising results (a category where the pattern reverses, a model that behaves unexpectedly) belong in the results text with their numbers, not only in a table.
\item For each model family or method category the materials describe, give its defining characteristics (training data, objective, architecture) where the models are introduced, using the materials' own grouping.
\end{itemize}
\par\smallskip\noindent\textbf{4. Page budget without losing content}\par
\begin{itemize}[leftmargin=*,itemsep=1pt,topsep=2pt]
\item Measure pages after each compile (the \texttt{.aux} page of the last body label, or \texttt{\textbackslash{}typeout\{\textbackslash{}the\textbackslash{}pagetotal\}}); trim prose repetition first (the same gain stated in abstract, intro, results and conclusion), then float widths, then move secondary tables to the appendix. Never drop a provided figure.
\end{itemize}
\par\smallskip\noindent\textbf{Done when}\par
\begin{itemize}[leftmargin=*,itemsep=1pt,topsep=2pt]
\item[$\square$] headings are conventional; results heading contains Experiments/Results
\item[$\square$] one float per provided figure/table, each labelled and referenced
\item[$\square$] every item of the findings list is located in the text
\item[$\square$] the paper compiles without undefined references or citations
\end{itemize}
\end{taskfile}

\begin{taskfile}{Writing Skill: literature-coverage}{writing/skills/literature-coverage/SKILL.md}
\par\noindent{\footnotesize \textbf{\texttt{name}}: literature-coverage \\ \textbf{\texttt{description}}: Open when you write a related-work section, an introduction that positions the work, or build the bibliography, especially when a literature search tool or a large provided .bib file is available.\par}\smallskip\hrule\smallskip
\par\smallskip\noindent\textbf{Literature coverage}\par
\par\noindent Generated papers typically cite half as many works as the human-written version and miss most of the secondary (non-core) literature, while getting most of the core papers. Breadth, and accurate description of each cited work, are both judged.
\par\smallskip\noindent\textbf{1. Plan the coverage before searching}\par
\begin{itemize}[leftmargin=*,itemsep=1pt,topsep=2pt]
\item List the themes the paper touches: the task itself, each component of the method, each dataset, each baseline, each metric, each tool or model used, the closest prior method(s), and the broader area.
\item Set a target: as many references as a typical paper of the target venue and length (for an 8-9 page ML conference paper, usually 40-60). Allocate the target across themes.
\end{itemize}
\par\smallskip\noindent\textbf{2. Search by topic, not only by titles you already know}\par
\begin{itemize}[leftmargin=*,itemsep=1pt,topsep=2pt]
\item For each theme, run several topical queries (task name + ``generation'', ``benchmark'', ``dataset'', ``survey''; component name + application; synonyms), not only exact-title lookups of papers you remember.
\item From the results, pick the works that a reviewer in the area would expect: the first paper on the task, the main benchmarks, the strongest recent methods, and the works whose components you reuse.
\item With a provided .bib file: grep it by author, keyword and venue for each theme; cite the relevant keys that exist; never invent keys.
\item Respect any date cut-off given by the task.
\end{itemize}
\par\smallskip\noindent\textbf{3. Write each citation from what you checked}\par
\begin{itemize}[leftmargin=*,itemsep=1pt,topsep=2pt]
\item Describe a cited work only with facts you saw (its abstract, the provided materials, its title). Do not characterise its scope, category or results from memory when unsure; use a neutral description instead.
\item Categorise models and methods the way the materials do (if the materials put a model in group A, do not call it group B in related work).
\item For the closest prior work, compare concretely: what it does, what it lacks, what is new here, along named dimensions; say when no head-to-head comparison was run.
\item Synthesize: each related-work paragraph ends by stating the gap this paper addresses, not with a list of names.
\end{itemize}
\par\smallskip\noindent\textbf{4. Check the bibliography}\par
\begin{itemize}[leftmargin=*,itemsep=1pt,topsep=2pt]
\item Every \texttt{\textbackslash{}cite} key exists in the .bib file; every entry is a real work with title, authors, year and venue; no duplicates under two keys.
\item Compile with bibtex and check the log for missing entries and malformed fields; count the references in the output against your target.
\end{itemize}
\par\smallskip\noindent\textbf{Done when}\par
\begin{itemize}[leftmargin=*,itemsep=1pt,topsep=2pt]
\item[$\square$] theme list with a target count per theme
\item[$\square$] topical searches done for every theme
\item[$\square$] reference count near the venue norm
\item[$\square$] closest prior work compared concretely
\item[$\square$] no characterisation of a cited work beyond what you verified
\end{itemize}
\end{taskfile}

\begin{taskfile}{Writing Skill: claims-match-evidence}{writing/skills/claims-match-evidence/SKILL.md}
\par\noindent{\footnotesize \textbf{\texttt{name}}: claims-match-evidence \\ \textbf{\texttt{description}}: Open when you turn experiment logs, tables or a research idea into the text of a paper (abstract, results, discussion, captions), to make every number, metric and claim traceable and correctly scoped.\par}\smallskip\hrule\smallskip
\par\smallskip\noindent\textbf{Claims match evidence}\par
\par\noindent The idea text is a hypothesis; the tables and logs are the evidence. Judges compare each claim with the source materials and mark overgeneralisations and mischaracterisations as errors.
\par\smallskip\noindent\textbf{1. Numbers}\par
\begin{itemize}[leftmargin=*,itemsep=1pt,topsep=2pt]
\item Take every number from the tables/logs, not from prose summaries. Recompute every derived number (relative gains, speed-ups, averages, counts) from the table cells and use the recomputed value; note in your report where the prose of the materials disagrees with the tables.
\item When a value is read off a plot, say it is approximate.
\item When rows or settings are ambiguous in the logs (which backbone, which subset), state the assumption in the text or a table note.
\end{itemize}
\par\smallskip\noindent\textbf{2. Metrics and definitions}\par
\begin{itemize}[leftmargin=*,itemsep=1pt,topsep=2pt]
\item Define every metric you report, including all parameters (thresholds, k, window, averaging). If the materials leave a parameter of a headline metric unspecified, try to infer it from the reported numbers, state the inferred value as such and how sensitive the conclusions are to it; never leave it as an unnamed symbol.
\item Define every component and variable before using it.
\end{itemize}
\par\smallskip\noindent\textbf{3. Scope every claim to what was tested}\par
\begin{itemize}[leftmargin=*,itemsep=1pt,topsep=2pt]
\item Each claim names the conditions it holds for: which models, datasets, lengths, settings. Write ``for three of the four models tested'' rather than a universal statement.
\item A statement about a process (``all ground truths are validated by X'') must hold for every case; if the materials describe exceptions or two paths, say so.
\item Do not state trends the data contradict (e.g. that a ranking changes with a parameter when the materials say it is stable). Check each ``depends on'' or ``changes with'' claim against the table.
\item Report negative and mixed results as such (lower diversity, a component that helps only in combination); state that the effect of an untested explanation is untested.
\end{itemize}
\par\smallskip\noindent\textbf{4. Limitations and repetition}\par
\begin{itemize}[leftmargin=*,itemsep=1pt,topsep=2pt]
\item A short, specific limitations paragraph: single runs, small studies, untested generalisation, parser or judge biases, missing definitions.
\item State each main result once in full in the results, and only summarise it elsewhere; repeated paragraphs cost space and read as padding.
\end{itemize}
\par\smallskip\noindent\textbf{5. Final pass}\par
\begin{itemize}[leftmargin=*,itemsep=1pt,topsep=2pt]
\item For each sentence in the abstract and conclusion, point to the table, figure or log line that supports it. Remove or rescope what you cannot.
\item Grep the text for ``all'', ``any'', ``always'', ``completely'', ``universal'', ``significantly'' and check each use against the evidence (statistical language needs a test).
\end{itemize}
\end{taskfile}

\end{document}